\pdfoutput=1
\documentclass{article}
\usepackage{preprint_style,times}
\usepackage{amsmath,amsfonts,bm}

\usepackage{subcaption}
\usepackage{hyperref}
\usepackage{url}
\usepackage{booktabs}
\usepackage{graphicx}
\usepackage{multirow}
\usepackage{algorithm}
\usepackage{algpseudocode}
\usepackage{amsthm}
\newtheorem{assumption}{Assumption}
\newtheorem{proposition}{Proposition}

\usepackage{enumitem}
\usepackage{etoc}
\usepackage{xcolor}
\usepackage{xspace}

\graphicspath{{figures/}}

\hypersetup{
  pdftitle={Hardware-Aware Language Model Quantization for a Many-Core AI Inference Accelerator},
  pdfauthor={Muhammad Ahmad, Khurram Usman Mazher, Taimur Ahmad, Nouman Amir, Saad Bin Nasir}
}

\title{hardware-aware language model quantization for a many-core ai inference accelerator}

\author{\textbf{Muhammad Ahmad, Khurram Usman Mazher, Taimur Ahmad,} \\
\textbf{Nouman Amir, \& Saad Bin Nasir} \\
10xEngineers Inc. \\
\texttt{\{muhammad.ahmad,khurram.usman,taimur.ahmad\}@10xengineers.ai} \\
\texttt{\{nouman.amir,saad.nasir\}@10xengineers.ai}}

\newcommand{\ModelLlama}{Llama 3.1 8B\xspace}
\newcommand{\ModelQwenDense}{Qwen3.5 4B\xspace}
\newcommand{\ModelQwenMoE}{Qwen3.5 35B A3B\xspace}

\begin{document}
\maketitle
\addtocontents{toc}{\protect\setcounter{tocdepth}{-10}}

\begin{abstract}
Edge accelerators for ML/AI workloads are designed around trade-offs between peak performance, memory capacity and bandwidth, power, and cost, with vendor economics driven by volume rather than per-unit margin. Because deployed silicon cannot be refreshed on the cadence of model releases, gains must increasingly come from the algorithmic side: pushing out the Pareto frontier of accuracy, memory footprint, and throughput within the constraints of hardware already in the field. Given the extensive work on post-training quantization, we choose it as the primary compression lever and treat it as a full inference-stack optimization problem, jointly optimizing accuracy, storage, and throughput rather than minimizing quantization error alone. We account for hardware features such as supported data formats, computational units, and the instruction set architecture, alongside structural constraints imposed by the runtime and compiler. Beyond the formats natively supported by the hardware, we treat the format design space itself — element and scale datatypes, group size, and hierarchical scales — as part of the optimization process, covering standardized block formats such as MXFP and NVFP as well as non-standard constructions. Algorithmically, we evaluate mixed-precision allocation and codebook-based quantization across dense and mixture-of-experts models from 4B to 35B parameters. We share with the wider community insights on what works well on paper and what actually improves the Pareto frontier across accuracy, memory footprint, and throughput for models deployed on edge silicon.
We demonstrate our hardware-aware quantization methodology on a many-core edge accelerator with over a thousand RISC-V cores, achieving 38\%, 67\%, and 24\% decode speedups over the llama.cpp K-quant of equal storage at 4.3$\times$, 3.7$\times$ and 3.3$\times$ weight-memory reduction over BF16, within one point of its mean accuracy, on Qwen3.5-35B-A3B, Qwen3.5-4B, and Llama-3.1-8B respectively.

\end{abstract}

\section{Introduction}

Generative and multimodal models in the 0.1-35B parameters range are becoming the dominant workload for edge AI accelerators.
Their use cases span from automotive cockpit assistants,
industrial and retail smart vision to agentic workflows in mobile and on-premise setups \cite{edgeAI_survery,edgeAI_survery2}, \cite{bosch_AI,mercedes_AI}, \cite{edgeVLM}, \cite{nvidia_SLM}. To address these diverse use-cases, edge accelerators are designed around trade-offs between throughput, memory capacity and bandwidth, power consumption, and cost. Different designs diverge sharply in types of instructions and the programming model they support. They differ in compute throughput, memory bandwidth, the numeric formats their datapaths support, and whether their memory is unified with the host or private to the device \cite{edgeHardware}. NVIDIA Jetson Orin, a GPU based accelerator, runs a single instruction multiple thread programming model featuring 64 GB at 204.8 GB/s within 15-60 W power budget at the high-end.
Hailo-10H is a dataflow architecture with 4-bit weights native to its datapath, delivering 40 TOPS at INT4, with 4-8 GB of private LPDDR4 DRAM inside a 2.5 W power envelope.
Our target accelerator is the Esperanto Technologies ET-SoC-1 \cite{ditzel2022etsoc1}. It is a spatial many-core accelerator for ML workloads comprising 1088 RISC-V cores, each with its own scalar, vector, and tensor units.
Each compute unit within a core comes with its own independent program counter but can coordinate across multiple sets of cores through a network-on-chip and custom coordination instructions.

\begin{figure}[t]
\centering
\begin{subfigure}[t]{0.49\linewidth}
\centering
\includegraphics[width=\linewidth]{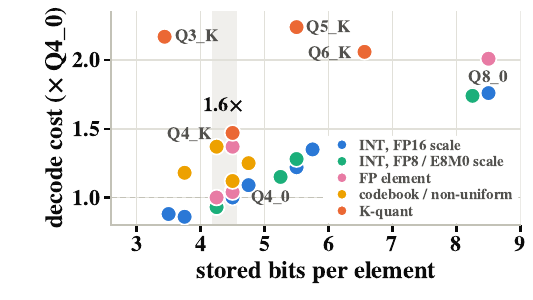}
\caption{Decode cost}
\label{fig:teaser_speed}
\end{subfigure}\hfill
\begin{subfigure}[t]{0.49\linewidth}
\centering
\includegraphics[width=\linewidth]{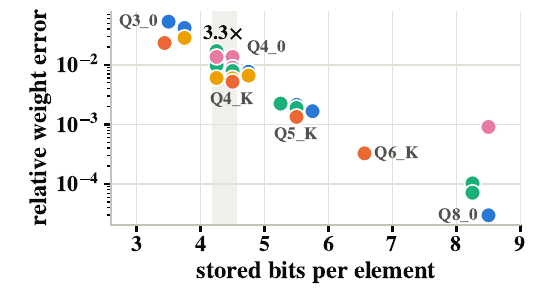}
\caption{Weight error}
\label{fig:teaser_error}
\end{subfigure}
\caption{
Near equal bit-width formats differ by $1.6\times$ in (a) throughput and $3.3\times$ in (b) weight error on ET-SoC-1, the most accurate among the slowest. Bit-width alone cannot choose among them.}
\label{fig:teaser}
\end{figure}

Quantization is one of the most effective compression techniques on edge hardware. Usually posed as an algorithmic problem i.e., find a smaller representation of the weights that preserves accuracy, its effect on inference speed is settled several layers below: it is a function of the kernel that decodes the format, the compiler that schedules it, and the memory hierarchy data moves through.
Stored bit-width is routinely treated as a proxy for both footprint and speed but as we show, this does not always yield the best results when both footprint and inference speeds matter.
A quantization format one device consumes directly may, on another, be unpacked through costly table lookups or a multi-instruction conversion sequence, degrading inference speed. Which format is preferable is therefore a property of the format, datapath, and runtime triple, and an ordering established on one platform carries no guarantee on another. Choosing a format in isolation and leaving the kernel, compiler, and memory hierarchy to absorb the consequences forfeits throughput that no downstream tuning can recover. For ET-SoC-1, as shown in Fig.~\ref{fig:teaser}, the decode speed and weight error vary by 1.6$\times$ and 3.3$\times$ when bits per element (BPE) changes by only 0.25 over a vanilla 4-bit block quantization. The recent block-scaled formats — MXFP4 and NVFP4 — illustrate this, and Section~\ref{sec:dequant_cost} characterizes their behaviour on a datapath that supports neither natively.

Any quantization scheme maps onto a hardware through its compilation and runtime stack. Edge inference is predominantly single-user, where decoding is bandwidth-bound and the quality of the low-level kernels dominates inference speed. An effective compiler should enable new workloads and quantization formats quickly and runtime should add minimal overhead so that kernel execution dominates initialization or setup.
We therefore build on open-source llama.cpp, which operates directly on quantized blocks behind a flat C interface with minimal dependencies. It supports the latest open-source models across a variety of hardware \cite{gerganov_llamacpp_2023}. Its quantization families span much of the design space explored in the literature.
ET-SoC-1 is integrated in llama.cpp. Its upstream version supports only a limited set of quantized matrix-multiplications so evaluating a broader quantization format space on it requires supplying new kernels rather than selecting existing ones.
To do so at scale, we employ an in-house hardware-in-the-loop agentic kernel generation framework.
Using a detailed specification of the target architecture, it generates and iteratively refines C kernels for candidate formats with expert approval. This continuous improvement with hardware in the loop enables hardware-aware quantization.

We analyze the quantization format design space under the constraints imposed by ET-SoC-1 and similar accelerators with no specialized sub-8-bit datapaths. Our methodology of hardware-aware quantization comprising of kernel generation for different quantization formats, profiling them on the target hardware and choosing between them under throughput/storage constraints, however, is repeatable for any edge accelerator.
We also respect the limitations set by the open-source llama.cpp runtime like all experts of a layer sharing one quantization format and a single-user memory configuration among others. Avoiding customization over the open-source version is purely a choice made by the authors for wider compatibility of ET-SoC-1 with the llama.cpp ecosystem.
Under these constraints, we jointly optimize the throughput, memory footprint and accuracy axes through a mixed-precision quantization format allocation strategy driven by hardware profiled data and derive insights into what works best for the stack under consideration. Our contributions are fourfold: (1) a characterization of the quantization format design space along
four dimensions, namely element datatype, scale datatype, group size and zero point, identifying for each
the hardware capability it relies on and its degradation when that support is absent
(Section~\ref{sec:designDim}); (2) measured decode throughput per format on the dense and
Mixture-of-Experts (MoE) matrix-multiply paths, which eliminates several accuracy-competitive formats on
performance grounds and leaves a \textbf{viable set} of 14 (Section~\ref{sec:measurements}); (3) a
\textbf{hardware-aware mixed-precision allocator} that assigns each tensor a format from the viable set,
minimizing a sensitivity objective derived from the model output subject to
separate storage and decode-time budgets priced from profiled kernels (Section~\ref{sec:precision}); and
(4) an evaluation on the ET-SoC-1 across two dense and one MoE model from 4B to 35B parameters
(Section~\ref{sec:results}), where, at equal storage and within one point of mean accuracy, our
allocations decode \textbf{38\%}, \textbf{67\%} and \textbf{24\%} faster than the llama.cpp K-quants on
\ModelQwenMoE{}, \ModelQwenDense{} and \ModelLlama{}.

\section{Related Work}
\label{sec:relwork}

Post-training quantization techniques for transformer models — GPTQ, AWQ, SmoothQuant, and QuaRot — reduce error at a fixed representation. The representation itself trades accuracy against decode cost.
It is well established at the kernel level that reduced precision need not reduce latency: QServe attributes the gap to dequantization overhead inside the GEMM main loop \cite{lin2025qserve}, and FP6-LLM co-designs a kernel to make a non-native six-bit format execute efficiently on tensor cores \cite{xia2024fp6}.
The HAWQ family \cite{dong2019hawq, yao2020hawqv2, yao2021hawqv3} scores each layer by Hessian curvature and solves a constrained integer program. APTQ allocates across blocks by Hessian trace \cite{guan2024aptq}, SliM-LLM by a group-wise salience score selected to minimize layer-output divergence \cite{huang2025slim}, and MixLLM by a global criterion at output-feature granularity \cite{zheng2026mixllm}.
The sensitivity signal in most of these methods is a layer-local curvature term.
The storage budget, expressed as a footprint or an average bit-width, is used as a proxy for throughput that may not replicate across hardware.
A third assumption is implicit: that formats are interchangeable at equal stored width. We show they are not. Element encoding, scale datatype, group size, and grid uniformity each meet the datapath differently. Section~\ref{sec:measurements} shows that formats within $0.25$ BPE of one another differ significantly in decode cost on our target.
We therefore allocate over format identity rather than bit-width alone, draw candidates from kernels profiled on the device, and weight each by an importance term measured at the model output.

MoE models raise a distinct question, since expert activation is sparse and uneven.
One group of prior work protects the routing distribution: MoEQuant \cite{chen2025moequant} and EAQuant \cite{fu2025eaquant} construct expert-balanced calibration sets so that rarely selected experts are not starved of data, while EAC-MoE \cite{chen-etal-2025-eac} conditions compression on expert selection and realigns router behaviour after quantization. The other treats the expert as the unit of precision assignment with MxMoE \cite{duanmu2025mxmoe} using an integer program over MoE linear blocks minimizing the weighted geometric mean of an accuracy and throughput cost under a memory budget and generating mixed-precision kernels for the result.
Under sparse activation, methods budgeting for storage alone optimize the wrong metric: an expert block with $E$ experts occupies its full footprint but contributes only $k/E$ of it to per-token weight traffic during the decode phase, so the two costs rank tensors differently.
We therefore constrain storage and measured execution time separately, and allocate over bit-widths from viable format families based on profiled kernel~data.

\section{The Quantization Format Design Space}
\label{sec:space}

We characterize the space of block-quantized weight formats, spanning standard and custom realizations. We first define the space and locate existing formats within it, then examine what each region demands of the decoding hardware. We then determine the viable set under ET-SoC-1's constraints.

\subsection{Design dimensions}
\label{sec:designDim}
A block-quantized format is specified by four choices: the group size over which a scale is shared, the datatype of that scale, whether a zero-point accompanies it, and the datatype of the elements which can either belong to a uniform/non-uniform grid or be defined by a codebook.
Table~\ref{tab:catalogue} captures the range of formats considered in this paper.
A per-tensor outer scale is  required only with FP8 block scales, where scale magnitudes fall below the FP8 normal range.
BPE follows from these choices directly. Two formats can agree on stored width while differing entirely in how a stored value becomes an operand.

Existing formats cluster into four regions in this space, distinguished by the work reconstruction
requires: (1) \emph{flat-block integer} formats, the GGUF legacy family Q4\_0 through Q8\_0 and the
asymmetric variants used here, pair a uniform grid with one floating-point (FP) scale and, for asymmetric
formats, a zero point per block, and were designed for commodity CPU SIMD; (2) \emph{hierarchical-scale}
formats quantize the scale in turn, as Q4\_K stores an FP16 super-block (group size 256) scale and minimum
alongside eight sub-block (group size 32) scales and minima, each at six bits and packed across byte
boundaries; (3) \emph{low-precision-element} formats, the Open Compute Project's
MXFP~\cite{ocpmx2023manual}, NVIDIA's NVFP4 and block floating point (BFP), assume sub-8-bit element
decode together with power-of-two (PoT) or FP8 scale arithmetic; and (4) \emph{lookup} formats require a
per-element lookup from a predefined or learnt codebook, covering the GGUF i-quants (IQ4\_NL and
IQ4\_XS), and the formats
of~\cite{ahmad2025quantx} denoted QN\_CB.

\begin{table}[t]
\centering
\caption{Candidate formats in the four design dimensions, with effective BPE and the capability each requires.
Last two columns report the decode time (averaged over tensor shapes across models) for each format normalized to the Q4\_0 time, separately for the dense and MoE paths.}
\label{tab:catalogue}
\scriptsize
\setlength{\tabcolsep}{4pt}
\begin{tabular}{cllccccc}
\toprule
Scale     & Format    & Element     & Group & BPE & Requires          & Dense decode & MoE decode  \\
datatype  & label     & datatype    & size  &     &                   & ($\times$)   & ($\times$)   \\
\midrule
FP16      & Q3\_0     & INT3        & 32    & 3.50 & unpack           & 0.88         & 1.00    \\
          & Q3\_1     & INT3 + ZP8  & 32    & 3.75 & unpack           & 0.86         & 0.94    \\
          & Q4\_0     & INT4        & 32    & 4.50 & unpack           & 1.00         & 1.00    \\
          & Q4\_1     & INT4 + ZP8  & 32    & 4.75 & unpack           & 1.09         & 0.95    \\
          & Q5\_0     & INT5        & 32    & 5.50 & unpack, hi bit   & 1.22         & 1.14    \\
          & Q5\_1     & INT5 + ZP8  & 32    & 5.75 & unpack, hi bit   & 1.35         & 1.04    \\
          & Q8\_0     & INT8        & 32    & 8.50 & native           & 1.76         & 1.38    \\
          & QFP4\_0   & FP4 E2M1    & 32    & 4.50 & FP4 or LUT       & 1.04         & 0.97    \\
          & QFP8\_0   & FP8 E4M3    & 32    & 8.50 & FP8 or LUT       & 2.01         & 1.86    \\
          & Q3\_CB8   & 3-bit index & 32    & 3.75 & LUT, 8 centroids   & 1.18         & 1.35    \\
          & Q4\_CB16  & 4-bit index & 32    & 4.75 & LUT, 16 centroids  & 1.25         & 1.06    \\
          & IQ4\_NL   & 4-bit index & 32        & 4.50 & LUT, 16 centroids   & 1.12         & 1.05    \\
\midrule
FP8 E4M3  & Q4\_0\_FP8 & INT4       & 32    & 4.25 & FP8$\to$FP scale & 0.93         & 0.91    \\
(+ FP32)  & Q4\_1\_FP8 & INT4 + ZP8 & 32    & 4.50 & FP8$\to$FP scale & 1.05         & 1.02    \\
          & Q5\_0\_FP8 & INT5       & 32    & 5.25 & FP8$\to$FP scale & 1.15         & 1.15    \\
          & Q5\_1\_FP8 & INT5 + ZP8 & 32    & 5.50 & FP8$\to$FP scale & 1.28         & 1.09    \\
          & Q8\_0\_FP8 & INT8       & 32    & 8.25 & FP8$\to$FP scale & 1.75         & 1.33    \\
          & NVFP4           & FP4 E2M1   & 16    & 4.50 & FP8$\to$FP, FP4  & 1.37         & 1.31    \\
\midrule
E8M0      & MXFP4      & FP4 E2M1   & 32    & 4.25 & exponent add, FP4  & 1.00         & 0.91    \\
          & BFP4       & INT4       & 32    & 4.25 & exponent add       & 0.93         & 0.92    \\
          & BFP8       & INT8       & 32    & 8.25 & exponent add       & 1.74         & 1.32    \\
\midrule
6-bit+FP16 & IQ4\_XS    & 4-bit index & 32 in 256 & 4.25 & LUT, 2-level scale& 1.37         & 1.20    \\
 & Q3\_K      & INT3      & 16 in 256 & 3.44 & 2-level scale  & 2.17         & 1.74    \\
          & Q4\_K       & INT4      & 32 in 256 & 4.50 & 2-level scale  & 1.47         & 1.55    \\
          & Q5\_K       & INT5      & 32 in 256 & 5.50 & 2-level scale  & 2.24         & 2.05    \\
\bottomrule
\end{tabular}
\end{table}

\subsection{Dequantization cost structure}
\label{sec:dequant_cost}
Reconstructing a quantized weight decomposes into work performed once per block and work performed once per element. The division is not fixed by the format: a scale shared across a block factors out of the inner product, so whether it is applied once per block or once per element depends on the datapath rather than the encoding. Depending on what the multiply-accumulate (MAC) unit will accept as an operand, three regimes can be identified:

\begin{itemize}
  \item \textbf{Regime 1}: Packed elements consumed together with their scales, as recent block-scaling hardware (such as Blackwell GPUs) does, with reconstruction absorbed into the pipeline.
  \item \textbf{Regime 2}: MAC units accept the element's arithmetic class but not its width, elements are widened by shift and mask or through a sequence of bit manipulation steps, accumulation proceeds in that class, and the shared scale is applied once to the accumulator.
  \item \textbf{Regime 3}: The MAC unit requires a converted value, so every element passes through an arithmetic conversion sequence or a table lookup before it can be consumed.
\end{itemize}
The regime which applies is a property of the unit executing the multiply-accumulate. On Blackwell GPUs, where conversion is absorbed into the matrix pipeline, NVFP4 outruns INT4 despite storing more BPE; on hardware lacking an FP4 execution path the ordering inverts and the format is expanded to FP16 ahead of every matrix multiply degrading throughput.
In the second and third regimes the kernel must convert the scale into a usable operand, and its datatype sets that cost. An FP16 scale already is one. An E8M0 scale is executed by a single exponent-field manipulation by a dedicated instruction, or otherwise by a shift and mask. An E4M3 scale requires an FP8-to-FP16 conversion, native where the datapath supports FP8 and otherwise a bit-manipulation sequence or a 256-entry lookup. In both regimes this is paid once per block and amortizes with group size.

Non-uniform grids add a per-element indirection that cannot be amortized.
If the multiplier accepts native numerics like small integers or floating point formats such as INT8 or FP8, the main cost is incurred in the lookup. The lookup cost depends on where the table resides. A small codebook can reside in registers or nearby on-chip memory while a big one may have to be stored in a distant but larger memory incurring a higher data movement penalty. Where dequantization executes matters as much as what it costs. Conversion fused into the accumulation loop adds arithmetic to the inner loop but leaves the block scale hoisted and the compressed tensor intact in memory. Conversion that must be materialized first — because the consuming unit accepts only a dense tile of a wider type, or because a separate unit performs the conversion and communicates through memory — writes out the widened weights and reads them back, so the scale is applied per element and the compressed representation never reaches the multiplier.

\subsection{Target hardware architecture and features}
\label{sec:hardware}

ET-SoC-1 is a spatial many-core accelerator for ML workloads comprising 1088 RISC-V cores, each with its own scalar, vector, and tensor units.
Like major accelerators \cite{codrescu2014hexagon,firoozshahian2023mtia,tenstorrent2026wormhole},
ET-SoC-1 features a software-programmable on-chip fast memory paired with 32 GB of LPDDR4x main memory, and compute units that can deliver up to 80 TOPS (INT8).
Placing tensors and their attributes in the fastest memory tier boosts speed, but its limited capacity relative to main memory demands spatio-temporally optimized kernels that orchestrate data movement and compute across the fabric.
More details about the ET-SoC-1 are given in Appendix~\ref{sec:hardwareApdx}.

On ET-SoC-1, prefill and decode phases are served by different units.
Prefill's wide matrix multiplications run on the tensor units, which accept FP32, FP16, and INT8; single-stream decode, producing narrow matrix-vector shapes, runs on the vector units, which provide only FP32 and INT32.
Neither offers a type narrower than INT8, so no format reaches the first regime on either path.
We quantize the model weights, accumulating against unquantized activations. Dynamically quantizing activations costs more as explained by profiled kernel measurements in Appendix~\ref{sec:act_quant}.
Minimal variation of the prefill phase as a function of the quantization format is observed as explained in Table~\ref{tab:performat} in Appendix~\ref{sec:prefill}.
During the decode phase, every candidate format must therefore be converted element-by-element to FP32 before the vector unit can consume it, placing all of them in the third regime where they separate on conversion cost rather than on stored width.

\begin{figure}[t]
    \centering
    \begin{subfigure}[b]{0.49\linewidth}
        \centering
        \includegraphics[width=\linewidth]{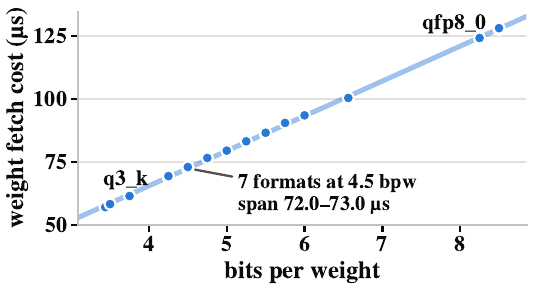}
        \caption{Illustration of fetch cost vs BPE.}
        \label{fig:a}
    \end{subfigure}
    \hfill
    \begin{subfigure}[b]{0.49\linewidth}
        \centering
        \includegraphics[width=\linewidth]{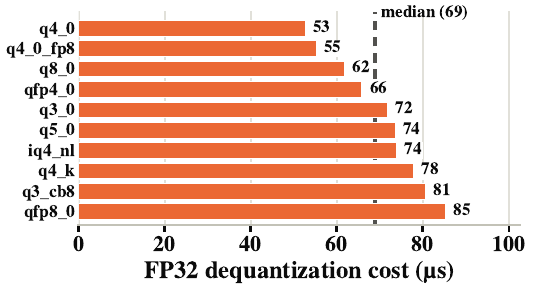}
        \caption{Dequant cost of select formats from the viable set.}
        \label{fig:b}
    \end{subfigure}
    \caption{Measured weight fetch and dequantization cost per format on a dense 4096 $\times$ 2048 matvec.}
    \label{fig:combined}
\end{figure}

\subsection{ET-SoC-1 profiled data and trends}
\label{sec:measurements}

The kernels for the formats in Table~\ref{tab:catalogue} were produced by an expert-guided agentic co-design stack combining automated generation with expert intervention similar to \cite{kernelXLike}; its details are not a part of this manuscript.
All dense decode kernels share a common structure (activation staging, shape-dependent work distribution and a vectorized per-row dot product); they differ mainly in the block-decode routine and in which optional fast paths, such as streaming weights directly from memory, a format uses. Each kernel also exposes tuning parameters, such as prefetch distance, work splitting across cores and staging sizes. Q4\_0 was implemented first and tuned most extensively; the other kernels were derived from it and were further sufficiently optimized. Some costs may, however, further improve, e.g., with tuning; the method takes measured costs as input, so an improved kernel enters as a new timing and a re-solve.
Absolute figures are specific to these kernels and this target; the methodology, however, transfers to other kernel realizations on this accelerator as well as other accelerators given their own kernels.

The end-to-end kernel cost can be broken down into the cost of fetching the weights and the dequantization cost.
Having established that during the decode phase all quantization formats considered in Table~\ref{tab:catalogue} undergo a per-element casting operation prior to the FP32 vector unit and that activations are unquantized, it comes as no surprise that the cost for fetching activations (22.9 $\mu$s) and the computational cost of the vector unit ($\approx$30 - 31 $\mu$s) remain stable across formats.
Fig.~\ref{fig:combined} illustrates the fetch and dequant cost for a subset of the formats in Table~\ref{tab:catalogue} for a dense 4096 $\times$ 2048 matvec.
It can be seen from Fig.~\ref{fig:a} that the fetching cost scales linearly with the BPE for each format since this depends entirely on the DRAM to L2 bandwidth.
The dequantization cost on the other hand depends on the dequantization complexity, including differences in bit-unpacking, scale reconstruction, or table lookup, as explained in Section~\ref{sec:dequant_cost}.
The two costs are not directly additive to the end-to-end kernel time due to scheduling and overlap between the phases in the actual end-to-end compute.

The end-to-end kernel time normalized by the Q4\_0 kernel time, geometrically averaged across the tensor shapes and further pooled across all models, is separately reported for the dense and MoE matrix paths in Table~\ref{tab:catalogue}.
The relative orderings established therein  closely follow the qualitative discussion in Section~\ref{sec:dequant_cost} with the fallback mechanism that allows for a quantization format's execution in the absence of native hardware support and demonstrate the following key findings:
\begin{itemize}
  \item Formats with elements of the low-precision FP datatype result in a slightly higher cost compared to equivalent formats with INT elements. As expected, FP to FP translations are costlier compared to INT to FP.
  \item Similarly, all codebook formats which require an explicit look-up operation cost relatively more on this hardware, with further dependency on the size of the codebook. Memory lookup transaction is slightly costlier than casting compute.
  \item Hierarchical formats incur multiple memory transactions for scales and cast instructions for format conversion. This complicated dequant process results in a significantly higher cost despite being at a similar or lower BPE. In addition to having two-level scales, each of which requires its own dequant, the cost is further exacerbated for 3-bit and 5-bit formats due to nibble alignment. Further, the large group size of these formats requires multiple cache lines (64 bytes on the ET-SoC-1) for the complete group to be loaded.
  \item On the MoE path, formats differ relatively less from one another than on the dense path. The routed-expert kernel has a larger format-independent cost than its dense counterpart.
  \item Three sources contribute to low single digit measurement variations: Changes in instruction ordering due to small changes in the C code, runtime chip conditions (temperature, voltage levels) and sampling noise induced by the on-chip performance monitoring units.
\end{itemize}

\begin{figure}[t]
\centering
\begin{subfigure}[b]{0.49\linewidth}
    \centering
    \includegraphics[width=\linewidth]{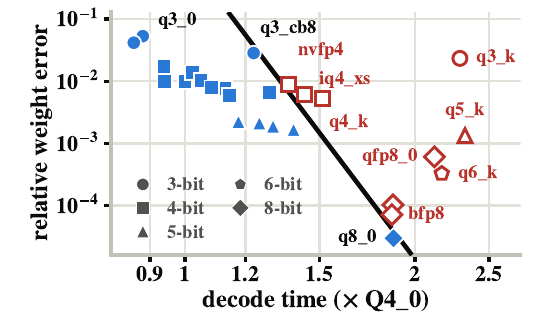}
    \caption{Viability}
    \label{fig:viability_time}
\end{subfigure}
\begin{subfigure}[b]{0.49\linewidth}
    \centering
    \includegraphics[width=\linewidth]{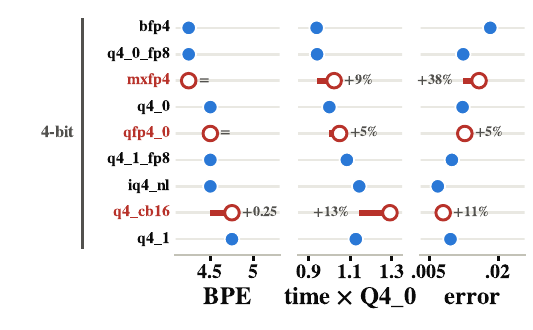}
    \caption{Pruning within the 4-bit range}
    \label{fig:viability_prune}
\end{subfigure}
\caption{Selection of the viable formats: (a) Weight error against decode time (relative to Q4\_0): formats below the line are viable (solids), leaving 17 of 26. (b) In the 4-bit range, a format dominated by another on storage, time and error is removed, leaving 14 viable formats.}
\label{fig:frontier}
\end{figure}

Cost alone does not determine which formats are worth carrying forward. Fig.~\ref{fig:viability_time} plots each format's decode time against median relative weight error, with the non-dominated set marking the frontier available on this target. Formats above and to the right are dominated: another format reconstructs more accurately at equal or lower cost, so no allocation would prefer them. The frontier runs from Q3\_0, cheapest and least accurate, to Q8\_0, and the exclusions are not marginal. Q3\_K and Q5\_K cost roughly twice Q4\_0 while several flat-block formats reach comparable error below it.
Within each bit-width band the same argument applies more finely. Fig.~\ref{fig:viability_prune} compares formats of comparable stored width on the three quantities the allocator sees: BPE, decode time, and weight error. A format is retained only if it is not dominated on all three. At 4 bits this removes MXFP4,
which Q4\_0\_FP8 matches in width while running 9\% faster and 38\% more accurately, and QFP4\_0, which trails Q4\_0 by 5\% in time and in error at equal width. Applying this test across bands reduces Table~\ref{tab:catalogue} to 14 formats (Q3\_0, Q3\_1, Q3\_CB8, BFP4, Q4\_0, Q4\_0\_FP8, Q4\_1, Q4\_1\_FP8, IQ4\_NL, Q5\_0, Q5\_0\_FP8, Q5\_1, Q5\_1\_FP8, Q8\_0), which constitute the candidate set for the allocator of Section~\ref{sec:precision}.
The exclusions are largely insensitive to kernel quality. The K-quants, IQ4\_XS and NVFP4 cost 1.37--2.24$\times$ Q4\_0 on the dense path, a gap set by their two-level scales and FP4 elements rather than by their kernels, and QFP8\_0 is excluded on error, which at $20\times$ that of INT8 (Table~\ref{tab:iso-element}) no kernel can recover. Only BFP8, Q8\_0\_FP8, MXFP4, QFP4\_0 and Q4\_CB16 are excluded by margins a better kernel could overturn. We therefore re-solve \ModelQwenDense{} with all 27 timed formats as candidates. Where the decode budget binds, the allocator moves 2.3\% of the parameters into excluded formats and measured accuracy is unchanged; where it does not, it selects the slower excluded formats and decodes 28\% slower with no gain in accuracy (Appendix~\ref{app:fullset}). Pruning the candidate set therefore costs no measurable accuracy.

\section{Mixed-Precision Allocation}
\label{sec:precision}

We formulate mixed-precision allocation as an assignment of formats and bit-widths from the viable set (Section~\ref{sec:measurements}) to tensors across the model. The objective measures each candidate's effect on the model output rather than on its own layer's reconstruction, and the constraints are the quantities that bind on the target: storage from the format's block layout, and execution time from profiled kernels.

\textbf{Loss quantification:}
With $\mathcal{T}$ denoting the set of quantizable tensors and $\mathcal{F}$ the viable format set from Section~\ref{sec:measurements}, an assignment $z_{t,f}\in\{0,1\}$ assigns each tensor $t$ exactly one format $f$, enforced by the constraint $\sum_f z_{t,f}=1$.
Let $p_\theta(y\mid x)$ be the model's predictive distribution over~the next token $y$ given a calibration context $x$, and $\theta_0$ the vectorized full-precision weights.
A~tensor ${W}_t\in\mathbb{R}^{R\times K}$ is applied at every token position $s$ of $x$, mapping the layer input ${h}_s\in\mathbb{R}^{K}$ to the output ${o}_s = {W}_t {h}_s$, and the sensitivity of the log-likelihood to $o_s$ is captured by the gradient $g_s = \partial\log p_\theta(y\mid x)/\partial o_s$, evaluated at $\theta_0$ with $y\sim p_{\theta_0}(\cdot\mid x)$.
Quantizing $W_t$ to a format $f$, captured by the quantization function $Q_f(\cdot)$, introduces an error $\mathcal{E}_{t,f} = Q_f(W_t)-W_t$ in the weights. Generalizing this across the model, the effect of quantization is captured by a perturbation in the weights given by $\theta_0 + \Delta$ where the contribution of tensor $W_t$ to $\Delta$ is given by $\Delta_t=\sum_f z_{t,f}\operatorname{vec}(\mathcal{E}_{t,f})$, and $\Delta$ is zero for all parameters outside $\mathcal{T}$.
We quantify the effect of the perturbation $\Delta$ by the KL divergence between the full-precision model and the perturbed model:
\begin{equation}
L(\theta)\;=\;\mathrm{E}_x\!\left[D_{\mathrm{KL}}\!\left(p_{\theta_0}(\cdot\mid x)\,\Vert\,p_{\theta}(\cdot\mid x)\right)\right],
\label{eq:target}
\end{equation}
where the full-precision model supplies the reference distribution, so only calibration contexts, and no corpus labels, are required.

\textbf{Numerical tractability:}
The value and gradient of (\ref{eq:target}) both vanish at $\theta_0$, so its Taylor expansion is led by the Hessian, which equals the Fisher information (Proposition~\ref{prop:fisher}):
\[ L(\theta_0+\Delta) = \Delta^\top F\Delta+O(\lVert\Delta\rVert^{3}),
\qquad
F=\mathrm{E}_x\mathrm{E}_{y\sim p_{\theta_0}}\!\big[\nabla_\theta\log p_{\theta_0}(y\mid x)\,\nabla_\theta\log p_{\theta_0}(y\mid x)^\top\big]. \]
We make three standard approximations, stated and discussed in Appendix~\ref{app:assumptions}.
We drop the cubic remainder (local quadraticity) and the cross-tensor blocks $F_{tt'}$, $t\neq t'$,
so that the objective is additive over tensors~\citep{dong2019hawq,yao2021hawqv3}. For the
remaining blocks, the identity is exact: because $W_t$ is applied at every token position,
its score is a sum over positions, and for the format $f$ assigned to $t$,
$\Delta_t^\top F_{tt}\Delta_t=\mathrm{E}_x\mathrm{E}_{y\sim p_{\theta_0}}\big[\big(\sum_s g_s^\top\mathcal{E}_{t,f}h_s\big)^2\big]$
(Proposition~\ref{prop:block}). Dropping the products between different token positions, as is standard for weight-shared layers~\citep{sharedWeightHessian}, gives the per-tensor, per-format cost $D_{t,f}=\mathrm{E}_x\mathrm{E}_{y\sim p_{\theta_0}}\big[\sum_s ( g_s^\top\mathcal{E}_{t,f}\,h_s )^2\big],$
and the objective $\sum_t\sum_f D_{t,f}\,z_{t,f}$, which is linear in the assignment.

\textbf{Sampling:}
We estimate $D_{t,f}$ under teacher forcing on a calibration set constructed as a mixture of generations from the unquantized model and a general text corpus (WikiText). For a calibration sequence $w_{1:n}$, each prefix $w_{<r}$ acts as a context $x$ in (\ref{eq:target}), and at each position $r$ we draw a single label $\hat y_r\sim p_{\theta_0}(\cdot\mid w_{<r})$ at temperature one and without truncation, so that the labels follow the model distribution and the estimate targets the true rather than the empirical Fisher~\cite{martens2015optimizing,kunstner2019limitations}.
A single backward pass of $\ell=\sum_r\log p_{\theta_0}(\hat y_r\mid w_{<r})$ delivers $g_s=\partial\ell/\partial o_s$ at every position of every tensor, and over the $N$ positions of the calibration set we estimate $\widehat D_{t,f}=\frac1N\sum_{s} (g_s^\top\mathcal{E}_{t,f}\,h_s )^2$.
Since $g_s$ accumulates the scores of all label positions, each squared term contains products between different labels; these vanish in expectation because the draws $\hat y_r$ are independent given the sequence and each score has zero mean by the first Bartlett identity, so $\widehat D_{t,f}$ is an unbiased estimate of $D_{t,f}$.
Because $g_s$ and $h_s$ are evaluated at $\theta_0$, they are shared by every format, and each tensor's backward hook evaluates all $|\mathcal{F}|$ candidates from them. The format axis therefore costs one matrix product per candidate rather than an additional pass through the model. Site-specific considerations are detailed in Appendix~\ref{app:sites}.

\textbf{Constraints and resultant program:}
\label{sec:solve}
Each tensor-format pair $(t,f)$ carries a storage cost $\sigma_{t,f}$ and a latency cost $\tau_{t,f}$.
Storage is exact: BPE of the realized block layout, including scales, zero points and any auxiliary table, times the parameter count, so a format is charged what it occupies.
Latency comes from the kernel measurements of Section~\ref{sec:measurements} at the tensor's own shape, multiplied by the number of calls to that tensor per decode step, and is assumed additive across tensors. This holds to within 6\% for the \ModelQwenDense{} and \ModelQwenMoE{} allocations; the rest, from hardware effects and the compiled model graph, differs by format (FP8-block-scale configurations on \ModelLlama{} run up to 9\% slower than predicted) and can be bridged with per-format corrections fitted from a few end-to-end timings (Appendix~\ref{app:calibration}).

Both enter as $\varepsilon$-constraints, so sweeping the budgets traces a frontier in which each point is optimal for its budget pair. The program is a binary integer linear program with one variable per pair,
\begin{equation}
\label{eq:milp}
\min_{z}\;\sum_{t,f}\widehat D_{t,f}\,z_{t,f}
\quad\text{s.t.}\quad
\sum_{t,f}\sigma_{t,f}\,z_{t,f}\le \bar\sigma,\quad
\sum_{t,f}\tau_{t,f}\,z_{t,f}\le \bar\tau,\quad
\sum_{f}z_{t,f}=1\;\;\forall t .
\end{equation}
For these models this is a few thousand binaries, solved by branch-and-cut (HiGHS, zero final MIP gap) in seconds. Measurement prior to the solver requires one forward and one backward pass per-batch over the calibration set, with the per-format contractions evaluated within that pass, so the number of model passes is independent of $|\mathcal{F}|$. Algorithm~\ref{alg:alloc} in the appendix states the procedure.

Fig.~\ref{fig:alloc_bits} sweeps $\bar{\sigma}$ for Qwen3.5 35B A3B at $\bar{\tau}$ of its Q4\_K\_M counterpart. The routed experts, which hold most parameters but are sparsely active, absorb nearly all of the reduction (3.5-5.3 bpe), while the output head, attention and shared-expert projections are raised in that order; the embedding is held low until the end. Since every viable candidate already decodes faster than the K-quants (Section \ref{sec:measurements}), the decode constraint is inactive at K-quant budgets and binds only against Q4\_0, where it raises the objective by 8\% to 72\%. The speedup over K-quants is a consequence of the candidate set. Including the excluded formats has little effect on allocation under a binding decode constraint, but reduces speed when the constraint is not binding (Appendix~\ref{app:fullset}).
At every budget the best uniform format carries a 2-9$\times$ higher objective, and at the Q4\_0 budget, where it was measured, lower accuracy on the dense models (Appendix~\ref{app:ablation}). Fig.~\ref{fig:alloc_objacc} shows that the objective orders the evaluated configurations by their accuracy drop, though not in proportion, which suffices for comparing candidates.

\begin{figure}[t]
\centering
\begin{subfigure}[b]{0.49\linewidth}
\centering
\includegraphics[width=\linewidth]{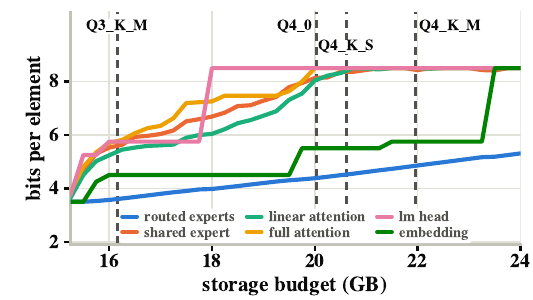}
\caption{Bit allocation for \ModelQwenMoE{}: varied $\sigma$}
\label{fig:alloc_bits}
\end{subfigure}\hfill
\begin{subfigure}[b]{0.49\linewidth}
\centering
\includegraphics[width=\linewidth]{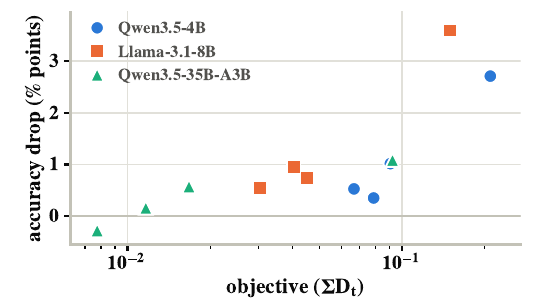}
\caption{Objective against measured accuracy}
\label{fig:alloc_objacc}
\end{subfigure}
\caption{(a) Average BPE of each tensor type of \ModelQwenMoE{} over a storage sweep at its Q4\_K\_M decode budget; dashed lines mark the four matched storage budgets. (b) Objective against the seven-benchmark (ARC-E excluded) accuracy drop from BF16 (Table~\ref{tab:results}) for every evaluated allocation.}
\label{fig:allocfrontier}
\end{figure}

\section{Evaluation}
\label{sec:results}
\textbf{Models and tasks:}
We evaluate on two dense models: \ModelQwenDense{} and \ModelLlama{} (Instruct), and on one MoE model: \ModelQwenMoE{}, spanning 4B to 35B parameters. Quantization quality is measured by three types of evaluation: (1) perplexity on WikiText-2 and C4; (2) non-reasoning accuracy on ARC-Challenge and HellaSwag; and (3) reasoning accuracy on MMLU-Redux, GSM8K, MATH-500, GPQA Diamond, and MBPP+.
Efficiency is reported on the ET-SoC-1 in terms of storage required for model weights and decode throughput in tokens per second.

\textbf{Implementation:}
The per-tensor objective $\Delta_t^\top F_t \Delta_t$ is estimated per-model from a calibration dataset comprising of self-generated and WikiText-2 sequences, and (\ref{eq:milp}) solved under the constraints of the llama.cpp runtime (Appendix~\ref{app:impl}).
Allocation recipes paired with different community baselines in the storage-throughput-accuracy space are reported with the storage budget $\sigma$ set by the baseline's size and the decode budget $\tau$ set to the baseline's decode time predicted using the same kernel timing tables used to estimate the allocation's cost.
The resulting recipes cost no more than the baseline in storage and, as predicted, in decode time by construction. Measured on the device, the recipes at the Q4\_0 budget run 3--8\% slower than Q4\_0 (Appendix~\ref{app:calibration}).
Weights are quantized by round-to-nearest using the same importance matrix the community baseline was built with, so the calibration seen by the rounding step is identical between each recipe and its baseline.
No other algorithmic preprocessing is applied to ensure fairness.
We further ensure that all quantization recipes are evaluated through one pipeline with thinking disabled.
Details of the metric and scoring mechanism used for each benchmark are reported in Appendix~\ref{app:evalconfig}.

\textbf{Baselines:}
We compare against the two deployment options available to a llama.cpp user for this accelerator.
The first is Q4\_0, which with Q8\_0 is the simplest and one of the fastest quantization formats the backend supports. It, however, is not the optimal baseline on this target as demonstrated in Table~\ref{tab:results_full} in the Appendix. A stronger single-format reference, Q4\_1\_FP8\_G32 with a Q8\_0 embedding and head, is compared in Appendix~\ref{app:strongref}.
The second are the community K-quant recipes most widely deployed with llama.cpp, at three sizes (Q3\_K\_M, Q4\_K\_S, and Q4\_K\_M), taken from the importance-matrix-calibrated community releases of \citet{unsloth_imatrix}.
K-quant presets assign formats by tensor role, through a hand-designed mixed-precision recipe, and are the natural reference for an allocator.
Their storage is the published file size and their decode time is the kernel measurement of Section~\ref{sec:measurements}, validated through end-to-end quantized model runs on ET-SoC-1.
The unquantized BF16 model is the accuracy reference.
More details on the baseline evaluation are reported in~Appendix~\ref{app:baselines}.

\begin{table}[t]
\centering
\caption{Storage, decode throughput (end to end on the ET-SoC-1, tok/s over 256 generated tokens), perplexity and mean accuracy. Each \emph{Ours} row is solved within the storage and decode budgets of the baseline above it. Accuracy columns average Tables~\ref{tab:nonreasoning} and~\ref{tab:reasoning} (GSM8K flexible extract); the last column is the seven-benchmark mean (ARC-E excluded) relative to BF16.}
\label{tab:results}
\scriptsize
\setlength{\tabcolsep}{4pt}
\begin{tabular}{llcccccccc}
\toprule
 & & \multicolumn{2}{c}{Storage} & Decode & \multicolumn{2}{c}{Perplexity $\downarrow$} & \multicolumn{3}{c}{Accuracy (\%) $\uparrow$} \\
\cmidrule(lr){3-4}\cmidrule(lr){5-5}\cmidrule(lr){6-7}\cmidrule(lr){8-10}
Model & Configuration & GB & bpw & tok/s & Wiki2 & C4 & Non-reas. & Reas. & of BF16 \\
\midrule
\multirow{5}{*}{\ModelQwenDense} & BF16      & 8.41 & 16.00 & 5.6 & 9.59 & 13.74 & 63.8 & 81.4 & 100 \\
 & Q3\_K\_M & 2.29 & 4.36 & 9.0 & \textbf{9.90} & \textbf{14.37} & 62.0 & \textbf{77.9} & 96.1 \\
 & Ours & 2.30 & 4.37 & \textbf{15.0} & 10.28 & 14.59 & \textbf{63.6} & 77.7 & \textbf{96.5} \\
 & Q4\_K\_M & 2.74 & 5.21 & 9.4 & 9.77 & \textbf{13.91} & \textbf{63.1} & 79.4 & 97.8 \\
 & Ours & 2.74 & 5.22 & \textbf{13.5} & \textbf{9.76} & 13.98 & 63.0 & \textbf{81.0} & \textbf{99.3} \\
\midrule
\multirow{5}{*}{\ModelLlama} & BF16      & 16.06 & 16.00 & 3.6 & 7.22 & 11.39 & 67.5 & 60.1 & 100 \\
 & Q3\_K\_M & 4.02 & 4.00 & 6.5 & \textbf{7.69} & \textbf{12.28} & \textbf{66.3} & \textbf{56.9} & \textbf{95.8} \\
 & Ours & 4.02 & 4.00 & \textbf{11.2} & 8.01 & 12.78 & 65.7 & 55.8 & 94.2 \\
 & Q4\_K\_M & 4.92 & 4.90 & 8.0 & 7.37 & 11.69 & 66.8 & \textbf{59.7} & \textbf{99.2} \\
 & Ours & 4.92 & 4.90 & \textbf{9.9} & \textbf{7.35} & \textbf{11.68} & \textbf{67.4} & 59.4 & 99.1 \\
\midrule
\multirow{5}{*}{\ModelQwenMoE} & BF16   & 69.32 & 16.00 & --  & 6.59 & 10.68 & 72.4 & 89.5 & 100 \\
 & Q3\_K\_M & 16.22 & 3.74 & 9.8 & \textbf{6.74} & \textbf{10.92} & \textbf{71.2} & \textbf{89.1} & \textbf{99.2} \\
 & Ours & 16.22 & 3.74 & \textbf{13.5} & 6.77 & 11.05 & 71.1 & 88.5 & 98.7 \\
 & Q4\_K\_M & 22.02 & 5.08 & 10.6 & 6.60 & 10.71 & 71.9 & 89.4 & 99.7 \\
 & Ours & 22.01 & 5.08 & \textbf{11.7} & \textbf{6.59} & 10.71 & \textbf{72.0} & \textbf{90.1} & \textbf{100.3} \\
\bottomrule
\end{tabular}
\end{table}

\begin{table}[t]
\centering
\caption{Measured comparison at the Q4\_0 budget (decode on the ET-SoC-1, tok/s). \emph{Uniform}: best single format within both budgets; \emph{storage only}: no decode constraint; \emph{re-solved}: with per-format latency corrections (Appendix~\ref{app:calibration}).}
\label{tab:q40measured}
\scriptsize
\setlength{\tabcolsep}{4pt}
\begin{tabular}{llccccc}
\toprule
Model & Configuration & GB & Decode tok/s & Wiki2 & C4 & Reas. \\
\midrule
\multirow{5}{*}{\ModelQwenDense} & Q4\_0 + Q8\_0 & 2.70 & 14.2 & 9.88 & 14.24 & 76.8 \\
 & Uniform Q4\_1\_FP8\_G32 & 2.38 & 15.3 & 10.13 & 14.45 & 77.9 \\
 & Storage only & 2.70 & 13.5 & 9.81 & 13.99 & 81.3 \\
 & Ours & 2.70 & 13.8 & 9.83 & 14.11 & 81.2 \\
 & Ours, re-solved & 2.70 & 13.7 & 9.84 & 14.12 & 79.9 \\
\midrule
\multirow{5}{*}{\ModelLlama} & Q4\_0 + Q8\_0 & 5.05 & 11.9 & 7.56 & 12.09 & 58.3 \\
 & Uniform Q4\_0 & 4.53 & 12.5 & 7.85 & 12.51 & 58.7 \\
 & Storage only & 5.05 & 9.9 & 7.33 & 11.64 & 59.0 \\
 & Ours & 5.00 & 10.9 & 7.42 & 11.77 & 59.4 \\
 & Ours, re-solved & 5.00 & 11.5 & 7.46 & 11.84 & 58.2 \\
\midrule
\multirow{4}{*}{\ModelQwenMoE} & Q4\_0 + Q8\_0 & 20.08 & 14.0 & 6.74 & 10.97 & 89.1 \\
 & Uniform IQ4\_NL & 19.58 & 14.5 & 6.63 & 10.94 & 89.3 \\
 & Storage only & 20.09 & 12.0 & 6.66 & 10.74 & 88.7 \\
 & Ours, re-solved & 20.09 & 13.5 & 6.64 & 10.79 & 88.6 \\
\bottomrule
\end{tabular}
\end{table}

\textbf{Results:}
\label{sec:mainresults}
Table~\ref{tab:results} compares each recipe with the K-quant of equal storage at a 3-bit (Q3\_K\_M) and a 4-bit (Q4\_K\_M) budget; Appendix~\ref{app:fullresults} adds the Q4\_0 and Q4\_K\_S budgets and Appendix~\ref{app:perbench} each benchmark. Every recipe decodes faster than its 3-bit and 4-bit K-quant equivalent: $1.67\times$ and $1.44\times$ on \ModelQwenDense{}, $1.72\times$ and $1.24\times$ on \ModelLlama{}, and $1.38\times$ and $1.10\times$ on \ModelQwenMoE{} respectively. The gain is largest at 3 bits, where the K-quant's two-level scales cost most to decode, and smallest on \ModelQwenMoE{}, where a third of the
decode step is non-matmul time (Appendix~\ref{app:agreement}). Accuracy stays within one point of the
K-quant in five of the six pairs ($-0.5$ to $+1.5$ points of BF16); the exception is \ModelLlama{} at 3 bits ($-1.6$), where the K-quant spends its extra decode time on a format with lower error per bit than any viable candidate (Section~\ref{sec:measurements}). Differences below about half a point are within the
item-sampling noise of the benchmarks (Appendix~\ref{app:evalconfig}).
Table~\ref{tab:q40measured} isolates the allocation at the Q4\_0 budget: the best uniform format decodes faster but is less accurate on the dense models, the storage-only assignment is as accurate but slower, and per-format latency corrections bring \ModelLlama{} to 3\% below Q4\_0's speed (Appendix~\ref{app:calibration}).

\section{Conclusion}
We treated post-training quantization as a full-stack problem on an accelerator without native sub-INT8 arithmetic, asking not which formats preserve accuracy but which of those also decode fast enough to raise throughput. Memory footprint follows from the representation and throughput from how it maps to the hardware datapath. On the ET-SoC-1, formats within
a fraction of a bit of one another differ by 1.6$\times$ in decode cost, several accuracy-competitive formats are not viable on throughput, and the ordering we measure differs from that reported on hardware with native low-precision units. Within the surviving set we allocate formats across tensors under separate storage and measured execution-time budgets, with timing coefficients taken from profiled kernels. This yields on average a 42\% increase in throughput across dense and Mixture-of-Experts models from 4B to 35B parameters at similar accuracy and storage costs. The specific rankings are measurements of these kernels on this datapath and carry over only to accelerators with comparable numerics and comparably optimized kernels; the methodology does not depend on that, since the mapping from format to achieved throughput is a property of the target, its datapath and its kernels, and must be measured rather than assumed.

\bibliographystyle{plainnat}
\bibliography{references}

\newpage

\appendix
\addtocontents{toc}{\protect\setcounter{tocdepth}{2}}
\renewcommand{\contentsname}{Appendix Contents}
\tableofcontents
\clearpage
\section{Hardware Details}
\label{sec:hardwareApdx}
\subsection{ET-SoC-1}
The Esperanto Technologies ET-SoC-1 is a high performance and low power RISC-V accelerator developed by Esperanto Technologies. It is supported by AI Foundry’s open-source ET platform publicly available under Apache License 2.0 ~\citep{aifoundry_et_platform}. It is a power-efficient accelerator which has 1088 minion RISC-V cores each with its own scalar, vector and tensor unit. Each minion core is an in-order core supporting two hardware threads and a local data cache. Two threads allow overlapping compute and communication while part of the cache can be software controlled allowing more programmer control. Each vector processing unit is 8 lanes wide with 32 bits per lane and supports both floating and integer operations. There are many custom instructions that programmers need to understand to unlock the full potential of the hardware. Each minion comes with an asynchronous tensor core that is software controlled. It allows fused multiply add operations over FP32, FP16 and INT8 numeric types.

\begin{figure}[h]
\centering
\includegraphics[width=\linewidth]{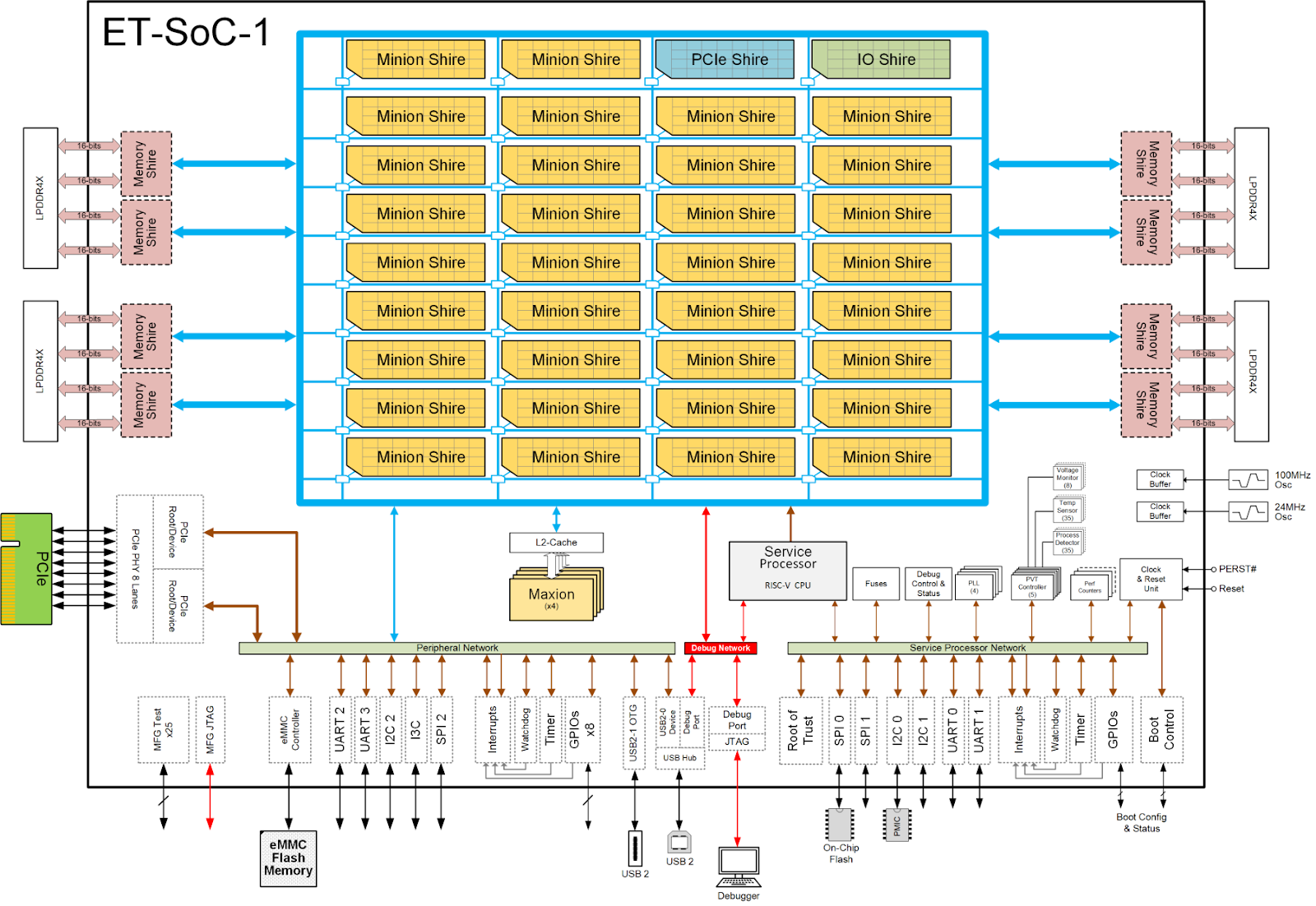}
\caption{ET-SoC-1 architecture: 1088 minion cores grouped into neighbourhoods and shires, connected by a
network-on-chip.}
\label{fig:etsoc_arch}
\end{figure}

\begin{figure}[h]
\centering
\includegraphics[width=0.5\linewidth]{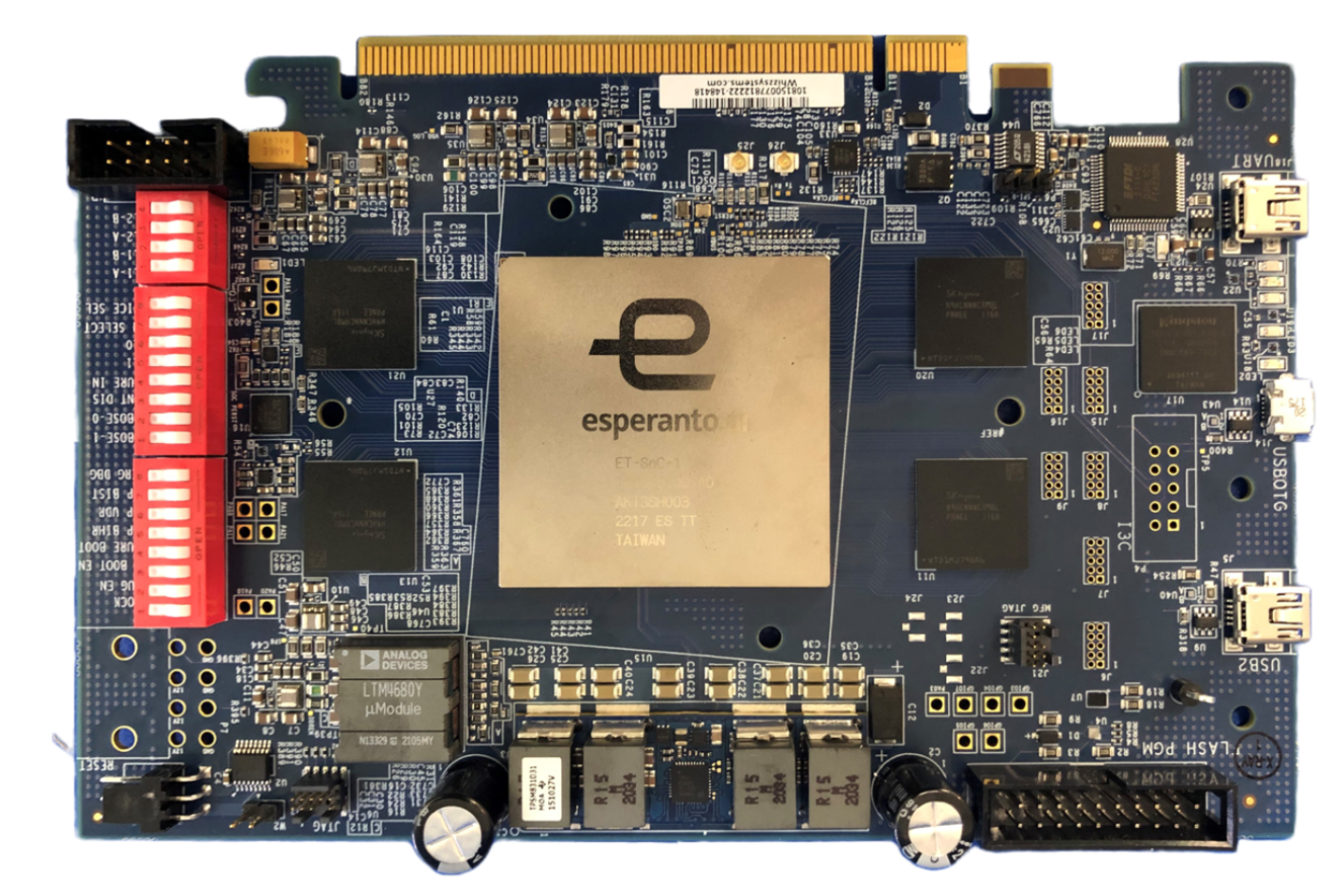}
\caption{The ET-SoC-1 PCIe card used for all measurements.}
\label{fig:etsoc_board}
\end{figure}

Figure~\ref{fig:etsoc_arch} shows how the cores are organised. 8 minions make a neighbourhood which boasts an instruction cache and cooperative load instruction serving all minions. 4 neighbourhoods make a shire. Each shire has a 4 MB fast memory which can be programmed as a cache or a software controlled local memory. It also has the message passing infrastructure to communicate and cooperate with other shires over a network-on-chip. There are a total of 34 shires on one chip giving a total of 1088 minions and 136 MB of fast local memory. 32 shires serve as the compute array while others serve as firmware and service processors. There are eight separate memory shires that interface with a total of 32GB LPDDR4X DRAM. The accelerator is deployed as a single PCIe card (Figure~\ref{fig:etsoc_board}), which runs every measurement in this paper.

\section{Kernel Level Measurements}

\subsection{Prefill \& decode}
\label{sec:prefill}
The allocation of Section~\ref{sec:precision} constrains decode only. Tables ~\ref{tab:q40shapes}, \ref{tab:q40shapes-qwen4b}, and
\ref{tab:q40shapes-llama8b} give the Q4\_0 cost of every tensor in both phases, and Table~\ref{tab:performat} gives each format's cost relative to Q4\_0 in both. The two phases differ in how much the format matters. Prefill runs on the tensor units, which consume a dequantized tile, and its dequantization is paid once per weight tile and amortized over the 512 tokens of the prompt: on the dense path every format lies within $0.96$--$1.25\times$ of Q4\_0, and all but Q6\_K lie within $0.8$--$1.2\times$ on the representative shapes of Table~\ref{tab:pershape-dense}. Decode runs on the vector units, pays dequantization once per token, and separates the same formats by $2.7$--$3.1\times$ on a single shape. The format choice is therefore a decode decision, and in the single-user regime decode is also where the time goes: a response of a
few hundred tokens spends far longer in decode than in its one prefill. The routed-expert prefill is the exception, varying more with the format than the dense path does: the 5-bit formats cost $1.38$--$1.47\times$ Q4\_0 there, against $1.04$--$1.15\times$ in expert decode. A prefill-constrained
allocation would therefore lean further toward 4-bit experts than the  decode-constrained one does, and is left to future work.

\begin{table}[t]
\centering
\caption{Measured Q4\_0 cost per tensor for \ModelQwenMoE{}, with the call count each tensor
carries in one step and its contribution to the weight path. The router is held at FP32 and
is not part of the weight path.}
\label{tab:q40shapes}
\small
\begin{tabular}{llrrrrr}
\toprule
& & & \multicolumn{2}{c}{Prefill} & \multicolumn{2}{c}{Decode} \\
\cmidrule(lr){4-5} \cmidrule(lr){6-7}
Tensor & Shape & Calls & ms/call & Total & ms/call & Total \\
\midrule
\multicolumn{7}{l}{\emph{Dense path}} \\
qkv & $8192\times2048$ & 40 & 4.420 & 176.8 & 0.169 & 6.76 \\
gate & $4096\times2048$ & 30 & 2.501 & 75.0 & 0.106 & 3.18 \\
attn\_out, lin\_out & $2048\times4096$ & 40 & 2.562 & 102.5 & 0.107 & 4.28 \\
gate, up shared expert & $512\times2048$ & 100 & 0.500 & 50.0 & 0.041 & 4.10 \\
shared expert down & $2048\times512$ & 40 & 0.460 & 18.4 & 0.041 & 1.64 \\
SSM $\alpha$, $\beta$ & $32\times2048$ & 60 & 0.337 & 20.2 & 0.040 & 2.40 \\
lm\_head & $248320\times2048$ & 1 & 172.838 & 172.8 & 4.224 & 4.22 \\
\midrule
\multicolumn{7}{l}{\emph{MoE path} (top-8 of 256 experts)} \\
expert gate, up & $512\times2048$ & 80 & 18.902 & 1512.2 & 0.125 & 10.00 \\
expert down & $2048\times512$ & 40 & 16.042 & 641.7 & 0.132 & 5.28 \\
\midrule
\multicolumn{3}{l}{Weight path} & & 2769.6 & & 41.86 \\
\bottomrule
\end{tabular}
\end{table}

\begin{table}[t]
\centering
\caption{Measured Q4\_0 cost per tensor for \ModelQwenDense{}, with the call count each tensor
carries in one step and its contribution to the weight path.}
\label{tab:q40shapes-qwen4b}
\small
\begin{tabular}{llrrrrr}
\toprule
& & & \multicolumn{2}{c}{Prefill} & \multicolumn{2}{c}{Decode} \\
\cmidrule(lr){4-5} \cmidrule(lr){6-7}
Tensor & Shape & Calls & ms/call & Total & ms/call & Total \\
\midrule
\multicolumn{7}{l}{\emph{Dense path}} \\
qkv & $8192\times2560$ & 32 & 5.230 & 167.4 & 0.206 & 6.59 \\
gate & $4096\times2560$ & 24 & 2.946 & 70.7 & 0.120 & 2.88 \\
attn\_out, lin\_out & $2560\times4096$ & 32 & 4.913 & 157.2 & 0.147 & 4.70 \\
kv & $1024\times2560$ & 16 & 0.946 & 15.1 & 0.052 & 0.83 \\
MLP gate, up & $9216\times2560$ & 64 & 11.511 & 736.7 & 0.222 & 14.21 \\
MLP down & $2560\times9216$ & 32 & 11.273 & 360.7 & 0.227 & 7.26 \\
lm\_head & $248320\times2560$ & 1 & 198.949 & 198.9 & 5.079 & 5.08 \\
\midrule
\multicolumn{3}{l}{Weight path} & & 1706.8 & & 41.56 \\
\bottomrule
\end{tabular}
\end{table}

\begin{table}[t]
\centering
\caption{Measured Q4\_0 cost per tensor for \ModelLlama{}, with the call count each tensor
carries in one step and its contribution to the weight path.}
\label{tab:q40shapes-llama8b}
\small
\begin{tabular}{llrrrrr}
\toprule
& & & \multicolumn{2}{c}{Prefill} & \multicolumn{2}{c}{Decode} \\
\cmidrule(lr){4-5} \cmidrule(lr){6-7}
Tensor & Shape & Calls & ms/call & Total & ms/call & Total \\
\midrule
\multicolumn{7}{l}{\emph{Dense path}} \\
q, attn\_out & $4096\times4096$ & 64 & 4.497 & 287.8 & 0.185 & 11.84 \\
kv & $1024\times4096$ & 64 & 1.535 & 98.2 & 0.065 & 4.16 \\
MLP gate, up & $14336\times4096$ & 64 & 22.295 & 1426.9 & 0.500 & 32.00 \\
MLP down & $4096\times14336$ & 32 & 15.031 & 481.0 & 0.493 & 15.78 \\
lm\_head & $128256\times4096$ & 1 & 192.820 & 192.8 & 4.328 & 4.33 \\
\midrule
\multicolumn{3}{l}{Weight path} & & 2486.7 & & 68.10 \\
\bottomrule
\end{tabular}
\end{table}

\begin{table}[t]
\centering
\caption{Measured kernel cost per format, relative to Q4\_0 on the same path, averaged
over models. Each model's figure weights its per-shape kernel times by the call counts of
Tables~\ref{tab:q40shapes-qwen4b}--\ref{tab:q40shapes}, giving the per-step
weight-path cost of assigning that format to every tensor on that path; the average is
geometric, since the figures are ratios. Per-model Q4\_0 references are given in those
tables. The MoE columns are \ModelQwenMoE{}'s own figure.
Below $1.00\times$ is faster than Q4\_0.}
\label{tab:performat}
\small
\begin{tabular}{lrrrrr}
\toprule
Format & bpe & Dense prefill & Dense decode & MoE prefill & MoE decode \\
 & & ($\times$) & ($\times$) & ($\times$) & ($\times$) \\
\midrule
Q3\_0 & 3.5 & 1.05 & \textbf{0.88} & 1.00 & 1.00 \\
Q4\_0 & 4.5 & 1.00 & 1.00 & 1.00 & 1.00 \\
Q5\_0 & 5.5 & \textbf{0.98} & 1.22 & 1.47 & 1.14 \\
Q8\_0 & 8.5 & 1.03 & \textcolor{gray}{1.76} & 1.10 & 1.38 \\
\midrule
Q3\_1 & 3.75 & \textbf{0.99} & \textbf{0.86} & 1.01 & \textbf{0.94} \\
Q4\_1 & 4.75 & 1.00 & 1.09 & 1.04 & \textbf{0.95} \\
Q5\_1 & 5.75 & \textbf{0.98} & 1.35 & 1.40 & 1.04 \\
\midrule
Q4\_0\_FP8 & 4.25 & \textbf{0.99} & \textbf{0.93} & 1.02 & \textbf{0.91} \\
Q4\_1\_FP8 & 4.5 & 1.00 & 1.05 & 1.03 & 1.02 \\
Q5\_0\_FP8 & 5.25 & \textbf{0.98} & 1.15 & 1.44 & 1.15 \\
Q5\_1\_FP8 & 5.5 & \textbf{0.98} & 1.28 & 1.38 & 1.09 \\
Q8\_0\_FP8 & 8.25 & \textbf{0.98} & \textcolor{gray}{1.75} & 1.09 & 1.33 \\
\midrule
QFP4\_0 & 4.5 & 1.07 & 1.04 & 1.45 & \textbf{0.97} \\
QFP8\_0 & 8.5 & 1.16 & \textcolor{gray}{2.01} & \textcolor{gray}{1.69} & \textcolor{gray}{1.86} \\
\midrule
MXINT4 & 4.25 & \textbf{0.99} & \textbf{0.93} & 1.01 & \textbf{0.92} \\
MXFP4 & 4.25 & 1.06 & 1.00 & 1.38 & \textbf{0.91} \\
MXINT8 & 8.25 & \textbf{0.98} & \textcolor{gray}{1.74} & 1.08 & 1.32 \\
\midrule
NVFP4 & 4.5 & 1.08 & 1.37 & \textcolor{gray}{1.52} & 1.31 \\
\midrule
Q2\_K & 2.625 & 1.19 & 1.47 & \textcolor{gray}{1.95} & 1.37 \\
Q3\_K & 3.4375 & 1.21 & \textcolor{gray}{2.17} & \textcolor{gray}{1.84} & \textcolor{gray}{1.74} \\
Q4\_K & 4.5 & \textbf{0.97} & 1.47 & 1.17 & \textcolor{gray}{1.55} \\
Q5\_K & 5.5 & 1.10 & \textcolor{gray}{2.24} & \textcolor{gray}{1.56} & \textcolor{gray}{2.05} \\
Q6\_K & 6.5625 & 1.25 & \textcolor{gray}{2.06} & \textcolor{gray}{2.05} & \textcolor{gray}{1.69} \\
\midrule
Q3\_CB8 & 3.75 & \textbf{0.98} & 1.18 & 1.08 & 1.35 \\
Q4\_CB16 & 4.75 & \textbf{0.99} & 1.25 & 1.07 & 1.06 \\
\midrule
IQ4\_XS & 4.25 & \textbf{0.96} & 1.37 & 1.13 & 1.20 \\
IQ4\_NL & 4.5 & \textbf{0.97} & 1.12 & 1.10 & 1.05 \\
\bottomrule
\end{tabular}
\end{table}

\subsection{Per-shape kernel measurements}
Tables~\ref{tab:pershape-dense} and~\ref{tab:pershape-moe} give the per-call kernel time on a
representative subset of the captured shapes: one large body projection of each dense model, the
largest output head, and the two routed-expert projections of \ModelQwenMoE{}. The rows are the
formats of Table~\ref{tab:performat}, which aggregates every captured shape of every model by call
count. Three regularities carry over from these shapes to the aggregate. Prefill varies little with the
format: every format but Q6\_K lies within $0.8$--$1.2\times$ of Q4\_0 on these shapes, since the
tensor units consume a dequantized tile and the dequantization is amortized over the 512 tokens of the
prompt. Decode separates the formats by $2.7$--$3.1\times$ on the same shape, and the order is stable
across models and shapes: the integer formats with an FP16, FP8 or E8M0 block scale are cheapest at
every width, and the K-quants, the 8-bit formats and QFP8\_0 are the most expensive.

\begin{table}[t]
\centering
\caption{Per-call kernel time (ms) on representative dense shapes, prefill at $N=512$ and single-token decode. One large body projection per model and the largest output head.}
\label{tab:pershape-dense}
\small
\setlength{\tabcolsep}{3.5pt}
\resizebox{\linewidth}{!}{\begin{tabular}{lrrrrrrrr}
\toprule
 & \multicolumn{4}{c}{Prefill} & \multicolumn{4}{c}{Decode} \\
\cmidrule(lr){2-5}\cmidrule(lr){6-9}
Model & \ModelQwenDense{} & \ModelLlama{} & \ModelQwenMoE{} & \ModelQwenMoE{} & \ModelQwenDense{} & \ModelLlama{} & \ModelQwenMoE{} & \ModelQwenMoE{} \\
Shape & $9216\times2560$ & $14336\times4096$ & $8192\times2048$ & $248320\times2048$ & $9216\times2560$ & $14336\times4096$ & $8192\times2048$ & $248320\times2048$ \\
Role & MLP gate, up & MLP gate, up & qkv & lm\_head & MLP gate, up & MLP gate, up & qkv & lm\_head \\
\midrule
Q3\_0 & 13.120 & 20.804 & 4.530 & 154.9 & 0.203 & 0.426 & 0.148 & 3.524 \\
Q4\_0 & 11.511 & 22.295 & 4.420 & 172.8 & 0.222 & 0.500 & 0.169 & 4.224 \\
Q5\_0 & 11.554 & 20.919 & 4.426 & 145.4 & 0.277 & 0.660 & 0.201 & 5.098 \\
Q8\_0 & 12.001 & 22.939 & 4.425 & 187.2 & 0.390 & 1.047 & 0.303 & 8.031 \\
\midrule
Q3\_1 & 11.777 & 21.783 & 4.484 & 162.0 & 0.198 & 0.414 & 0.144 & 3.447 \\
Q4\_1 & 11.617 & 21.647 & 4.418 & 173.5 & 0.245 & 0.613 & 0.179 & 4.412 \\
Q5\_1 & 11.644 & 20.986 & 4.497 & 146.1 & 0.297 & 0.781 & 0.216 & 5.505 \\
\midrule
Q4\_0\_FP8 & 11.511 & 21.864 & 4.449 & 166.8 & 0.210 & 0.477 & 0.156 & 3.837 \\
Q4\_1\_FP8 & 11.453 & 22.305 & 4.411 & 172.4 & 0.224 & 0.628 & 0.170 & 4.091 \\
Q5\_0\_FP8 & 11.636 & 20.933 & 4.414 & 144.9 & 0.255 & 0.638 & 0.187 & 4.897 \\
Q5\_1\_FP8 & 11.434 & 21.117 & 4.420 & 146.5 & 0.280 & 0.732 & 0.203 & 5.143 \\
Q8\_0\_FP8 & 11.179 & 21.270 & 4.432 & 156.1 & 0.411 & 1.026 & 0.292 & 7.798 \\
\midrule
QFP4\_0 & 13.863 & 22.348 & 4.417 & 157.5 & 0.233 & 0.564 & 0.165 & 4.121 \\
QFP8\_0 & 15.467 & 24.289 & 4.671 & 181.0 & 0.462 & 1.211 & 0.320 & 8.915 \\
\midrule
BFP4 & 11.549 & 21.854 & 4.458 & 166.9 & 0.206 & 0.483 & 0.156 & 3.817 \\
MXFP4 & 13.534 & 22.743 & 4.414 & 152.9 & 0.221 & 0.561 & 0.162 & 4.115 \\
BFP8 & 11.207 & 21.279 & 4.442 & 156.4 & 0.415 & 1.027 & 0.286 & 7.757 \\
\midrule
NVFP4 & 13.962 & 22.565 & 4.462 & 159.5 & 0.310 & 0.660 & 0.233 & 5.785 \\
\midrule
Q2\_K & 15.495 & 24.228 & 4.917 & 176.3 & 0.361 & 0.780 & 0.242 & 6.423 \\
Q3\_K & 15.905 & 24.981 & 4.967 & 183.2 & 0.542 & 1.140 & 0.365 & 9.858 \\
Q4\_K & 11.243 & 21.083 & 4.361 & 145.5 & 0.358 & 0.684 & 0.266 & 6.562 \\
Q5\_K & 14.452 & 22.284 & 4.632 & 162.5 & 0.571 & 1.047 & 0.395 & 10.639 \\
Q6\_K & 16.477 & 26.192 & 5.036 & 192.6 & 0.508 & 1.095 & 0.344 & 9.180 \\
\midrule
Q3\_CB8 & 11.151 & 21.420 & 4.397 & 160.7 & 0.287 & 0.614 & 0.198 & 5.231 \\
Q4\_CB16 & 11.421 & 21.121 & 4.446 & 164.6 & 0.301 & 0.649 & 0.207 & 5.581 \\
\midrule
IQ4\_XS & 11.232 & 21.171 & 4.431 & 136.6 & 0.327 & 0.743 & 0.227 & 5.985 \\
IQ4\_NL & 11.265 & 21.201 & 4.435 & 142.9 & 0.254 & 0.614 & 0.180 & 4.543 \\
\bottomrule
\end{tabular}}
\end{table}

\begin{table}[t]
\centering
\caption{Per-call kernel time (ms) on the routed-expert shapes of \ModelQwenMoE{} (top-8 of 256 experts per call), prefill at $N=512$ and single-token decode.}
\label{tab:pershape-moe}
\small
\begin{tabular}{lrrrr}
\toprule
 & \multicolumn{2}{c}{Prefill} & \multicolumn{2}{c}{Decode} \\
\cmidrule(lr){2-3}\cmidrule(lr){4-5}
Format & $512\times2048$ & $2048\times512$ & $512\times2048$ & $2048\times512$ \\
 & expert gate, up & expert down & expert gate, up & expert down \\
\midrule
Q3\_0 & 18.982 & 16.013 & 0.124 & 0.135 \\
Q4\_0 & 18.902 & 16.042 & 0.125 & 0.132 \\
Q5\_0 & 27.435 & 24.395 & 0.150 & 0.135 \\
Q8\_0 & 20.628 & 17.817 & 0.168 & 0.191 \\
\midrule
Q3\_1 & 19.049 & 16.083 & 0.116 & 0.126 \\
Q4\_1 & 19.727 & 16.789 & 0.122 & 0.120 \\
Q5\_1 & 26.001 & 23.122 & 0.133 & 0.131 \\
\midrule
Q4\_0\_FP8 & 19.313 & 16.444 & 0.114 & 0.119 \\
Q4\_1\_FP8 & 19.362 & 16.516 & 0.125 & 0.138 \\
Q5\_0\_FP8 & 26.724 & 23.959 & 0.150 & 0.139 \\
Q5\_1\_FP8 & 25.728 & 22.926 & 0.138 & 0.141 \\
Q8\_0\_FP8 & 20.414 & 17.618 & 0.164 & 0.179 \\
\midrule
QFP4\_0 & 26.823 & 24.186 & 0.118 & 0.136 \\
QFP8\_0 & 31.227 & 28.474 & 0.237 & 0.237 \\
\midrule
BFP4 & 19.153 & 16.287 & 0.116 & 0.118 \\
MXFP4 & 25.882 & 22.608 & 0.113 & 0.122 \\
BFP8 & 20.234 & 17.465 & 0.162 & 0.179 \\
\midrule
NVFP4 & 28.193 & 25.406 & 0.166 & 0.169 \\
\midrule
Q2\_K & 35.866 & 33.160 & 0.185 & 0.154 \\
Q3\_K & 34.043 & 31.095 & 0.232 & 0.200 \\
Q4\_K & 21.940 & 19.137 & 0.212 & 0.167 \\
Q5\_K & 28.976 & 26.217 & 0.270 & 0.243 \\
Q6\_K & 38.164 & 34.087 & 0.226 & 0.192 \\
\midrule
Q3\_CB8 & 20.031 & 17.949 & 0.187 & 0.143 \\
Q4\_CB16 & 19.844 & 17.757 & 0.132 & 0.142 \\
\midrule
IQ4\_XS & 21.201 & 18.331 & 0.156 & 0.148 \\
IQ4\_NL & 20.609 & 17.745 & 0.132 & 0.139 \\
\bottomrule
\end{tabular}
\end{table}

\subsection{Dequantization cost decomposition}
\label{sec:dequant}
Tables~\ref{tab:decomp-dense} and~\ref{tab:decomp-moe} report the decode kernel phase by phase,
which is what allows a difference between formats to be attributed to a phase rather than reported
only as a total (Fig.~\ref{fig:combined} plots the dense fetch and dequantization columns). Activation staging (22.9\,$\mu$s) and the FP32 compute (30--31\,$\mu$s) are the same for every format, so the two format-dependent phases are fetch and dequantization, and they behave in opposite ways. Fetch is a pure bandwidth transaction: it is linear in bits per element ($13.8\,\mu$s per bit, $R^2>0.999$) and formats of equal width fetch in equal time whatever their layout. Dequantization does not follow width at all: it spans 52.7\,$\mu$s (Q4\_0) to 141.7\,$\mu$s (Q3\_K) and is set by the per-block work. Two-level scales are the most expensive since each sub-block scale must itself be decoded before it can scale its elements: Q2\_K, Q3\_K, Q5\_K and Q6\_K are the four costliest formats to dequantize (97--142\,$\mu$s) at widths from 2.6 to 6.6 bits. The lookup formats follow (QFP8\_0, IQ4\_XS and Q3\_CB8 at 81--85\,$\mu$s), because neither FP8 nor a non-uniform grid has a native path and each element is reconstructed through a table.

The overlap column models the kernel as staging plus the larger of fetch and dequantization plus
compute, i.e.\ it assumes the hardware hides the shorter of the two. The model is within 16\% of the
measurement for the 4- and 5-bit integer formats. It overestimates the cheapest low-bit formats
(Q3\_0, Q3\_1 and MXFP4, by 29--38\%), and underestimates the 8-bit formats and Q4\_K--Q6\_K (ratios 0.77--0.93), where fetch and dequantization are both long. The discrepancies can be attributed to the underlying hardware scheduling mode and the nature of profiling individual components separately.

On the routed-expert kernel the same split holds with a compressed spread: per-expert calls move
little data, so fixed costs weigh more, and dequantization ranges over 47--103\,$\mu$s against a
fetch that again follows width. One asymmetry there is a kernel artefact rather than a property of
the format: the asymmetric Q5\_1 expert kernel carries an optimization (each thread reuses the
activation row across two weight rows) that the symmetric Q5\_0 kernel does not yet have, which is
why Q5\_1 decodes faster than Q5\_0 on the experts and not on the dense path.

\begin{table}[t]
\centering
\caption{Decode kernel phases on a dense $4096\times2048$ matrix-vector product ($\mu$s). Fetch streams the quantized weight from DRAM; dequantization reconstructs FP32 weights from the staged block; compute is the FP32 multiply-accumulate (30--31\,$\mu$s, identical for every format) and activation staging adds 22.9\,$\mu$s. Each phase is profiled in isolation. \emph{Overlap} models the kernel as staging $+\max(\text{fetch},\ \text{dequant}+\text{compute})$; \emph{measured} is the end-to-end kernel.}
\label{tab:decomp-dense}
\small
\setlength{\tabcolsep}{4pt}
\begin{tabular}{lrrrrrrr}
\toprule
Format & bpe & Fetch & Dequant & Raw sum & Overlap & Measured & Overlap / meas. \\
\midrule
Q3\_0 & 3.5 & 58.3 & 71.9 & 184 & 125 & 91 & 1.38 \\
Q4\_0 & 4.5 & 73.0 & 52.7 & 179 & 106 & 106 & 1.00 \\
Q5\_0 & 5.5 & 86.0 & 73.6 & 213 & 127 & 125 & 1.02 \\
Q8\_0 & 8.5 & 128.1 & 61.9 & 243 & 151 & 176 & 0.86 \\
\midrule
Q3\_1 & 3.75 & 61.5 & 62.7 & 178 & 116 & 88 & 1.32 \\
Q4\_1 & 4.75 & 76.5 & 66.1 & 196 & 120 & 107 & 1.12 \\
Q5\_1 & 5.75 & 90.5 & 78.5 & 222 & 132 & 134 & 0.98 \\
\midrule
Q4\_0\_FP8 & 4.25 & 68.8 & 55.3 & 178 & 109 & 95 & 1.14 \\
Q4\_1\_FP8 & 4.5 & 72.8 & 54.8 & 181 & 108 & 99 & 1.09 \\
Q5\_0\_FP8 & 5.25 & 83.2 & 65.7 & 202 & 119 & 111 & 1.07 \\
Q5\_1\_FP8 & 5.5 & 85.8 & 66.8 & 206 & 120 & 125 & 0.96 \\
Q8\_0\_FP8 & 8.25 & 124.2 & 63.6 & 241 & 147 & 175 & 0.84 \\
\midrule
QFP4\_0 & 4.5 & 72.7 & 65.9 & 192 & 119 & 98 & 1.22 \\
QFP8\_0 & 8.5 & 128.1 & 85.4 & 267 & 151 & 179 & 0.84 \\
\midrule
BFP4 & 4.25 & 69.0 & 53.9 & 176 & 107 & 96 & 1.12 \\
MXFP4 & 4.25 & 68.8 & 66.2 & 188 & 120 & 93 & 1.29 \\
BFP8 & 8.25 & 124.0 & 63.4 & 241 & 147 & 166 & 0.88 \\
\midrule
NVFP4 & 4.5 & 72.7 & 73.6 & 200 & 127 & 136 & 0.93 \\
\midrule
Q2\_K & 2.625 & 47.2 & 97.0 & 198 & 150 & 137 & 1.10 \\
Q3\_K & 3.4375 & 57.1 & 141.7 & 252 & 195 & 203 & 0.96 \\
Q4\_K & 4.5 & 72.8 & 77.9 & 204 & 131 & 153 & 0.86 \\
Q5\_K & 5.5 & 85.9 & 120.1 & 259 & 174 & 224 & 0.77 \\
Q6\_K & 6.5625 & 100.4 & 117.6 & 271 & 171 & 194 & 0.88 \\
\midrule
Q3\_CB8 & 3.75 & 61.5 & 80.7 & 196 & 134 & 114 & 1.18 \\
Q4\_CB16 & 4.75 & 76.6 & 71.5 & 202 & 125 & 118 & 1.06 \\
\midrule
IQ4\_XS & 4.25 & 69.4 & 82.7 & 206 & 136 & 129 & 1.06 \\
IQ4\_NL & 4.5 & 72.9 & 74.0 & 200 & 127 & 106 & 1.20 \\
\bottomrule
\end{tabular}
\end{table}

\begin{table}[t]
\centering
\caption{Decode kernel phases on the routed-expert kernel of \ModelQwenMoE{} ($\mu$s); dequantization is the per-block scale decode. Phases are profiled in isolation, \emph{measured} is the end-to-end kernel.}
\label{tab:decomp-moe}
\small
\begin{tabular}{lrrrr}
\toprule
Format & Fetch & Dequant & Compute & Measured \\
\midrule
Q3\_0 & 101 & 62 & 49 & 124 \\
Q4\_0 & 108 & 52 & 49 & 125 \\
Q5\_0 & 137 & 63 & 46 & 150 \\
Q8\_0 & 164 & 48 & 48 & 168 \\
\midrule
Q3\_1 & 98 & 61 & 49 & 116 \\
Q4\_1 & 109 & 53 & 49 & 122 \\
Q5\_1 & 125 & 67 & 47 & 133 \\
\midrule
Q4\_0\_FP8 & 102 & 56 & 50 & 114 \\
Q4\_1\_FP8 & 110 & 56 & 49 & 125 \\
Q5\_0\_FP8 & 130 & 67 & 48 & 150 \\
Q5\_1\_FP8 & 124 & 61 & 47 & 138 \\
Q8\_0\_FP8 & 158 & 47 & 48 & 164 \\
\midrule
QFP4\_0 & 111 & 58 & 42 & 118 \\
QFP8\_0 & 167 & 73 & 43 & 237 \\
\midrule
BFP4 & 100 & 55 & 50 & 116 \\
MXFP4 & 101 & 59 & 42 & 113 \\
BFP8 & 158 & 49 & 51 & 162 \\
\midrule
NVFP4 & 129 & 75 & 45 & 166 \\
\midrule
Q2\_K & 141 & 84 & 48 & 185 \\
Q3\_K & 153 & 103 & 47 & 232 \\
Q4\_K & 172 & 69 & 48 & 212 \\
Q5\_K & 192 & 85 & 48 & 270 \\
Q6\_K & 172 & 94 & 47 & 226 \\
\midrule
Q3\_CB8 & 112 & 85 & 46 & 187 \\
Q4\_CB16 & 130 & 77 & 46 & 132 \\
\bottomrule
\end{tabular}
\end{table}

\subsection{Activation quantization}
\label{sec:act_quant}
Every recipe in this paper quantizes weights only. Table~\ref{tab:actquant} gives the rationale for this choice: with
Q4\_0 weights held fixed, it varies the activation operand of the decode matrix-vector kernel and reports the per-step weight-path time of each model relative to FP32 activations.

\begin{table}[h]
\centering
\caption{Decode weight path with Q4\_0 weights, relative to FP32 activations, weighted by each
shape's call count. \emph{Q8\_0} assumes activations already arrive quantized; \emph{Q8\_0 + conv}
includes the per-token FP32$\to$Q8\_0 conversion, which is what a deployment pays.}
\label{tab:actquant}
\small
\begin{tabular}{lcccc}
\toprule
Model & FP32 (ms) & FP16 & Q8\_0 & Q8\_0 + conv \\
\midrule
\ModelQwenDense{}                & 42.1 & 1.19$\times$ & 0.98$\times$ & 1.03$\times$ \\
\ModelLlama{}                    & 67.5 & 1.32$\times$ & 1.03$\times$ & 1.06$\times$ \\
\ModelQwenMoE{}, dense path      & 26.0 & 1.10$\times$ & 0.93$\times$ & 1.12$\times$ \\
\ModelQwenMoE{}, routed experts  & 15.3 & 1.03$\times$ & 0.96$\times$ & 1.12$\times$ \\
\bottomrule
\end{tabular}
\end{table}

FP16 activations are slower on every model, by 3--32\%. The vector units have no FP16$\times$FP16
multiply, so the FP16 activation is promoted to FP32 in the inner loop while the Q4\_0 weight is still dequantized to FP32; the narrower operand removes no work and adds a conversion. INT8
activations reach the integer path, and a Q8\_0 activation that is already quantized saves up to 7\% of the weight path on \ModelQwenMoE{}. It is not a saving in practice: the activation is produced in FP32, and once its conversion to Q8\_0 is counted the kernel is 3--12\% slower than
FP32 on every model. Part of the reason is the multiply-accumulate itself: FP32 has a fused multiply-add (one operation, 32.4\,$\mu$s per $4096\times2048$ chain), while the INT32 path issues a separate multiply and add (two operations, 37.0\,$\mu$s), so the integer datapath loses on compute and also pays the FP32-to-Q8\_0 conversion.

Prefill behaves differently. The wide matrix multiplications run on the tensor units, which accept FP16, and FP16 activations roughly halve the prefill weight path ($0.51$--$0.53\times$ FP32 across the three models, conversion excluded). This paper constrains decode only
(Section~\ref{sec:prefill}), so the result is recorded here rather than used; a prefill-constrained allocation would take FP16 activations for its wide shapes. The Q8\_0 prefill kernel is not yet optimized and is not reported. Consequently, Q8\_0 activation quantization during prefill only is not considered.

\subsection{Sweeps over quantization format dimensions}

This section reports the effect of each design dimension with the others held fixed, so that a performance
difference can be attributed to a dimension rather than to a format taken as a whole.
Table~\ref{tab:iso-element} varies element dtype at fixed scale dtype and group size;
Table~\ref{tab:iso-scale} varies scale dtype at fixed element dtype and group size, including the
power-of-two case; Table~\ref{tab:iso-group} varies group size at a fixed format, and reports
storage alongside throughput because the two move together along this dimension. Where an entry is
not available the corresponding kernel does not yet exist, which is recorded rather than omitted.

\subsubsection{Group Size}
Error grows at a nearly constant rate, rising 18--31\% with each doubling of $g$. This is expected:
the block scale is set by the largest magnitude in the group, and larger groups tend to contain
larger outliers. Decode time behaves differently. Going from $g=16$ to $g=32$ halves the number of
scales and removes 21\% of the routed-expert weight path (where $g=16$ was captured) and an
estimated 6--9\% of the dense path. Past $g=32$, however, the scales are already a small share of
both the bytes fetched and the per-block work, so each further doubling buys only 0--7\%, and the
entire range from 32 to 256 is worth just 4--10\%.

The natural stopping point is where one more doubling costs more in relative error than it returns
in storage and speed combined, and here that point is $g=32$. Stepping into it saves 0.5 bits per
element (a tenth of the $g=16$ file), 6--9\% of dense decode time, and 21\% of the expert path, in
exchange for a 31\% increase in error. Every step beyond it saves at most 0.25 bits per element
(5.6\%) and at most 7\% of decode time, while error rises another 21--25\%. Taken together, the whole
range from $g=32$ to $g=256$ recovers only 0.44 bits per element. On the dense models, storage tips the balance, since the time saved by moving from $g=16$ to $g=32$ is no larger than what the later
steps save, but the storage savings are immense. Conveniently, 32 is also the block size of most llama.cpp native types in the candidate set,  so the choice is natural from a kernel support perspective as well.
\begin{table}[h]
\centering
\caption{Q4\_0 at group size $g$, relative to $g=32$. Weight error is the median relative error over
every linear tensor of \ModelQwenDense{} and \ModelLlama{} (the two agree to within 0.2\%). Decode
is the per-step weight path over the captured shapes, weighted by call count.}
\label{tab:iso-group}
\small
\setlength{\tabcolsep}{4pt}
\begin{tabular}{lcccccc}
\toprule
 & & & \multicolumn{4}{c}{Decode weight path} \\
\cmidrule(lr){4-7}
$g$ & bpe & Weight error & \ModelQwenDense{} & \ModelLlama{} & \ModelQwenMoE{} dense & \ModelQwenMoE{} MoE \\
\midrule
16  & 5.00  & 0.76$\times$ & 1.06$\times$   & 1.10$\times$   & 1.06$\times$   & 1.27$\times$ \\
32  & 4.50  & 1.00$\times$  & 1.00$\times$  & 1.00$\times$  & 1.00$\times$  & 1.00$\times$  \\
64  & 4.25  & 1.25$\times$ & 1.00$\times$ & 0.98$\times$ & 0.95$\times$ & 0.93$\times$ \\
128 & 4.125 & 1.51$\times$ & 0.95$\times$ & 0.92$\times$ & 0.94$\times$ & 0.93$\times$ \\
256 & 4.0625& 1.78$\times$ & 0.96$\times$ & 0.91$\times$ & 0.93$\times$ & 0.90$\times$ \\
\bottomrule
\end{tabular}
\end{table}

\subsubsection{Scale Datatype and Hierarchy}
Table~\ref{tab:iso-scale} holds the element fixed and changes only the block scale, at three element
types. With INT4 elements the three scales run at the same speed within 7\%: an FP8 or E8M0 scale is decoded once per block of 32, so its conversion cost is amortized, and both narrower scales save 0.25 bits per element over FP16 and are 7--9\% faster on decode. They differ sharply in error. The FP8 scale with its FP32 outer scale reproduces the FP16-scale error to within 1\%, because E4M3 keeps three mantissa bits of the block's range and the outer scale restores the dynamic range the narrow
exponent lacks. The E8M0 scale is a power of two, so the block maximum is rounded to the next power of two and up to half of the INT4 grid goes unused; its error is 75\% above Q4\_0. At 4 bits the FP8 scale is therefore a strict improvement on FP16 (smaller, faster, as accurate), and E8M0 buys the same saving at a large accuracy cost.

At 8 bits the order of the scales reverses in error. The element grid is fine enough that the scale's own quantization dominates: E8M0 and FP8 scales raise the error $2.4\times$ and $3.4\times$ over
Q8\_0, at an unchanged decode cost, since all three are bound by fetch at this width. The scale datatype is therefore a width-dependent choice, and no single narrow scale is best across the range.

With FP4 elements the scale has a larger effect on time than on the integer path. MXFP4 is as fast as Q4\_0 on dense decode and faster on the experts, at 33\% higher error than the FP16-scaled QFP4\_0. NVFP4, which pairs an FP8 scale with a group of 16 rather than 32, has the lowest FP4 error but is 31--37\% slower on decode than Q4\_0. Hierarchy matters here only through the outer scale: the FP8 rows need the FP32 per-tensor scale to reach the errors shown, and it is applied outside the inner loop, so it adds no significant time. Other factors including the group size and the FP4 elements are the major reasons for the slowdown.

\begin{table}[h]
\centering
\caption{Scale datatype varied at a fixed element datatype, group size 32 unless noted. Weight error is the median relative error over every linear tensor of \ModelQwenDense{} (\ModelLlama{} agrees to within 1\%). Kernel columns are relative to Q4\_0 (Table~\ref{tab:performat}); dequantization is the isolated phase at $4096\times2048$ ($\mu$s, Table~\ref{tab:decomp-dense}). The FP8 rows carry the per-tensor FP32 outer scale. $^{\ddagger}$NVFP4 is defined at group size 16.}
\label{tab:iso-scale}
\small
\setlength{\tabcolsep}{3.5pt}
\resizebox{\linewidth}{!}{\begin{tabular}{lllccccccc}
\toprule
Element & Scale & Format & bpe & Weight error & Dense prefill & Dense decode & MoE prefill & MoE decode & Dequant \\
\midrule
\multirow{3}{*}{INT4} & FP16 & Q4\_0 & 4.5 & $9.78\times10^{-3}$ & 1.00 & 1.00 & 1.00 & 1.00 & 52.7 \\
 & FP8 E4M3 & Q4\_0\_FP8 & 4.25 & $9.89\times10^{-3}$ & 0.99 & 0.93 & 1.02 & 0.91 & 55.3 \\
 & E8M0 & BFP4 & 4.25 & $1.71\times10^{-2}$ & 0.99 & 0.93 & 1.01 & 0.92 & 53.9 \\
\midrule
\multirow{3}{*}{INT8} & FP16 & Q8\_0 & 8.5 & $2.98\times10^{-5}$ & 1.03 & 1.76 & 1.10 & 1.38 & 61.9 \\
 & FP8 E4M3 & Q8\_0\_FP8 & 8.25 & $1.02\times10^{-4}$ & 0.98 & 1.75 & 1.09 & 1.33 & 63.6 \\
 & E8M0 & BFP8 & 8.25 & $7.16\times10^{-5}$ & 0.98 & 1.74 & 1.08 & 1.32 & 63.4 \\
\midrule
\multirow{3}{*}{FP4 (E2M1)} & FP16 & QFP4\_0 & 4.5 & $1.02\times10^{-2}$ & 1.07 & 1.04 & 1.45 & 0.97 & 65.9 \\
 & FP8 E4M3 & NVFP4$^{\ddagger}$ & 4.5 & $9.01\times10^{-3}$ & 1.08 & 1.37 & 1.52 & 1.31 & 73.6 \\
 & E8M0 & MXFP4 & 4.25 & $1.36\times10^{-2}$ & 1.06 & 1.00 & 1.38 & 0.91 & 66.2 \\
\bottomrule
\end{tabular}}
\end{table}

\subsubsection{Element Datatype}
Table~\ref{tab:iso-element} holds the scale at FP16 and the group at 32 and changes the element. Each additional integer bit divides the error by roughly 4.6 (INT3 to INT4 by 5.4, INT4 to INT5 by 4.6) for one more bit of fetch per element; on decode INT5 is 22\% slower than INT4, while INT3 is
12\% faster, the extra unpacking of a 3-bit field being cheaper than the bytes it saves. A zero point (the Qn\_1 rows) lowers the error by 22\% at every width for 0.25 bits per element, the gain of an asymmetric grid on weight distributions that are not centred at zero; its decode cost is within
the noise of the symmetric kernel at 3 bits and 9--11\% higher at 4 and 5 bits on the dense path.

On the expert path Q5\_1 is faster than Q5\_0, which is a kernel artefact (the symmetric expert
kernel lacks an activation-reuse optimization), not a property of the zero point.

Floating-point elements lose to integers of the same width on both axes. FP4 E2M1 at FP16 scale (QFP4\_0) has 5\% more error than INT4 and costs a lookup per element: 4\% slower on dense decode and 45\% slower on the expert prefill. FP8 E4M3 has $20\times$ the error of INT8 at the same 8.5 bits, since its non-uniform grid spends codes on a dynamic range the block scale already provides, and it is the slowest format of the set on decode ($2.01\times$ Q4\_0, against $1.76\times$ for Q8\_0) because neither the vector nor the tensor units take FP8 operands. On this capability class the element therefore should be an integer.

\begin{table}[h]
\centering
\caption{Element datatype varied at a fixed FP16 block scale and group size 32. Columns as in Table~\ref{tab:iso-scale}.}
\label{tab:iso-element}
\small
\setlength{\tabcolsep}{3.5pt}
\resizebox{\linewidth}{!}{\begin{tabular}{llccccccc}
\toprule
Element & Format & bpe & Weight error & Dense prefill & Dense decode & MoE prefill & MoE decode & Dequant \\
\midrule
INT3 & Q3\_0 & 3.5 & $5.32\times10^{-2}$ & 1.05 & 0.88 & 1.00 & 1.00 & 71.9 \\
INT4 & Q4\_0 & 4.5 & $9.78\times10^{-3}$ & 1.00 & 1.00 & 1.00 & 1.00 & 52.7 \\
INT5 & Q5\_0 & 5.5 & $2.13\times10^{-3}$ & 0.98 & 1.22 & 1.47 & 1.14 & 73.6 \\
INT8 & Q8\_0 & 8.5 & $2.98\times10^{-5}$ & 1.03 & 1.76 & 1.10 & 1.38 & 61.9 \\
\midrule
INT3 + ZP8 & Q3\_1 & 3.75 & $4.17\times10^{-2}$ & 0.99 & 0.86 & 1.01 & 0.94 & 62.7 \\
INT4 + ZP8 & Q4\_1 & 4.75 & $7.66\times10^{-3}$ & 1.00 & 1.09 & 1.04 & 0.95 & 66.1 \\
INT5 + ZP8 & Q5\_1 & 5.75 & $1.67\times10^{-3}$ & 0.98 & 1.35 & 1.40 & 1.04 & 78.5 \\
\midrule
FP4 E2M1 & QFP4\_0 & 4.5 & $1.02\times10^{-2}$ & 1.07 & 1.04 & 1.45 & 0.97 & 65.9 \\
FP8 E4M3 & QFP8\_0 & 8.5 & $6.10\times10^{-4}$ & 1.16 & 2.01 & 1.69 & 1.86 & 85.4 \\
\bottomrule
\end{tabular}}
\end{table}

\subsection{Kernel-to-model level measurement agreement}
\label{app:agreement}
The cost model used throughout is built from kernels measured in isolation: each tensor's per-call
time at its shape and format, multiplied by its call count per step, plus a term for everything that
is not a weight matrix product. Table~\ref{tab:agreement} checks that model against the running
model on \ModelQwenMoE{} for nine GGUF configurations, from uniform Q4\_0 through expert-only
low-bit mixes and two of our earlier allocations to the community K-quants. Decode is measured over
256 generated tokens and averaged; prefill is a single 512-token prompt, matching the $N=1$ and
$N=512$ kernel captures.

\paragraph{Residual terms} The non-matmul time (normalization, attention score computation,
the recurrent state update of the linear-attention layers, activation functions, and per-operator
synchronization) is \emph{measured}: per-operator timers placed in the model graph record it directly, at 26.4--28.0\,ms per decode step and 2.23--2.39\,s per prefill. It is nearly independent of the weight format, and it is large, 27--40\% of the decode step and 38--48\% of the
prefill. What remains unmeasured is the synchronization and cache eviction between operators that the timers do not fully capture, which appears as the gap between the profiled sum and llama.cpp's end-to-end figure. That gap is within $\pm2\%$ on decode ($0.985$--$1.021$) and between $-2\%$ and
$+5\%$ on prefill.

\paragraph{Agreement} The kernel-built estimate overpredicts the measured decode time by 1--6\% on every configuration whose weight path is made of the $QN\_0$, $QN\_1$ and codebook formats, and by 13\% on Q4\_K\_M, whose isolated K-quant kernel times run above their cost inside the model. On prefill it overpredicts by 1--8\%. The ordering it implies is consistent and used by the allocator, and the rare exceptions are pairs whose measured times differ by less than 2\%.
This holds for the configurations of Table~\ref{tab:agreement}, but not in general: inside the full model each format runs at its own fraction of its isolated kernel time. Files built from FP8-block-scale formats, which include the allocations at the Q4\_0 budget, for example, run slower relative to Q4\_0 than the kernel-built estimate predicts, and this changes comparisons between configurations, and not just absolute times. Appendix~\ref{app:calibration} measures the effect on all three models and corrects for it.

\begin{table}[h]
\centering
\caption{Kernel-to-model agreement on \ModelQwenMoE{}, per GGUF configuration. \emph{Kernel} is the step built from the isolated kernel captures (weight path by call count, plus the measured non-matmul time and router); \emph{profiled} is the sum of per-operator times measured inside the running model; \emph{measured} is llama.cpp's own end-to-end figure (decode averaged over 256 generated tokens, prefill for a 512-token prompt). All in ms. \emph{Rest} is every non-expert tensor of a linear layer.}
\label{tab:agreement}
\small
\setlength{\tabcolsep}{3.5pt}
\resizebox{\linewidth}{!}{\begin{tabular}{lrrrrrrrr}
\toprule
 & \multicolumn{4}{c}{Decode (ms per token)} & \multicolumn{4}{c}{Prefill (ms, 512 tokens)} \\
\cmidrule(lr){2-5}\cmidrule(lr){6-9}
Configuration & Kernel & Profiled & Measured & Kernel / meas. & Kernel & Profiled & Measured & Kernel / meas. \\
\midrule
Q4\_0 & 69.2 & 66.6 & 65.4 & 1.058 & 4930 & 4873 & 4642 & 1.062 \\
Q3\_0 experts, Q8\_0 rest & 86.1 & 81.9 & 81.3 & 1.059 & 4952 & 4776 & 4592 & 1.078 \\
Q3\_1 experts, Q8\_0 rest & 84.8 & 81.4 & 80.6 & 1.052 & 4954 & 4789 & 4604 & 1.076 \\
Q4\_0 experts, Q8\_0 rest & 85.9 & 82.8 & 82.0 & 1.048 & 4935 & 4875 & 4895 & 1.008 \\
Q4\_1 experts, Q8\_0 rest, F16 head & 91.1 & 88.8 & 87.0 & 1.047 & 5006 & 4852 & 4885 & 1.025 \\
Q4\_CB16 experts, Q8\_0 rest & 91.2 & 88.9 & 88.5 & 1.031 & 5178 & 5052 & 5029 & 1.030 \\
Q3\_CB8 experts, Q8\_0 rest & 91.5 & 87.8 & 87.0 & 1.052 & 5190 & 5046 & 4956 & 1.047 \\
Q4\_K\_M & 103.3 & 93.0 & 91.7 & 1.126 & 5616 & 5340 & 5373 & 1.045 \\
Q3\_K\_M & 103.5 & 102.4 & 102.0 & 1.015 & 6541 & 5983 & 6110 & 1.071 \\
\bottomrule
\end{tabular}}
\end{table}

\subsection{Latency calibration and re-solved allocations}
\label{app:calibration}
The decode constraint prices each allocation from isolated kernel times (Appendix~\ref{app:agreement}). This
appendix compares that price with end-to-end measurement for the configurations evaluated at the Q4\_0 budget,
calibrates the latency model per format, and re-solves the allocations with the calibrated costs. Decode is
measured as in Appendix~\ref{app:ondevice}.

\paragraph{Discrepancy:} For an assignment $y$, the predicted step is anchored on the measured Q4\_0 + Q8\_0 step,
$\hat T(y) = T_{\mathrm{Q4\_0}} + W(y) - W_{\mathrm{Q4\_0}}$, with $W$ the weight path built from the kernel
captures. The discrepancy is the measured step minus $\hat T(y)$, relative to $\hat T(y)$; a positive value means
the configuration runs slower than predicted. Table~\ref{tab:discrepancy} lists it for every configuration timed at the
Q4\_0 budget.

\begin{table}[h]
\centering
\caption{Measured decode at the Q4\_0 budget against the prediction from isolated kernel times, before and
after the per-format offsets of Table~\ref{tab:offsets}. Predictions are anchored on the measured Q4\_0 + Q8\_0
step (the reference row of each model); the discrepancy is the measured minus the predicted step. The re-solved
allocations were solved with the offsets, so their corrected prediction is Q4\_0's speed. Storage as counted by the
solver.}
\label{tab:discrepancy}
\scriptsize
\setlength{\tabcolsep}{4pt}
\begin{tabular}{llccccccc}
\toprule
 & & & & \multicolumn{2}{c}{Isolated kernels} & \multicolumn{2}{c}{Per-format offsets} \\
\cmidrule(lr){5-6}\cmidrule(lr){7-8}
Model & Configuration & GB & Measured tok/s & Predicted tok/s & Discrepancy & Predicted tok/s & Discrepancy \\
\midrule
\multirow{5}{*}{\ModelQwenDense} & Q4\_0 + Q8\_0 (reference) & 2.688 & 14.16 & -- & -- & -- & -- \\
 & Uniform Q4\_1\_FP8\_G32 & 2.367 & 15.30 & 15.36 & $+0.4\%$ & 15.34 & $+0.3\%$ \\
 & Storage only & 2.688 & 13.52 & 13.57 & $+0.4\%$ & 13.51 & $-0.1\%$ \\
 & Ours & 2.688 & 13.79 & 14.18 & $+2.9\%$ & 13.79 & $0.0\%$ \\
 & Ours, re-solved & 2.688 & 13.70 & 14.11 & $+3.0\%$ & 14.16 & $+3.4\%$ \\
\midrule
\multirow{6}{*}{\ModelLlama} & Q4\_0 + Q8\_0 (reference) & 5.041 & 11.90 & -- & -- & -- & -- \\
 & Uniform Q4\_0 & 4.517 & 12.48 & 12.52 & $+0.3\%$ & 12.52 & $+0.3\%$ \\
 & Uniform IQ4\_NL & 4.517 & 10.80 & 10.69 & $-1.0\%$ & 10.69 & $-1.0\%$ \\
 & Storage only & 5.041 & 9.90 & 10.13 & $+2.4\%$ & 9.71 & $-1.9\%$ \\
 & Ours & 4.990 & 10.91 & 11.91 & $+9.2\%$ & 10.80 & $-1.0\%$ \\
 & Ours, re-solved & 4.991 & 11.54 & 11.91 & $+3.2\%$ & 11.90 & $+3.1\%$ \\
\midrule
\multirow{4}{*}{\ModelQwenMoE} & Q4\_0 + Q8\_0 (reference) & 20.035 & 14.00 & -- & -- & -- & -- \\
 & Uniform IQ4\_NL & 19.53 & 14.50 & 14.45 & $-0.4\%$ & 13.96 & $-3.7\%$ \\
 & Storage only & 20.035 & 12.00 & 12.25 & $+2.1\%$ & 12.04 & $+0.3\%$ \\
 & Ours, re-solved & 20.035 & 13.50 & 14.08 & $+4.3\%$ & 14.00 & $+3.7\%$ \\
\bottomrule
\end{tabular}
\end{table}

Against the isolated kernels, the uniform configurations and the storage-only assignments land within $2.4\%$ of the
prediction. On the dense models the original allocations run $2.9\%$ and $9.2\%$ slower than
predicted. When the decode budget binds, the solver fills most of the parameters with FP8-block-scale formats
($78\%$ and $89\%$ in the original allocations of \ModelQwenDense and \ModelLlama\unskip), and these cost more in
the full model, relative to Q4\_0, than in isolation: on \ModelLlama\unskip, uniform Q4\_0 and IQ4\_NL land
within $1\%$ of the prediction, while the original allocation runs $9.2\%$ slower. A model that stays
additive over tensors, with one correction per format, reproduces the measurements (below), so the error lies in
the extension of isolated per-format costs to the model rather than in the additivity assumed in
Section~\ref{sec:precision}.

\paragraph{Per-format offsets:} For each model we fit
\[
T_{\mathrm{meas}}(y) - \hat T(y) \;=\; b \;+\; \textstyle\sum_f n_f(y)\,\delta_f ,
\]
where $n_f(y)$ is the number of kernel calls per step in format family $f$, $\delta_f$ the per-call offset of that
family relative to the FP16-scale integer formats (Q4\_0, Q4\_1\_X, Q5\_0, Q5\_1\_X), and $b$ absorbs what is
common to all configurations of the model; on \ModelQwenMoE a family's offset may differ between the dense path and the routed experts.
The fit uses every timed configuration of the model, and keeps a family only where the timings identify it.
Table~\ref{tab:offsets} gives the offsets. On \ModelQwenDense they are tens of microseconds per call and partly
cancel. On \ModelLlama the FP8-block-scale kernels carry $+38$ to $+45\,\mu$s per call, about $8$\,ms on the
roughly 200 FP8 kernels of the original allocation, which accounts for most of its discrepancy. On
\ModelQwenMoE{} the nine timed configurations identify two terms, FP8-block-scale formats on the dense path ($+14\,\mu$s) and
IQ4\_NL on the routed experts ($+30\,\mu$s); most of its discrepancy is common to all mixed configurations. With the
offsets, the uniform and storage-only configurations and the original allocations land within $2\%$ of the prediction on the dense models and
within $0.7\%$ on \ModelQwenMoE\unskip, except its uniform IQ4\_NL configuration ($-3.7\%$; Table~\ref{tab:discrepancy}).
The re-solves below used the offsets fitted on the timings available when they were solved; a re-fit on all timed
configurations agrees within the standard errors, except for the 3-bit formats on \ModelQwenDense\unskip.

\begin{table}[h]
\centering
\caption{Per-call decode offsets ($\mu$s, $\pm$ one standard error) relative to the FP16-scale integer formats.
\emph{Used}: the fit the re-solved allocations were solved with. \emph{Re-fit}: the same fit on all timed configurations.
On \ModelLlama a single FP8 term is fitted; on \ModelQwenMoE\unskip, FP8 on the dense path and IQ4\_NL on the
routed experts. --: not fitted, no correction.}
\label{tab:offsets}
\scriptsize
\setlength{\tabcolsep}{4pt}
\begin{tabular}{lcccccc}
\toprule
 & \multicolumn{2}{c}{\ModelQwenDense} & \multicolumn{2}{c}{\ModelLlama} & \multicolumn{2}{c}{\ModelQwenMoE} \\
\cmidrule(lr){2-3}\cmidrule(lr){4-5}\cmidrule(lr){6-7}
Format family & Used & Re-fit & Used & Re-fit & Used & Re-fit \\
\midrule
Q4\_0\_FP8, Q4\_1\_FP8 & $0 \pm 2$ & $0 \pm 5$ & \multirow{2}{*}{$+45 \pm 6$} & \multirow{2}{*}{$+38 \pm 5$} & \multirow{2}{*}{$+14 \pm 6$ (dense)} & \multirow{2}{*}{$+9 \pm 6$ (dense)} \\
Q5\_0\_FP8, Q5\_1\_FP8 & $+8 \pm 2$ & $+7 \pm 5$ & & & & \\
IQ4\_NL & $-11 \pm 2$ & $-13 \pm 10$ & -- & -- & $+30 \pm 15$ (experts) & $+18 \pm 13$ (experts) \\
Q8\_0 & $+26 \pm 9$ & $+9 \pm 31$ & -- & -- & -- & -- \\
BFP4 & $+46 \pm 11$ & $+49 \pm 32$ & -- & -- & -- & -- \\
3-bit (Q3\_0, Q3\_1, Q3\_CB8) & $-20 \pm 9$ & $-3 \pm 12$ & -- & -- & -- & -- \\
\midrule
Residual RMS (ms) & 0.26 & 0.84 & 1.48 & 1.40 & 1.01 & 1.20 \\
\bottomrule
\end{tabular}
\end{table}

\paragraph{Re-solved allocations:} We re-solved each model at the Q4\_0 storage with the offsets added to each
tensor's time coefficient; the decode budget is the Q4\_0 + Q8\_0 recipe's step under the same offsets, so each
allocation is predicted at Q4\_0's speed. Accuracy is in Table~\ref{tab:q40companion}. The solver moves away from the
underpriced formats: on \ModelLlama from $89\%$ of the parameters in FP8-block-scale formats to mostly Q4\_0 and
Q5\_0. The gap to Q4\_0 narrows from $8.3\%$ to $3.0\%$ (11.54 tok/s), and the perplexity gain over the recipe is
kept (WikiText-2 7.46 against 7.56). On \ModelQwenDense\unskip, where the original allocation is already within
$2.6\%$, it does not improve ($3.2\%$). On \ModelQwenMoE\unskip, the re-solved allocation ($D = 0.0257$) decodes at 13.50 tok/s, $3.6\%$ below Q4\_0's 14.00,
with WikiText-2 6.64 against the recipe's 6.74.

The corrected model under-predicts the re-solved configurations by $3.1$--$3.7\%$ (Table~\ref{tab:discrepancy}). This follows
from solving against estimated costs. Every estimate carries a per-format, per-shape error that averages out over
arbitrary configurations, but a solver whose budget binds selects the formats whose cost is understated, so the errors over
the formats it picks do not average out.
Timing every format at every tensor shape inside the running model graph, rather than in isolation, would capture
the operator fusion, caching and synchronization effects that the isolated kernels miss and would likely close the
remaining gap; this requires a quantized model per format, each built and profiled on the device. Isolated kernels
are much quicker to measure, with a standalone harness timing each format and shape directly and no model to
build, and they mostly suffice for the allocator: its decode constraint depends only on cost differences between
formats, so terms common to every format cancel (Appendix~\ref{app:agreement}), and the uncorrected predictions
place the uniform configurations and the storage-only assignments within $2.4\%$ of the measured decode. Where they do not,
as near Q4\_0's speed, offsets fitted from a few end-to-end timings per model bring the prediction to within $2\%$
on the dense models, without a full in-model sweep.

\paragraph{Why the margin to Q4\_0 is narrow:} Q4\_0 is among the fastest formats on this datapath
(Table~\ref{tab:fastformats}). On the dense path, every format that decodes as fast as Q4\_0 or faster stores
fewer bits per weight, and all but one carry markedly more error. The exception, Q4\_0\_FP8, matches Q4\_0's
error at 0.25 fewer bits, but on \ModelLlama its kernel-level advantage does not survive in the full model: with a
Q8\_0 embedding and head it decodes at 11.60 against Q4\_0's 11.90 tok/s at $4.3\%$ less storage. Every format
more accurate than Q4\_0 is $5$--$76\%$ slower on the dense path. An allocation held to Q4\_0's measured speed at
Q4\_0's storage therefore has little room to spend bits. On the routed-expert path Q4\_1 is both faster and more accurate than Q4\_0, likely
the same expert-kernel difference noted for Q5\_1 beside Table~\ref{tab:iso-element}.

\begin{table}[h]
\centering
\caption{Formats that decode at or below Q4\_0's time. Times from Table~\ref{tab:catalogue}; error is the
median relative weight error, which agrees between \ModelQwenDense and \ModelLlama\unskip. Every format more
accurate than Q4\_0 is slower on the dense path ($1.05$--$1.76\times$).}
\label{tab:fastformats}
\scriptsize
\setlength{\tabcolsep}{5pt}
\begin{tabular}{llccc}
\toprule
Path & Format & Bits per weight & Decode time ($\times$ Q4\_0) & Weight error ($\times$ Q4\_0) \\
\midrule
Dense & Q3\_1\_X & 3.75 & 0.86 & 4.3 \\
 & Q3\_0 & 3.50 & 0.88 & 5.4 \\
 & Q4\_0\_FP8 & 4.25 & 0.93 & 1.01 \\
 & BFP4 & 4.25 & 0.93 & 1.75 \\
 & MXFP4 & 4.25 & 1.00 & 1.39 \\
\midrule
Routed experts & Q4\_1\_X & 4.75 & 0.95 & 0.78 \\
\bottomrule
\end{tabular}
\end{table}

\section{Mixed Precision Allocator assumptions and derivations}
\label{app:assumptions}
This appendix states the assumptions behind the objective of Section~\ref{sec:precision}, proves the
identities used there, compares the label and context choices available for estimating it, and
specializes it to sites that are not ordinary linear layers. The procedure itself is Algorithm~\ref{alg:alloc} in Appendix~\ref{app:alloc_impl}.

\subsection{Notation}
\label{app:notation}
We follow the notation in Section~\ref{sec:precision} here. A calibration sequence $w_{1:n}$ supplies one context
$x=w_{<r}$ per position $r$, whose next token is distributed as $p_{\theta_0}(\cdot\mid x)$. Within a context, tensor $t$ is applied at every position $s$, with input $h_s$, output $o_s=W_th_s$, and score $g_s=\partial\log p_{\theta_0}(y\mid x)/\partial o_s$. For a format $f$ we write
\[
a_s=g_s^\top\mathcal{E}_{t,f}\,h_s,
\qquad
\Phi(p)=\operatorname{diag}(p)-pp^\top ,
\]
where $\Phi(p)$ is the covariance of a one-hot label drawn from $p$. The expectation $\mathrm{E}_x$ is
the average over the $N$ contexts of the calibration set, so every per-tensor quantity is a per-token
average.

The objective omits the factor $\tfrac12$ of the expansion: $D_{t,f}$ is twice the predicted
contribution to (\ref{eq:target}). The factor is common to every $(t,f)$ and leaves the solution of
Eq.~(\ref{eq:milp}) unchanged; wherever a predicted divergence is quoted, it is $D/2$.

\subsection{Assumptions}
\label{app:assumptionlist}

\begin{assumption}[Local quadraticity]
\label{as:quad}
$L(\theta_0+\Delta)$ is represented by its second-order expansion about $\theta_0$
(Proposition~\ref{prop:fisher}); the $O(\lVert\Delta\rVert^{3})$ remainder is discarded.
\end{assumption}
The second-order expansion of a loss about trained weights is the standard basis for curvature-based compression, from the saliency criteria of Optimal Brain Damage and Optimal
Brain Surgeon~\citep{NIPS1989_6c9882bb,Hassibi1993OptimalBS} to mixed-precision allocation by Hessian sensitivity~\citep{dong2019hawq,yao2020hawqv2,yao2021hawqv3} and second-order rounding
and reconstruction~\citep{nagel2020adaround,li2021brecq,frantar2023gptq}. Those works assume the
first-order term is negligible because the weights sit near a minimum of the training loss. Here it
vanishes identically, since $\theta_0$ is the reference of its own divergence (Proposition~\ref{prop:fisher}), so the expansion discards only the cubic and higher terms. These
terms shrink relative to the quadratic one as the perturbation shrinks, so the approximation is
tightest at the higher bit-widths and weakest at the lowest candidates in $\mathcal{F}$.

\begin{assumption}[Block-diagonal Fisher]
\label{as:sep}
The cross-tensor terms of $\Delta^\top F\Delta$ are discarded, so the objective is additive over
tensors.
\end{assumption}

Partitioning $\Delta$ by tensor,
\begin{equation}
\tfrac12\Delta^\top F\Delta\;=\;\tfrac12\sum_t\Delta_t^\top F_{tt}\Delta_t\;+\;\tfrac12\sum_{t\neq t'}\Delta_t^\top F_{tt'}\Delta_{t'} ,
\label{eq:sep}
\end{equation}
and the objective retains the first sum only. The reason is structural. A per-tensor cost that depended on the rest of the assignment would make the objective quadratic in $z$; the program would cease to be linear, and one coefficient table could no longer serve every budget on the frontier with optimality guarantees. The same block-diagonal treatment underlies curvature approximations for neural networks generally~\citep{martens2015optimizing} and every integer-programming formulation of mixed-precision allocation we are aware of, which score each layer or block in isolation and sum the scores~\citep{dong2019hawq,yao2021hawqv3,guan2024aptq,li2023llmmq,duanmu2025mxmoe}. The discarded term has indefinite sign, and we do not bound it here.

\begin{assumption}[Cross-position independence]
\label{as:pos}
Within a context, the products $a_sa_{s'}$ with $s\neq s'$ are discarded.
\end{assumption}

Because $W_t$ is shared across positions, the exact quadratic form is the second moment of the sum
$\sum_sa_s$ (Proposition~\ref{prop:block}). The discarded products are nonzero wherever a
sequence-mixing layer (attention, or the linear-attention layers of the Qwen3.5 models) lies
downstream of $t$: sites $s$ and $s'$ both perturb later outputs, and the divergence there is quadratic
in the sum of those perturbations. The products vanish for the language-model head
(Proposition~\ref{prop:head}) and for any tensor downstream of the last sequence-mixing layer.

Treating the positions of a weight-shared layer as independent samples is the standard simplification in curvature estimation for such layers. It is the spatially uncorrelated
derivatives assumption of Kronecker-factored curvature for convolutions~\citep{grosse2016kfc}, similar to the setting in which the weight-sharing dimension is treated like the batch dimension~\citep{eschenhagen2023kfac}, and the per-token treatment of weight-shared layers in~\citep{sharedWeightHessian}. Two features limit its effect here. It is exact at the head, which alone carries a large share of the objective, and at every tensor past the last sequence-mixing layer. Elsewhere, only the part of the discarded mass that varies across tensors changes the allocation, since a factor common to all tensors cancels in Eq.~(\ref{eq:milp}). We do not bound that variation.

\begin{assumption}[Fixed routing]
\label{as:route}
In Mixture-of-Experts layers, top-$k$ membership is held at its full-precision value.
\end{assumption}

The gate scores are differentiable and enter through the gradient (Proposition~\ref{prop:moe}), but
membership is piecewise constant in the router input: a change in which experts are selected is a
discontinuity the expansion does not represent. The router itself is held unquantized
(Appendix~\ref{app:impl}), so such changes arise only through perturbations of its input.

In summary, the objective rests on Assumptions~\ref{as:quad}--\ref{as:route}: the first three are
standard in curvature-based allocation, the head is exact under the first two alone, and the fourth is inherent to any perturbation analysis around fixed routing.

\paragraph{Definitional choices.}
Two further choices define the objective. The contexts of (\ref{eq:target}) are calibration prefixes under teacher forcing, so the objective is the divergence on that context distribution; a deployed model conditions on its own generations instead, and the self-generated half of the calibration set moves the context distribution toward that regime. The labels are drawn from $p_{\theta_0}$, which introduces variance but no bias (Proposition~\ref{prop:unbiased}).

\subsection{Derivations}
\label{app:proofs}

\begin{proposition}[Second-order form]
\label{prop:fisher}
$L(\theta_0)=0$, $\nabla_\theta L(\theta_0)=0$, and $\nabla^2_\theta L(\theta_0)=F$ with
$F=\mathrm{E}_x\mathrm{E}_{y\sim p_{\theta_0}}\big[\nabla_\theta\log p_{\theta_0}(y\mid x)\,\nabla_\theta\log p_{\theta_0}(y\mid x)^\top\big]$.
Under Assumption~\ref{as:quad}, therefore, $L(\theta_0+\Delta)=\tfrac12\Delta^\top F\Delta$.
\end{proposition}
\begin{proof}
Write $L(\theta)=\mathrm{E}_x\sum_yp_{\theta_0}(y\mid x)\big[\log p_{\theta_0}(y\mid x)-\log p_\theta(y\mid x)\big]$,
which is zero at $\theta_0$. Differentiating,
$\nabla_\theta L=-\mathrm{E}_x\sum_yp_{\theta_0}\nabla_\theta\log p_\theta$; at $\theta_0$ this is
$-\mathrm{E}_x\nabla_\theta\sum_yp_\theta\big|_{\theta_0}=-\mathrm{E}_x\nabla_\theta1=0$, the first
Bartlett identity. Differentiating again,
$\nabla^2_\theta L=-\mathrm{E}_x\sum_yp_{\theta_0}\nabla^2_\theta\log p_\theta$. Using
$\nabla^2\log p=\nabla^2p/p-\nabla\log p\,\nabla\log p^\top$ and $\sum_y\nabla^2p_\theta=0$, at
$\theta_0$ this equals $F$, the second Bartlett identity.
\end{proof}

\begin{proposition}[Block form at a linear site]
\label{prop:block}
For a tensor $t$ applied at positions $s$ of a context $x$,
\begin{enumerate}
\item[(i)] $F_{tt}=\mathrm{E}_x\mathrm{E}_{y\sim p_{\theta_0}}\big[\sum_{s,s'}(h_sh_{s'}^\top)\otimes(g_sg_{s'}^\top)\big]$;
\item[(ii)] $\operatorname{vec}(\mathcal{E}_{t,f})^\top F_{tt}\operatorname{vec}(\mathcal{E}_{t,f})=\mathrm{E}_x\mathrm{E}_{y\sim p_{\theta_0}}\big[\big(\sum_sa_s\big)^2\big]$;
\item[(iii)] under Assumption~\ref{as:pos}, the per-tensor cost is
$D_{t,f}=\mathrm{E}_x\mathrm{E}_{y\sim p_{\theta_0}}\big[\sum_sa_s^2\big]$.
\end{enumerate}
\end{proposition}
\begin{proof}
Since $o_s=W_th_s$ at every position, $\partial\log p/\partial(W_t)_{ij}=\sum_sg_{s,i}h_{s,j}$, so
$\nabla_{W_t}\log p=\sum_sg_sh_s^\top$ and $\operatorname{vec}(\nabla_{W_t}\log p)=\sum_sh_s\otimes g_s$.
Its outer product is $\sum_{s,s'}(h_s\otimes g_s)(h_{s'}\otimes g_{s'})^\top=\sum_{s,s'}(h_sh_{s'}^\top)\otimes(g_sg_{s'}^\top)$,
which gives (i). For (ii), $(B\otimes C)\operatorname{vec}(A)=\operatorname{vec}(CAB^\top)$, so
$\operatorname{vec}(A)^\top(B\otimes C)\operatorname{vec}(A)=\operatorname{tr}(A^\top CAB^\top)$. With
$A=\mathcal{E}_{t,f}$, $B=h_sh_{s'}^\top$ and $C=g_sg_{s'}^\top$ this is
$(g_s^\top\mathcal{E}_{t,f}h_s)(g_{s'}^\top\mathcal{E}_{t,f}h_{s'})=a_sa_{s'}$, and summing over
$s,s'$ gives $(\sum_sa_s)^2$. Item (iii) is (ii) with the terms $s\neq s'$ removed.
\end{proof}

\begin{proposition}[Unbiasedness of the sampled estimator]
\label{prop:unbiased}
Let $\hat y_r\sim p_{\theta_0}(\cdot\mid w_{<r})$ be drawn independently at every position of a
calibration sequence, let $\ell=\sum_r\log p_{\theta_0}(\hat y_r\mid w_{<r})$, and let
$g_s=\partial\ell/\partial o_s$. Then the estimator $\widehat D_{t,f}$ of Section~\ref{sec:precision}
satisfies $\mathrm{E}[\widehat D_{t,f}]=D_{t,f}$.
\end{proposition}
\begin{proof}
By linearity, $g_s=\sum_rg^{(r)}_s$ with $g^{(r)}_s=\partial\log p_{\theta_0}(\hat y_r\mid w_{<r})/\partial o_s$,
which is the score of Proposition~\ref{prop:block} for the context $x=w_{<r}$ and label $\hat y_r$,
and is zero at sites outside that context. We write accordingly $a_s=\sum_ra^{(r)}_s$. Given the sequence,
$a^{(r)}_s$ depends on $\hat y_r$ alone and has zero mean, since
$\mathrm{E}_{\hat y_r}[\partial\log p/\partial o_s]=\partial\big(\sum_yp\big)/\partial o_s=0$. The
labels are independent, so $\mathrm{E}[a^{(r)}_sa^{(q)}_s]=0$ for $r\neq q$ and
\[
\mathrm{E}\Big[\sum_sa_s^2\Big]=\sum_r\mathrm{E}_{\hat y_r}\Big[\sum_s\big(a^{(r)}_s\big)^2\Big],
\]
which is the sum over the contexts $w_{<r}$ of the per-context cost of Proposition~\ref{prop:block}(iii).
Dividing by the number of contexts $N$ gives $D_{t,f}$.
\end{proof}

The argument removes products between different \emph{label} positions only, which vanish exactly.
Products between different \emph{site} positions within one label's term do not vanish; they are the
terms discarded by Assumption~\ref{as:pos}. Explicitly, with $u_r=e_{\hat y_r}-p_r$ the score at the
logits of position $r$ and $\zeta_{r,s}$ the perturbation of those logits caused by $\mathcal{E}_{t,f}h_s$,
$a^{(r)}_s=u_r^\top\zeta_{r,s}$ and $\mathrm{E}\big[(a^{(r)}_s)^2\big]=\zeta_{r,s}^\top\Phi(p_r)\zeta_{r,s}$
(Proposition~\ref{prop:head}).

\begin{proposition}[Closed form at the language-model head]
\label{prop:head}
At the head, $o_s$ is the logit vector at position $s$. With $\zeta_s=\mathcal{E}_{t,f}h_s$,
\begin{equation}
\mathrm{E}_{\hat y_s\sim p_s}\!\left[g_sg_s^\top\right]=\Phi(p_s),
\qquad
\mathrm{E}_{\hat y_s\sim p_s}\!\left[a_s^2\right]=\sum_ip_{s,i}\zeta_{s,i}^2-\Big(\sum_ip_{s,i}\zeta_{s,i}\Big)^{2},
\label{eq:softmaxfisher}
\end{equation}
and $\mathrm{E}[a_sa_{s'}]=0$ for $s\neq s'$. The head's cost is therefore exact under
Assumptions~\ref{as:quad} and~\ref{as:sep} alone.
\end{proposition}
\begin{proof}
The head at position $s$ affects only the prediction at $s$, so $g_s=e_{\hat y_s}-p_s$. Using
$\sum_yp_ye_y=p$ and $\sum_yp_ye_ye_y^\top=\operatorname{diag}(p)$,
$\mathrm{E}[g_sg_s^\top]=\sum_yp_y(e_y-p)(e_y-p)^\top=\operatorname{diag}(p)-pp^\top$. Then
$\mathrm{E}[(g_s^\top\zeta_s)^2]=\zeta_s^\top\Phi(p_s)\zeta_s$, which expands to the right-hand side.
For $s\neq s'$, $a_s$ and $a_{s'}$ depend on distinct, independent labels and each has zero mean.
\end{proof}

\begin{proposition}[Routed experts]
\label{prop:moe}
Let a layer compute $\sum_{e\in\mathrm{topk}(s)}\pi_e(s)\,V_e\,\phi(U_eh_s)$, with router score
$\pi_e$, input projection $U_e$ (gate and up), activation $\phi$ and output projection $V_e$, and let
$g^{\mathrm{L}}_s$ be the score at the layer output. Under Assumption~\ref{as:route}:
\begin{enumerate}
\item[(i)] the score at $V_e$'s output is $\pi_e(s)\,g^{\mathrm{L}}_s$ on tokens routed to $e$ and zero
otherwise;
\item[(ii)] the score at $U_e$'s output is $J_\phi(U_eh_s)^\top V_e^\top\pi_e(s)\,g^{\mathrm{L}}_s$ on
routed tokens and zero otherwise, with $J_\phi$ the Jacobian of $\phi$;
\item[(iii)] for the tensor $t$ stacking one matrix per expert, Proposition~\ref{prop:block} applies
with
$a_s=\sum_{e\in\mathrm{topk}(s)}g_{e,s}^\top\mathcal{E}_{t,f,e}\,h_{e,s}$, where $g_{e,s}$ and
$h_{e,s}$ are the score and input of expert $e$'s matrix on token $s$.
\end{enumerate}
\end{proposition}
\begin{proof}
Items (i) and (ii) are the chain rule: expert $e$'s output enters the layer output only through the
scalar $\pi_e(s)$ and only when $e\in\mathrm{topk}(s)$. For (iii), the stacked tensor's parameter
vector is the concatenation of the experts', so the inner product of $\operatorname{vec}(\mathcal{E}_{t,f})$
with its gradient is $\sum_s\sum_eg_{e,s}^\top\mathcal{E}_{t,f,e}h_{e,s}$, and the proof of
Proposition~\ref{prop:block} applies term by term.
\end{proof}

Routing frequency and gate strength therefore enter through the gradient rather than through a
separately constructed importance weight: an expert selected on few tokens, or with small $\pi_e$,
contributes proportionally less. Unrouted tokens contribute nothing, so dividing by $N$ keeps
expert and dense costs commensurate.

\begin{proposition}[Output MSE as the isotropic-score case]
\label{prop:mse}
Conditional on the context, $\mathrm{E}_y[a_s^2\mid x]=\zeta_s^\top\mathrm{E}_y[g_sg_s^\top\mid x]\,\zeta_s$
with $\zeta_s=\mathcal{E}_{t,f}h_s$. Replacing $\mathrm{E}_y[g_sg_s^\top\mid x]$ by $I$ in $D_{t,f}$
gives the layer output error $\mathrm{E}_x\sum_s\lVert\mathcal{E}_{t,f}h_s\rVert^2$.
\end{proposition}
\begin{proof}
Given $x$, $\zeta_s$ is fixed and $a_s=g_s^\top\zeta_s$, so
$\mathrm{E}_y[a_s^2\mid x]=\zeta_s^\top\mathrm{E}_y[g_sg_s^\top\mid x]\zeta_s$. With the identity in place
of the conditional second moment this is $\lVert\zeta_s\rVert^2$.
\end{proof}

Output MSE is thus the objective obtained by asserting that every output direction of every tensor is
propagated to the model output equally. The assertion fails across tensors, whose scores differ in
norm by orders of magnitude, and within a tensor, whose score is anisotropic across output channels.

\subsection{Non-standard sites}
\label{app:sites}

Three sites are not ordinary matrix products over a calibration activation. Each is handled by
specializing Proposition~\ref{prop:block} rather than by a separate construction.

\paragraph{Language-model head}
Proposition~\ref{prop:head} evaluates the head in closed form from $p_s$ and $h_s$, with no sampling
variance and no discarded cross-position terms; it needs no backward pass.

\paragraph{Routed experts}
Proposition~\ref{prop:moe} gives the expert scores from the layer-output score $g^{\mathrm{L}}_s$, the
routing, and the unquantized expert weights. The pass therefore retains the layer input, $g^{\mathrm{L}}_s$
and the routing for each MoE layer, and the expert contributions are evaluated from them after the
pass, once per expert and format. This avoids rebuilding every expert's $\mathcal{E}_{t,f,e}$ in each
calibration batch, which would dominate the cost for tensors holding most of the parameters.

\paragraph{Embedding}
Writing the embedding as $o_s=W^\top e_{j_s}$, with $W\in\mathbb{R}^{V\times H}$ and $e_{j_s}$ the one-hot
of the token at position $s$, places it in the form of Proposition~\ref{prop:block} with input
dimension $V$. Under Assumption~\ref{as:pos},
\begin{equation}
D_{\mathrm{embed},f}\;=\;\mathrm{E}_x\mathrm{E}_{y}\Big[\sum_s\bigl(g_s^\top\varepsilon_f[j_s]\bigr)^{2}\Big],
\label{eq:embed}
\end{equation}
with $\varepsilon_f[j]$ the quantization error on row $j$. At this site Assumption~\ref{as:pos} also
discards the products between positions that carry the same token, which share one row error.
Quantization groups run along the hidden axis, so rows are quantized independently and evaluating
$\varepsilon_f$ on the observed rows alone reproduces the contraction exactly. The embedding is a
gather rather than a matrix product at decode, so $\tau_{t,f}=0$ for an untied embedding and it is
constrained by storage alone.

\paragraph{Tied Weights}
Where the embedding and head share one tensor, a single perturbation acts at two sites with different
inputs, a one-hot at the gather and a hidden state at the head. The objective sums the two
contributions, $D=D_{\mathrm{embed}}+D_{\mathrm{head}}$, under one decision variable, discarding the
products between the two sites as Assumption~\ref{as:pos} discards those between positions. Storage is
charged once and decode cost at the head only. Tying is detected by tensor identity rather than by a
configuration flag, since the two can disagree.

\paragraph{Coverage}
Only rows that appear in the calibration set receive gradient. The number of distinct tokens grows far
more slowly than the calibration length, so even at $10^5$ positions the covered fraction of a
$10^5$--$10^6$-entry vocabulary is small: $D_{\mathrm{embed},f}$ is an average over covered rows
extended to the remainder, while storage is charged on all $V$ rows. Three observations bound the
concern. The covered rows are the frequent ones, so they carry most of the probability mass that
(\ref{eq:target}) integrates against, and an uncovered row contributes to $L$ only on sequences
containing it. The per-row contraction is exact where it is measured, so the error is one of
extrapolation across rows rather than estimation within them. And the extrapolation is shared across
formats, so it shifts $D_{\mathrm{embed},f}$ by a factor common to all $f$ and affects the embedding's
ranking against other tensors more than the choice of format for it. We nonetheless regard this as the
least-supported element of the objective.

\subsection{Procedure and implementation}
\label{app:alloc_impl}

\begin{algorithm}[t]
\caption{Mixed-precision allocation over the viable format set.}
\label{alg:alloc}
\begin{algorithmic}[1]
\Require Quantizable tensors $\mathcal{T}$; viable formats $\mathcal{F}$ (Section~\ref{sec:measurements});
  storage budget $\bar\sigma$; decode budget $\bar\tau$; calibration set of $N$ positions
\ForAll{$t \in \mathcal{T}$ and $f \in \mathcal{F}$}
  \State $\sigma_{t,f} \gets$ BPE of the realized block layout $\times$ parameter count
  \State $\tau_{t,f} \gets$ kernel time at $t$'s shape $\times$ calls per decode step
  \State $\mathcal{E}_{t,f} \gets Q_f(W_t)-W_t$ \Comment{RTN, fixed importance matrix}
\EndFor
\ForAll{batches of calibration sequences}
  \State Forward at $\theta_0$, retaining the input $h_s$ at every site
  \State Draw $\hat y_r \sim p_{\theta_0}(\cdot \mid w_{<r})$ at each non-pad position
    \Comment{temperature 1, untruncated}
  \State Backward on $\ell=\sum_r \log p_{\theta_0}(\hat y_r \mid w_{<r})$ to obtain $g_s$ at every site
  \ForAll{linear $t \in \mathcal{T}$ other than the head and experts, and $f \in \mathcal{F}$}
    \State $A_{t,f} \mathrel{+}= \sum_s \bigl(g_s^\top \mathcal{E}_{t,f} h_s\bigr)^2$
  \EndFor
  \State Head: $A_{t,f} \mathrel{+}= \sum_s\big[\sum_i p_{s,i}\zeta_{s,i}^2-(\sum_i p_{s,i}\zeta_{s,i})^2\big]$
    \Comment{Prop.~\ref{prop:head}}
  \State Embedding: $A_{t,f} \mathrel{+}= \sum_s \bigl(g_s^\top \varepsilon_f[j_s]\bigr)^2$ on observed rows
    \Comment{Eq.~(\ref{eq:embed})}
  \State Retain layer input, layer-output score $g^{\mathrm{L}}_s$ and routing for each MoE layer
\EndFor
\ForAll{expert tensors $t$ and $f \in \mathcal{F}$}
  \State Reconstruct $g_{e,s}$ and $h_{e,s}$ from the retained quantities \Comment{Prop.~\ref{prop:moe}}
  \State $A_{t,f} \mathrel{+}= \sum_s \bigl(\sum_{e\in\mathrm{topk}(s)} g_{e,s}^\top \mathcal{E}_{t,f,e} h_{e,s}\bigr)^2$
\EndFor
\State $\widehat D_{t,f} \gets A_{t,f}/N$
\State Merge a tied embedding and head into one decision; fix tensors excluded from the search
\State Solve Eq.~(\ref{eq:milp}) for $z$ by branch-and-cut; record the optimality gap
\State \Return the assignment $\{(t,f) : z_{t,f} = 1\}$
\end{algorithmic}
\end{algorithm}

\paragraph{Calibration}
The objective is estimated once per model from 250 calibration sequences (about $2\times10^{5}$
tokens), half generated by the full-precision model and half drawn from the WikiText-2 training split.
One label is sampled per position from $p_{\theta_0}$ at unit temperature without truncation, with the
sampling seed recorded, and the head is evaluated in closed form (Proposition~\ref{prop:head}). The
errors $\mathcal{E}_{t,f}$ are produced by the same round-to-nearest quantizer and importance matrix
used to build the deployed recipe (Section~\ref{sec:results}).

\paragraph{Runtime constraints}
The constraints of the llama.cpp runtime are respected throughout: all experts of a layer share one
format, and in the Mixture-of-Experts model the router and shared-expert gate are held at FP32 and
excluded from the search.

\subsection{Allocations}
This appendix expands Section~\ref{sec:precision}. It analyzes the per-tensor objective and cost tables the program solves over, and the resultant allocations achieved.

\subsubsection{Objective frontier}
\begin{figure}[h]
\centering
\includegraphics[width=\linewidth]{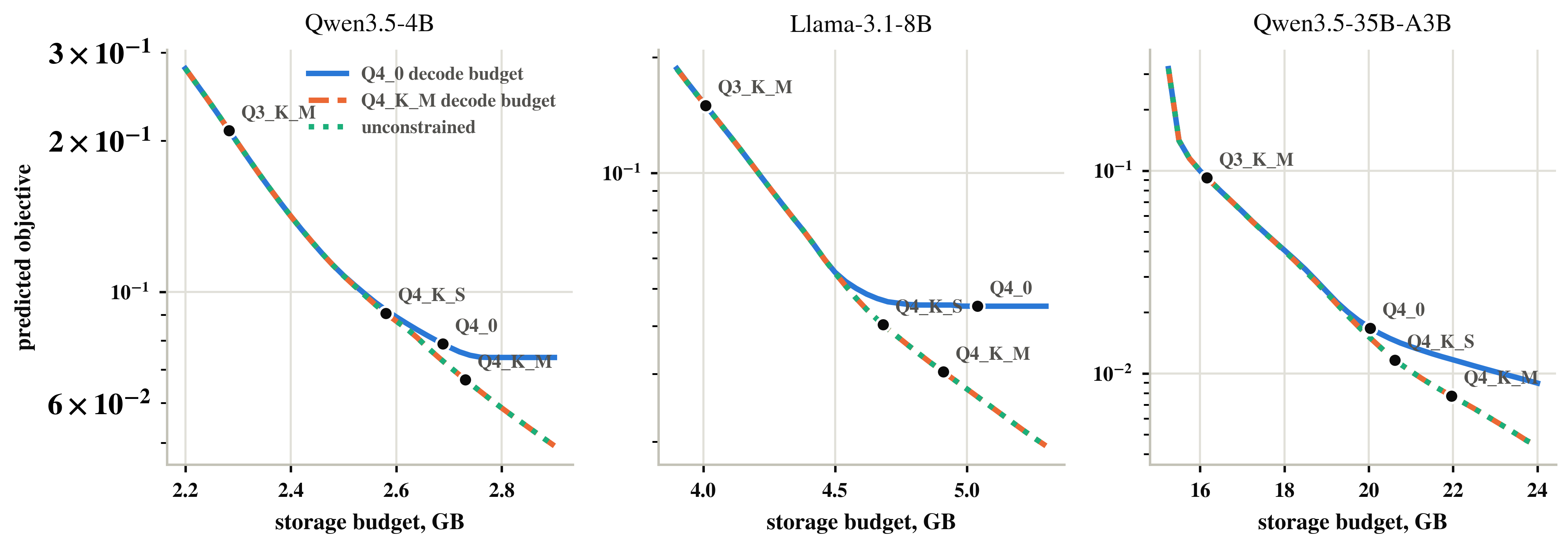}
\caption{Predicted objective against storage budget at the decode budgets of the Q4\_0 and Q4\_K\_M
matches and without a decode constraint. The Q4\_K\_S and Q3\_K\_M decode budgets coincide with the
unconstrained line and are not drawn. Points are the stored allocations.}
\label{fig:allocfrontier_app}
\end{figure}

Figure~\ref{fig:allocfrontier_app} traces the objective the program reaches against the storage budget
at three decode budgets. The frontier falls by a factor of 4 to 8 per bit per element over the swept
range. At the Q4\_K\_M, Q4\_K\_S
and Q3\_K\_M decode budgets it coincides with the unconstrained frontier, so those budgets are free: the
candidate formats are fast enough that a storage-optimal assignment already meets them. The Q4\_0 decode
budget separates from it, and on the dense models its frontier goes flat beyond about 2.7\,GB
(\ModelQwenDense{}) and 4.8\,GB (\ModelLlama{}): the remaining ways to spend storage are all formats
that decode more slowly, so extra bytes buy nothing at that speed. On \ModelQwenMoE{} it keeps falling,
more slowly, because the routed experts still have fast formats to move to.

\subsubsection{Uniform, storage-only and decode-constrained allocation}
\label{app:ablation}
Table~\ref{tab:ablation} compares three different approaches to allocation: uniform allocation, mixed precision based on storage alone, and decode constrained allocation. Allocating rather than choosing one format has the predicted cost: the best uniform format that fits the storage budget carries a 2 to 9 times higher objective. The effect of conditioning on decode cost is the smallest, and it acts only where the baseline is fast. Against the K-quants the storage-only program already returns an assignment inside the decode budget, identical to the full program, so the decode advantage over those configurations comes from the viable set of Section~\ref{sec:measurements} rather than
from the constraint. The speedup over the K-quants therefore comes from the candidate set; Appendix~\ref{app:fullset} removes the pruning and measures what it protects. Against Q4\_0 the constraint binds on all three models and trades objective for
speed: 8\% on \ModelQwenDense{}, 72\% on \ModelLlama{} and 71\% on \ModelQwenMoE{} (re-solved with per-format latency corrections), for a predicted
decode 6--17\% shorter than the storage-only assignment.
The decode figures are kernel-level predictions. Table~\ref{tab:q40companion} gives the measured counterparts at the Q4\_0 budget, with accuracy, and Appendix~\ref{app:calibration} compares the two.

\begin{table}[h]
\centering
\caption{Different allocations at every matched budget, from the solver alone (no quantization or evaluation): predicted decode (ms per token) and objective for the best uniform candidate format that fits the storage budget, the program with the storage constraint only, and the full program. The full program reproduces each stored allocation exactly. Bold marks where the decode constraint binds. $^\dagger$\ModelQwenMoE{} at the Q4\_0 budget: re-solved with per-format latency corrections (Appendix~\ref{app:calibration}), 69.2\,ms under those corrections.}
\label{tab:ablation}
\small
\setlength{\tabcolsep}{3.5pt}
\resizebox{\linewidth}{!}{\begin{tabular}{llrrlrrrrrr}
\toprule
 & & & \multicolumn{3}{c}{Best uniform} & \multicolumn{2}{c}{Storage only} & \multicolumn{2}{c}{Storage + decode (ours)} \\
\cmidrule(lr){4-6}\cmidrule(lr){7-8}\cmidrule(lr){9-10}
Model & Budget & Decode budget & Format & Decode & Objective & Decode & Objective & Decode & Objective \\
\midrule
\multirow{4}{*}{\ModelQwenDense{}} & Q4\_0 & 48.2 & Q4\_1\_FP8 & 42.8 & 0.5891 & 51.4 & 0.0728 & \textbf{48.2} & \textbf{0.0788} \\
 & Q3\_K\_M & 86.8 & BFP4 & 40.4 & 0.9533 & 45.5 & 0.2096 & 45.5 & 0.2096 \\
 & Q4\_K\_S & 75.1 & Q4\_1\_FP8 & 42.8 & 0.5891 & 49.4 & 0.0906 & 49.4 & 0.0906 \\
 & Q4\_K\_M & 81.2 & Q4\_1\_FP8 & 42.8 & 0.5891 & 51.4 & 0.0668 & 51.5 & 0.0668 \\
\midrule
\multirow{4}{*}{\ModelLlama{}} & Q4\_0 & 71.6 & IQ4\_NL & 81.2 & 0.0890 & 86.3 & 0.0262 & \textbf{71.6} & \textbf{0.0450} \\
 & Q3\_K\_M & 129.7 & Q3\_CB8 & 80.2 & 0.6209 & 72.2 & 0.1499 & 72.7 & 0.1499 \\
 & Q4\_K\_S & 97.3 & IQ4\_NL & 81.2 & 0.0890 & 81.5 & 0.0403 & 81.5 & 0.0403 \\
 & Q4\_K\_M & 103.3 & IQ4\_NL & 81.2 & 0.0890 & 85.3 & 0.0304 & 85.3 & 0.0304 \\
\midrule
\multirow{4}{*}{\ModelQwenMoE{}} & Q4\_0 &  69.2 & IQ4\_NL & 67.0 & 0.0611 & 79.4 & 0.0150 &  \textbf{68.8}$^\dagger$ &  \textbf{0.0257}$^\dagger$ \\
 & Q3\_K\_M & 104.0 & Q3\_0 & 62.3 & 0.5615 & 70.7 & 0.0923 & 70.7 & 0.0923 \\
 & Q4\_K\_S & 96.1 & IQ4\_NL & 67.0 & 0.0611 & 80.5 & 0.0117 & 80.5 & 0.0117 \\
 & Q4\_K\_M & 98.8 & IQ4\_NL & 67.0 & 0.0611 & 81.5 & 0.0078 & 81.5 & 0.0078 \\
\bottomrule
\end{tabular}}
\end{table}

\paragraph{Measured comparison} Table~\ref{tab:q40companion} quantizes, evaluates and times the alternatives of
Table~\ref{tab:ablation} at the Q4\_0 budget. At matched storage, the storage-only and decode-constrained
assignments are equal in accuracy within run-to-run resolution on every model (reasoning within 0.4 points,
non-reasoning within 0.7), and both improve on the Q4\_0 + Q8\_0 recipe in perplexity on all three models. The
decode constraint is what keeps the assignment near Q4\_0's speed: storage-only decodes $4.5\%$, $16.8\%$ and
$14.3\%$ slower than Q4\_0, the original allocations $2.6\%$ and $8.3\%$ on the dense models, and the re-solved
\ModelQwenMoE{} allocation $3.6\%$. The best uniform format within both budgets is less accurate than the
allocation on both dense models (WikiText-2 10.13 against 9.83 on \ModelQwenDense and 7.85 against 7.42 on
\ModelLlama\unskip); on \ModelQwenDense it also leaves 0.32\,GB of the budget unused, because the next uniform
format does not fit. On \ModelQwenMoE\unskip, where the benchmarks are saturated, the difference appears only in
C4 (10.94 against 10.79). Uniform IQ4\_NL decodes faster there because it also stores the output head in 4 bits,
while the allocation, held to Q4\_0's speed, keeps it at Q5\_0.

\begin{table}[h]
\centering
\caption{Measured counterparts of Table~\ref{tab:ablation} at the Q4\_0 budget. Storage as counted by the
solver; $D$ the predicted objective; decode end to end on the ET-SoC-1. \emph{Uniform}: one format on every
linear tensor (\ModelLlama\unskip: Q4\_0 is the best within both budgets, IQ4\_NL within the storage budget only);
\emph{re-solved}: per-format
latency corrections (Appendix~\ref{app:calibration}). Non-reas.\ averages ARC-C and
HellaSwag, Reas.\ the five reasoning benchmarks, as in Table~\ref{tab:results_full}.}
\label{tab:q40companion}
\scriptsize
\setlength{\tabcolsep}{3.5pt}
\resizebox{\linewidth}{!}{\begin{tabular}{llccccccc}
\toprule
Model & Configuration & GB & $D$ & Decode tok/s & Wiki2 & C4 & Non-reas. & Reas. \\
\midrule
\multirow{5}{*}{\ModelQwenDense} & Q4\_0 + Q8\_0 & 2.688 & 0.909 & 14.16 & 9.88 & 14.24 & 62.8 & 76.8 \\
 & Uniform Q4\_1\_FP8\_G32 & 2.367 & 0.589 & 15.30 & 10.13 & 14.45 & 63.5 & 77.9 \\
 & Storage only & 2.688 & 0.0728 & 13.52 & 9.81 & 13.99 & 63.4 & 81.3 \\
 & Ours & 2.688 & 0.0788 & 13.79 & 9.83 & 14.11 & 63.2 & 81.2 \\
 & Ours, re-solved & 2.688 & 0.0803 & 13.70 & 9.84 & 14.12 & 63.4 & 79.9 \\
\midrule
\multirow{6}{*}{\ModelLlama} & Q4\_0 + Q8\_0 & 5.041 & 0.118 & 11.90 & 7.56 & 12.09 & 67.0 & 58.3 \\
 & Uniform Q4\_0 & 4.517 & 0.138 & 12.48 & 7.85 & 12.51 & 66.1 & 58.7 \\
 & Uniform IQ4\_NL & 4.517 & 0.0890 & 10.80 & 7.50 & 11.93 & 66.9 & 58.3 \\
 & Storage only & 5.041 & 0.0262 & 9.90 & 7.33 & 11.64 & 67.4 & 59.0 \\
 & Ours & 4.990 & 0.0450 & 10.91 & 7.42 & 11.77 & 66.7 & 59.4 \\
 & Ours, re-solved & 4.991 & 0.0563 & 11.54 & 7.46 & 11.84 & 66.9 & 58.2 \\
\midrule
\multirow{4}{*}{\ModelQwenMoE} & Q4\_0 + Q8\_0 & 20.035 & 0.093 & 14.00 & 6.74 & 10.97 & 71.4 & 89.1 \\
 & Uniform IQ4\_NL & 19.53 & 0.0611 & 14.50 & 6.63 & 10.94 & 71.9 & 89.3 \\
 & Storage only & 20.035 & 0.0150 & 12.00 & 6.66 & 10.74 & 71.7 & 88.7 \\
 & Ours, re-solved & 20.035 & 0.0257 & 13.50 & 6.64 & 10.79 & 71.9 & 88.6 \\
\bottomrule
\end{tabular}}
\end{table}

\subsubsection{Per-role assignment}
Table~\ref{tab:alloc} lists, for every stored allocation, the bits each tensor role receives and the
formats it uses. Three patterns hold across models. The output head and the attention projections are
held near 8 bits once the budget allows it, the MLP or routed-expert weights absorb the remaining
reduction, and the program uses most of the candidate set: a single role mixes up to nine
formats, the FP8-scale and IQ4\_NL variants most often, because formats of nearly equal width differ in
per-tensor cost and error and the program picks the cheaper one tensor by tensor.

\begin{table}[h]
\centering
\caption{Per-role assignment of every stored allocation: parameter-weighted bits per element of each tensor role and the formats the role uses (most parameters first). Under each budget are the whole-model bits per element and the predicted objective $D$.}
\label{tab:alloc}
\small
\setlength{\tabcolsep}{3pt}
\resizebox{\linewidth}{!}{\begin{tabular}{lllrl}
\toprule
Model & Budget & Role & bpe & Formats \\
\midrule
\ModelQwenDense{} & Q4\_0 & full attn. & 5.48 & IQ4\_NL, Q5\_0\_FP8, Q8\_0, Q5\_1\_FP8, Q5\_1, Q4\_0\_FP8 \\
 & 5.11 bpe & linear attn. & 5.31 & Q5\_0\_FP8, Q4\_0\_FP8, IQ4\_NL, Q8\_0, Q4\_1\_FP8, Q5\_1\_FP8, Q5\_1, Q5\_0, BFP4 \\
 & $D$ = 0.0788 & MLP & 5.15 & Q5\_0\_FP8, IQ4\_NL, Q4\_1\_FP8, Q4\_0\_FP8, Q5\_1, Q5\_1\_FP8, Q5\_0, Q8\_0 \\
 &  & embedding (tied) & 4.50 & Q4\_1\_FP8 \\
\cmidrule(lr){2-5}
 & Q3\_K\_M & full attn. & 4.49 & IQ4\_NL, Q4\_0\_FP8, Q3\_CB8, Q4\_1\_FP8, Q5\_1\_FP8, Q5\_0\_FP8 \\
 & 4.34 bpe & linear attn. & 4.30 & Q3\_CB8, Q4\_0\_FP8, IQ4\_NL, Q3\_0, Q5\_0\_FP8, Q5\_1\_FP8, Q8\_0, Q5\_0, Q5\_1 \\
 & $D$ = 0.2096 & MLP & 4.29 & Q4\_0\_FP8, IQ4\_NL, Q3\_CB8, Q4\_1\_FP8, Q5\_0\_FP8, Q5\_1\_FP8 \\
 &  & embedding (tied) & 4.50 & Q4\_1\_FP8 \\
\cmidrule(lr){2-5}
 & Q4\_K\_S & full attn. & 5.40 & IQ4\_NL, Q5\_1\_FP8, Q5\_0\_FP8, Q8\_0, Q5\_1, Q4\_0\_FP8 \\
 & 4.91 bpe & linear attn. & 5.17 & IQ4\_NL, Q4\_0\_FP8, Q5\_0\_FP8, Q8\_0, Q5\_1, Q5\_0, Q5\_1\_FP8, Q4\_1\_FP8 \\
 & $D$ = 0.0906 & MLP & 4.84 & IQ4\_NL, Q5\_0\_FP8, Q5\_1\_FP8, Q5\_1, Q4\_1\_FP8 \\
 &  & embedding (tied) & 4.50 & Q4\_1\_FP8 \\
\cmidrule(lr){2-5}
 & Q4\_K\_M & full attn. & 5.54 & IQ4\_NL, Q5\_0\_FP8, Q5\_1\_FP8, Q8\_0, Q5\_1 \\
 & 5.19 bpe & linear attn. & 5.30 & IQ4\_NL, Q5\_0\_FP8, Q8\_0, Q4\_0\_FP8, Q5\_1, Q5\_1\_FP8, Q4\_1\_FP8 \\
 & $D$ = 0.0668 & MLP & 5.01 & IQ4\_NL, Q5\_0\_FP8, Q5\_1\_FP8, Q5\_1, Q8\_0 \\
 &  & embedding (tied) & 5.50 & Q5\_0 \\
\midrule
\ModelLlama{} & Q4\_0 & attention & 5.14 & Q5\_0\_FP8, Q4\_0\_FP8, Q5\_0, Q8\_0, Q5\_1\_FP8, Q5\_1 \\
 & 4.97 bpe & MLP & 4.58 & Q4\_0\_FP8, Q5\_0\_FP8, Q8\_0, Q5\_1, Q5\_0 \\
 & $D$ = 0.0450 & lm head & 5.25 & Q5\_0\_FP8 \\
 &  & embedding & 8.50 & Q8\_0 \\
\cmidrule(lr){2-5}
 & Q3\_K\_M & attention & 4.11 & Q4\_0\_FP8, IQ4\_NL, Q3\_0, Q3\_CB8, Q5\_1\_FP8, Q5\_0\_FP8 \\
 & 3.99 bpe & MLP & 3.96 & Q3\_CB8, Q4\_0\_FP8, Q3\_0, IQ4\_NL, Q8\_0, Q5\_0\_FP8 \\
 & $D$ = 0.1499 & lm head & 4.50 & IQ4\_NL \\
 &  & embedding & 3.50 & Q3\_0 \\
\cmidrule(lr){2-5}
 & Q4\_K\_S & attention & 4.86 & IQ4\_NL, Q5\_0\_FP8, Q4\_0\_FP8, Q5\_1\_FP8, Q5\_0, Q5\_1, Q8\_0, Q3\_0, Q4\_0 \\
 & 4.66 bpe & MLP & 4.60 & IQ4\_NL, Q4\_0\_FP8, Q5\_0\_FP8, Q8\_0 \\
 & $D$ = 0.0403 & lm head & 5.25 & Q5\_0\_FP8 \\
 &  & embedding & 4.25 & Q4\_0\_FP8 \\
\cmidrule(lr){2-5}
 & Q4\_K\_M & attention & 5.07 & IQ4\_NL, Q5\_0\_FP8, Q5\_0, Q5\_1\_FP8, Q5\_1, Q4\_0\_FP8, Q8\_0 \\
 & 4.89 bpe & MLP & 4.80 & IQ4\_NL, Q5\_0\_FP8, Q5\_1, Q8\_0, Q5\_1\_FP8 \\
 & $D$ = 0.0304 & lm head & 5.75 & Q5\_1 \\
 &  & embedding & 4.50 & IQ4\_NL \\
\midrule
\ModelQwenMoE{} & Q4\_0 & full attn. & 7.33 & Q8\_0, Q5\_0\_FP8, Q5\_1 \\
 & 4.62 bpe & linear attn. & 6.09 & Q5\_0\_FP8, Q8\_0, Q5\_1\_FP8, Q5\_1, Q5\_0, BFP4 \\
 & $D$ = 0.0167 & shared expert & 7.20 & Q8\_0, Q5\_0, Q5\_1\_FP8, Q5\_1 \\
 &  & routed experts & 4.46 & IQ4\_NL, Q4\_0\_FP8, Q5\_0\_FP8 \\
 &  & lm head & 8.50 & Q8\_0 \\
 &  & embedding & 5.50 & Q5\_1\_FP8 \\
\cmidrule(lr){2-5}
 & Q3\_K\_M (b.) & full attn. & 5.82 & Q5\_0\_FP8, Q5\_1, Q8\_0, Q5\_1\_FP8, Q5\_0 \\
 & 3.73 bpe & linear attn. & 5.42 & Q5\_0\_FP8, Q5\_1\_FP8, IQ4\_NL, Q5\_1, Q8\_0, Q5\_0 \\
 & $D$ = 0.0923 & shared expert & 5.65 & Q5\_1\_FP8, Q5\_0\_FP8, Q5\_1, IQ4\_NL, Q8\_0, Q5\_0 \\
 &  & routed experts & 3.60 & Q3\_0, Q3\_CB8, Q4\_0\_FP8 \\
 &  & lm head & 5.75 & Q5\_1 \\
 &  & embedding & 4.50 & IQ4\_NL \\
\cmidrule(lr){2-5}
 & Q4\_K\_S & full attn. & 8.50 & Q8\_0 \\
 & 4.76 bpe & linear attn. & 8.36 & Q8\_0, Q5\_1, Q5\_1\_FP8, Q5\_0 \\
 & $D$ = 0.0117 & shared expert & 8.43 & Q8\_0, Q5\_1 \\
 &  & routed experts & 4.52 & IQ4\_NL, Q5\_0\_FP8, Q4\_0\_FP8 \\
 &  & lm head & 8.50 & Q8\_0 \\
 &  & embedding & 5.50 & Q5\_1\_FP8 \\
\cmidrule(lr){2-5}
 & Q4\_K\_M & full attn. & 8.50 & Q8\_0 \\
 & 5.07 bpe & linear attn. & 8.50 & Q8\_0, Q5\_1, Q5\_0 \\
 & $D$ = 0.0078 & shared expert & 8.43 & Q8\_0, Q5\_1, Q5\_1\_FP8 \\
 &  & routed experts & 4.85 & IQ4\_NL, Q5\_0\_FP8, Q5\_0 \\
 &  & lm head & 8.50 & Q8\_0 \\
 &  & embedding & 5.75 & Q5\_1 \\
\bottomrule
\end{tabular}}
\end{table}

\subsubsection{Sensitivity across tensors}
\begin{figure}[h]
\centering
\includegraphics[width=\linewidth]{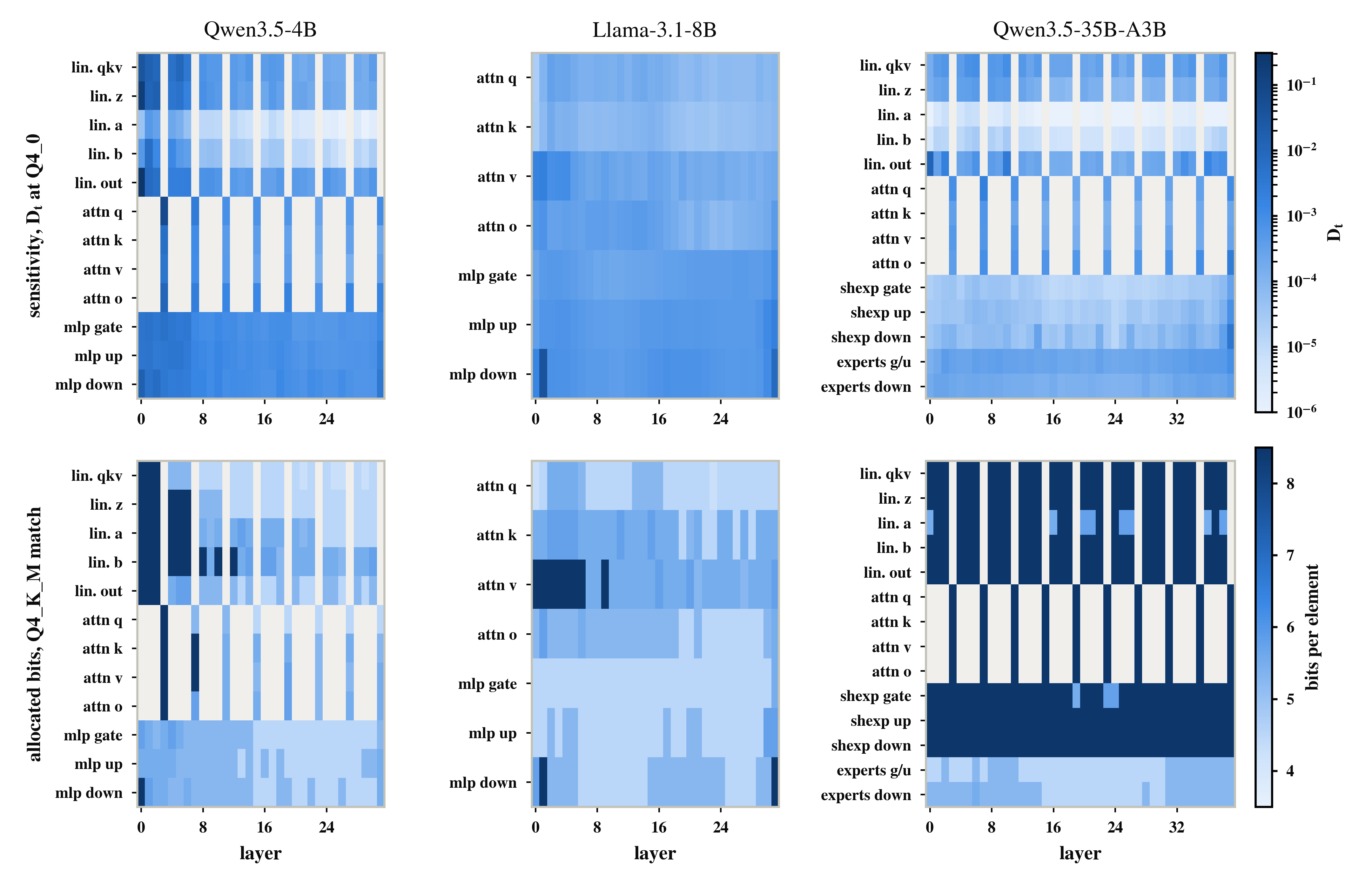}
\caption{Top: per-tensor objective at uniform Q4\_0, by layer and role (log scale). Bottom: bits per
element of the Q4\_K\_M-matched allocation. Grey cells are roles absent from that layer (the Qwen3.5
models alternate linear- and full-attention layers).}
\label{fig:allocheat}
\end{figure}

Figure~\ref{fig:allocheat} sets each tensor's sensitivity (its objective term at Q4\_0) beside the bits
the Q4\_K\_M-matched allocation gives it. Sensitivity is concentrated rather than uniform: on
\ModelQwenDense{} the linear-attention projections of the first two layers alone account for half of
the uniform-Q4\_0 objective, and on \ModelLlama{} the first layers' value projections and the first
and last MLP down projections stand out. The allocation follows sensitivity per byte rather than
sensitivity alone. Those few sensitive tensors receive 8 bits, as do the small linear-attention gates
and shared-expert projections of \ModelQwenMoE{}, which cost little storage even where their
sensitivity is modest; the routed experts, sensitive but holding most of the parameters, stay near
4.5 bits. The concentration holds on all three models: at uniform Q4\_0, the most sensitive $10\%$ of the parameters carry $67\%$, $54\%$ and $84\%$ of the objective on \ModelQwenDense\unskip, \ModelLlama and \ModelQwenMoE{} ($81\%$, $57\%$ and $82\%$ without the embedding and head), and the most sensitive $20\%$ carry $82\%$, $66\%$ and $87\%$. A single format therefore spends most of its bits where they matter little.

\subsubsection{A stronger single-format reference}
\label{app:strongref}
Q4\_0 is not the strongest single-format choice at its storage on this target. Q4\_1\_FP8\_G32 on every linear
tensor with a Q8\_0 embedding and head stores the same 2.685\,GB as the Q4\_0 + Q8\_0 recipe on
\ModelQwenDense\unskip, is predicted $1.3\%$ faster, has $0.62\times$ its objective, and decodes at 14.10 against
14.16 tok/s. We solved the allocation at this reference's storage and predicted decode time
(Table~\ref{tab:strongref}). At equal storage and predicted speed the allocation gains 2.5 points on MMLU-Redux and
2.7 in reasoning, with lower perplexity; on the device it decodes $2.8\%$ slower than the reference, the shortfall
analysed in Appendix~\ref{app:calibration}. The storage-only allocation at the same storage is as accurate.

\begin{table}[h]
\centering
\caption{\ModelQwenDense against a stronger single-format reference at 2.685\,GB. Storage as counted by the
solver; decode end to end on the ET-SoC-1.}
\label{tab:strongref}
\scriptsize
\setlength{\tabcolsep}{4pt}
\begin{tabular}{lcccccccc}
\toprule
Configuration & GB & $D$ & Decode tok/s & Wiki2 & C4 & Non-reas. & MMLU-R & Reas. \\
\midrule
Q4\_0 + Q8\_0 & 2.688 & 0.909 & 14.16 & 9.88 & 14.24 & 62.8 & 76.5 & 76.8 \\
Q4\_1\_FP8\_G32, Q8\_0 embedding and head & 2.685 & 0.564 & 14.10 & 9.94 & 14.23 & 63.3 & 75.3 & 77.5 \\
Ours, storage + decode & 2.685 & 0.0810 & 13.70 & 9.83 & 14.13 & 63.1 & 77.8 & 80.2 \\
Ours, storage only & 2.685 & 0.0733 & 13.66 & 9.82 & 13.99 & 63.0 & 77.7 & 80.2 \\
\bottomrule
\end{tabular}
\end{table}

\subsubsection{Full candidate set}
\label{app:fullset}
Section~\ref{sec:measurements} prunes the candidates by aggregate decode time and reconstruction error, while the
allocator scores each tensor by its own output sensitivity and per-shape kernel time. To measure what the pruning removes, we re-solved \ModelQwenDense with all
27 kernel-timed formats of Table~\ref{tab:catalogue} and Appendix~\ref{sec:hardwareApdx} as candidates, each
priced by its own per-tensor objective and per-shape kernel time, on one merged objective
(Table~\ref{tab:fullset}). Under the Q4\_0 decode budget, where the constraint binds, the allocator returns a
nearly identical assignment: 220 of the 249 tensors keep their format, and only 13 move to the previously pruned formats (MXINT8,
Q8\_0\_FP8\_G32 or Q6\_K, mostly in place of Q8\_0), carrying $2.3\%$ of the parameters. The objective falls by
$1.2\%$, measured accuracy is unchanged and the decode speed is within $1.4\%$. At the Q4\_K\_M budget, where the
decode constraint does not bind, the allocator moves $81\%$ of the parameters to IQ4\_XS and K-quants and lowers
the objective by $24\%$. The result decodes $28\%$ slower on the device (9.66 against 13.49 tok/s), close to the
llama.cpp Q4\_K\_M configuration (9.4), with no measurable accuracy gain. The pruning therefore costs nothing measurable
where the decode budget binds; where it does not, it keeps the allocator from trading speed for reductions in the
objective that the benchmarks do not register.

\begin{table}[h]
\centering
\caption{\ModelQwenDense with the 14 viable formats and with all 27 kernel-timed formats as candidates.
\emph{Changed}: tensors whose format differs from the 14-format solve; \emph{outside}: share of parameters in a
format outside the 14 (Q4\_0, decode binds: Q6\_K 1.0\%, MXINT8 0.9\%, Q8\_0\_FP8\_G32 0.4\%; Q4\_K\_M: IQ4\_XS
32.9\%, Q5\_K 30.5\%, Q6\_K 12.9\%, Q4\_K 4.1\%).}
\label{tab:fullset}
\scriptsize
\setlength{\tabcolsep}{3.5pt}
\resizebox{\linewidth}{!}{\begin{tabular}{llccccccccc}
\toprule
Budget & Candidates & Changed & Outside & $D$ & Decode tok/s & Wiki2 & C4 & Non-reas. & MMLU-R & Reas. \\
\midrule
Q4\_0, decode binds & 14 (Ours) & -- & -- & 0.0788 & 13.79 & 9.83 & 14.11 & 63.2 & 77.7 & 81.2 \\
 & 27 & 29 of 249 & 2.3\% & 0.0779 & 13.60 & 9.79 & 14.12 & 63.2 & 77.7 & 79.7 \\
\midrule
Q4\_K\_M, decode does not bind & 14 (Ours) & -- & -- & 0.0668 & 13.49 & 9.76 & 13.98 & 63.0 & 78.0 & 81.0 \\
 & 27 & 235 of 249 & 80.8\% & 0.0510 & 9.66 & 9.74 & 13.92 & 63.0 & 77.6 & 81.1 \\
\bottomrule
\end{tabular}}
\end{table}

\subsection{Simpler sensitivity scores}
\label{app:scores}
Existing mixed-precision allocators cannot be applied to this setting as they are. HAWQ-V2 and
HAWQ-V3~\citep{yao2020hawqv2,yao2021hawqv3} score each layer by the trace of its Hessian, estimated with
Hutchinson's method, times its quantization error, and HAWQ-V3 solves an integer program with a latency
constraint, of the same class as ours. The Hutchinson estimate needs Hessian--vector products, a second backward
pass that the fused gated-delta-rule kernels of Qwen3.5 do not support, and HAWQ chooses among bit-widths of one
integer quantizer with native INT4 and INT8 support, whereas our candidates differ in scale datatype, group size,
zero point and codebook at similar widths. For the KL objective the Hessian at the full-precision weights equals
the Fisher information (Proposition~\ref{prop:fisher}), so HAWQ's sensitivity term becomes
$\operatorname{Tr}(F_t)/n_t \cdot \lVert Q(W_t)-W_t\rVert^2$, which our probe computes from per-position gradients
without Hutchinson sampling. MxMoE~\citep{duanmu2025mxmoe} assigns precisions to individual experts and generates
heterogeneous mixed-precision group-GEMM kernels for GPUs. The llama.cpp runtime requires all experts of a layer to
share one format, MxMoE's cost model describes GPU tensor-core kernels, and it optimizes a single weighted
combination of accuracy and throughput, which cannot hold a baseline's storage and decode budgets separately.

We therefore fixed the candidates, the budget and the solver, and replaced only the per-tensor score
(Table~\ref{tab:scores}; \ModelQwenDense\unskip, Q3\_K\_M budget): relative weight MSE,
$\lVert Q(W_t)-W_t\rVert^2/\lVert W_t\rVert^2$; output MSE, the layer loss of GPTQ and
OBQ~\citep{frantar2023gptq}; and the Fisher trace above. All allocations bind on storage at 2.283\,GB; the decode
budget does not bind at this budget, so the throughput differences reflect the formats each score selects, and
every allocation decodes $1.6$--$1.7\times$ faster than Q3\_K\_M. For any single tensor, all four scores order the
candidate formats almost identically (mean rank correlation 0.98); they differ in how they weigh one tensor against
another, which decides where the allocator spends bits. Output MSE, which ignores how a layer's error propagates
to the model output, loses 12 points of reasoning, and relative weight MSE raises perplexity markedly. Relative
weight MSE is the inverse of the weight signal-to-quantization-noise ratio, and its sum over layers is the
output-SQNR model of \citet{lin2016fixed}, whose allocation gives larger layers fewer bits; here it lowers the
tied embedding and head (636M parameters) to 3.5 bits, where $D$ keeps 4.5. The Fisher trace ranks tensors almost
as $D$ does (0.97) and lands close to it, slightly behind on perplexity; the remaining difference is the
anisotropy within each tensor's Fisher block.

\begin{table}[h]
\centering
\caption{Per-tensor scores in the same program (\ModelQwenDense\unskip, Q3\_K\_M budget, 2.283\,GB).
\emph{Rank corr.}: rank correlation of each score with $D$ across tensors. Output MSE includes the head term.
Decode end to end on the ET-SoC-1.}
\label{tab:scores}
\scriptsize
\setlength{\tabcolsep}{4pt}
\begin{tabular}{lcccccc}
\toprule
Per-tensor score & Rank corr. & Wiki2 & C4 & Non-reas. & Reas. & Decode tok/s \\
\midrule
Q3\_K\_M (llama.cpp) & -- & 9.90 & 14.37 & 62.0 & 77.9 & 9.0 \\
$D$ (ours) & 1 & 10.28 & 14.59 & 63.6 & 77.7 & 15.0 \\
Fisher trace (HAWQ-V2/V3 sensitivity) & 0.97 & 10.37 & 14.68 & 63.6 & 76.7 & 14.7 \\
Relative weight MSE & $-0.49$ & 10.85 & 15.40 & 62.2 & 79.1 & 14.8 \\
Output MSE (GPTQ layer loss) & $-0.03$ & 11.38 & 15.55 & 60.4 & 65.5 & 14.2 \\
\bottomrule
\end{tabular}
\end{table}

\section{Baselines}
\label{app:baselines}

\subsection{Implementation details}
\label{app:impl}
\paragraph{Calibration and probe} The objective of Equation~\ref{eq:milp} is estimated once per
model from 250 calibration sequences (about $2\times10^{5}$ tokens), half generated by the
full-precision model and half drawn from the WikiText-2 training split. One label is sampled per
position from $p_{\theta_0}$ at unit temperature, and the language-model head is evaluated in closed
form (Appendix~\ref{app:sites}).

\paragraph{Runtime constraints} The constraints of the llama.cpp runtime are respected throughout:
all experts of a layer share one format, and in the Mixture-of-Experts model the router and
shared-expert gate are held at FP32.

\paragraph{Community K-quants} Each K-quant baseline is the published GGUF file
of~\citet{unsloth_imatrix}, apart from the Q3\_K\_M for \ModelQwenMoE{} which is taken from \citet{bartowski_gguf} to maintain consistent use of K-quants across all baselines. For accuracy it is dequantized to a BF16 checkpoint and evaluated with the same pipeline, settings, and batch size as every other configuration, so no difference in harness separates a baseline from its paired recipe. \ModelLlama{} is read by the GGUF loader of the transformers library; the Qwen3.5 architectures are not yet supported and are converted by a
dedicated script. Storage is the published file size. Decode time is approximated for allocation using the kernel level measurements. The header also records the importance matrix each file was built with, and the paired recipe uses that same matrix.

\paragraph{Q4\_0} This format quantizes every linear tensor to Q4\_0 at group size 32 by
round-to-nearest, keeps the token embedding and the output layer at Q8\_0, and keeps the norms at
FP32. No importance matrix is used, so this is the file
llama.cpp produces by default. On \ModelQwenMoE{} the router is held at FP32, as in
every other row. The dense files are built directly with llama.cpp, and storage is the file size, as for the K-quant rows. The \ModelQwenDense{} file omits the multi-token-prediction block that
llama.cpp emits as an extra layer, which the published K-quant files also omit and which ordinary decoding does not use.

\section{Evaluation Benchmarks}

\subsection{Performance Measurements}

\subsubsection{Kernel-level measurement on the ET-SoC-1}
\label{app:kernelmeas}
 Every kernel time in the paper (Tables~\ref{tab:catalogue}, \ref{tab:q40shapes}--\ref{tab:agreement}) is measured on a single ET-SoC-1 card with a standalone benchmark harness that launches one kernel at a time on the device. For each launch, the harness records the in-kernel cycle count through the ET-SoC-1's performance monitoring unit, takes the median over the harts of the neighbourhoods, and converts it to time at 600 MHz; host launch overhead is excluded. Each kernel is launched at least 32 times, with each run starting from cold caches. All kernels consume the weights in their native llama.cpp block layout, excluding any memory layout repacking. Decode kernels run at $N=1$ on the vector units and prefill kernels at $N=512$ on the tensor units. Shapes are the weight-matrix shapes captured from each model; routed-expert kernels are measured with 256 experts and 8 active per token, drawn as distinct experts from a fixed-seed routing table. Weights are generated with each format's own quantizer, and every kernel is verified against a scalar reference on its full shape sweep before its timings are used. The phase decomposition of Appendix~\ref{sec:dequant} isolates each phase by removing the other components from the kernel and timing the remainder in the same harness.

\subsubsection{End-to-end measurement on the ET-SoC-1}
\label{app:ondevice}
The decode and TTFT columns of Table~\ref{tab:results} are measured by running each GGUF file end to end with the llama.cpp ET backend on a single ET-SoC-1 card. Each run processes a fixed 512-token prompt and then generates 256 tokens at a fixed seed. Each benchmark uses llama.cpp's official benchmark tooling; TTFT is llama.cpp's reported processing time for the prompt, while decode throughput is the mean generation rate over the output tokens. Each configuration is run 10 times with the average reported.

\paragraph{Prompt and generation length} Table~\ref{tab:lengthsweep} repeats the measurement for four
allocations against their baselines at four prompt and generation lengths. Each allocation's decode speedup varies
by at most $2.6\%$ across lengths, and its per-token time difference from the baseline stays nearly constant
(19.2--19.6\,ms on \ModelLlama\unskip). The configurations differ only in weight formats, so the format-dependent cost of a
token does not depend on length, while the attention cost, which grows with length, is common to both configurations. The
shortfall of the \ModelQwenDense allocation at the Q4\_0 budget is $3\%$ at every length. Prefill speedup is
unchanged on \ModelLlama ($0.99$--$1.00\times$), higher on \ModelQwenMoE ($1.29$--$1.32\times$), and within $3\%$
of Q4\_0 for the \ModelQwenDense Q4\_0-budget allocation at every length.

\begin{table}[h]
\centering
\caption{Speedup of each allocation over its baseline ($\times$, prefill / decode) at four prompt / generated
token lengths, end to end on the ET-SoC-1.}
\label{tab:lengthsweep}
\scriptsize
\setlength{\tabcolsep}{4pt}
\begin{tabular}{lcccc}
\toprule
Allocation vs baseline & 512 / 256 & 2048 / 256 & 2048 / 1024 & 4096 / 2048 \\
\midrule
\ModelQwenDense\unskip, Q4\_0 budget, vs Q4\_0 & 0.97 / 0.97 & 0.99 / 0.97 & 0.99 / 0.97 & 0.99 / 0.97 \\
\ModelQwenDense\unskip, vs Q4\_K\_M & 1.12 / 1.44 & 1.06 / 1.43 & 1.06 / 1.43 & 1.03 / 1.41 \\
\ModelLlama\unskip, vs Q4\_K\_S & 1.00 / 1.20 & 0.99 / 1.19 & 0.99 / 1.19 & 1.00 / 1.17 \\
\ModelQwenMoE\unskip, vs Q3\_K\_M & 1.32 / 1.38 & 1.30 / 1.35 & 1.30 / 1.34 & 1.29 / 1.34 \\
\bottomrule
\end{tabular}
\end{table}

\subsection{Accuracy Measurements}
\subsubsection{Evaluation configuration}
\label{app:evalconfig}
All models, community baselines included, are dequantized to BF16 and evaluated with the language-model evaluation harness~\citep{biderman2024lmeval} under greedy decoding. C4 perplexity is computed on the first validation shard of the English split. Documents are concatenated in file order with a blank-line separator, tokenized with each model's own tokenizer, and cut into non-overlapping windows of 2048 tokens; the first 256 windows (524,288 tokens) are scored, and perplexity is the exponent of the mean token negative log-likelihood. WikiText-2 uses the same windowing on the full raw test split (wikitext-2-raw-v1), all windows scored. Quantization is weight-only (fake quantization); activations are not quantized. Generative tasks use the model's chat
template with thinking disabled across all models for fairness. Table~\ref{tab:evalconfig} gives the protocol for each benchmark.

\begin{table}[h]
\centering
\caption{Evaluation protocol per benchmark.}
\label{tab:evalconfig}
\small
\begin{tabular}{lrcll}
\toprule
Benchmark & Items & Num-shot & Scoring & Metric \\
\midrule
WikiText-2    & test split & -- & log-likelihood & perplexity \\
C4            &  256 windows  & -- & log-likelihood & perplexity \\
ARC-Easy      & 2376  & 0 & log-likelihood   & length-normalized accuracy \\
ARC-Challenge & 1172  & 0 & log-likelihood   & length-normalized accuracy \\
HellaSwag     & 10042 & 0 & log-likelihood   & length-normalized accuracy \\
MMLU-Redux    & 5330  & 0 & generative, chat & exact match \\
GSM8K         & 1319  & 5 & generative, chat & exact match, flexible extraction \\
MATH-500      & 500   & 0 & generative, chat & exact match \\
GPQA Diamond  & 198   & 0 & generative, chat & accuracy \\
MBPP+         & 378   & 0 & generative, chat & pass@1 \\
\bottomrule
\end{tabular}
\end{table}
\subsubsection{Per-benchmark results}
\label{app:perbench}
Tables~\ref{tab:nonreasoning} and~\ref{tab:reasoning} give accuracy on each benchmark for every
configuration of Table~\ref{tab:results_full}, whose accuracy columns are the mean of these.

\subsubsection{Results at all four budgets}
\label{app:fullresults}
Table~\ref{tab:results_full} extends Table~\ref{tab:results} with the Q4\_0 and Q4\_K\_S budgets. At
Q4\_K\_S the recipe decodes $1.41\times$, $1.20\times$ and $1.07\times$ faster than the K-quant on
\ModelQwenDense{}, \ModelLlama{} and \ModelQwenMoE{}, within one point of its accuracy ($0.0$, $-0.8$,
$+0.4$). Uniform Q4\_0 is the only baseline the recipes do not outpace: at its decode budget they are 3\%, 8\% and 4\% slower on the device, as the solver's kernel-level estimate under-prices the other viable
formats relative to Q4\_0 within the full model (Appendix~\ref{app:calibration}; \ModelQwenMoE{} re-solved with per-format latency corrections). In exchange they are more accurate at equal storage on the dense models
($99.5$ against $95.3\%$ of BF16 on \ModelQwenDense{}, $98.8$ against $97.7\%$ on \ModelLlama{}) and level within resolution on \ModelQwenMoE{} ($99.0$ against $99.3\%$), with lower perplexity on all three models.

\begin{table}[h]
\centering
\caption{Results at all four budgets (Table~\ref{tab:results} shows Q3\_K\_M and Q4\_K\_M). Storage, decode throughput (end to end on the ET-SoC-1, tok/s over 256 generated tokens), perplexity and mean accuracy. Each \emph{Ours} row is solved within the storage and decode budgets of the baseline above it. Accuracy columns average Tables~\ref{tab:nonreasoning} and~\ref{tab:reasoning} (GSM8K flexible extract); the last column is the seven-benchmark mean (ARC-E excluded) relative to BF16. The \ModelQwenMoE{} Q4\_0-budget allocation is re-solved with per-format latency corrections (Appendix~\ref{app:calibration}).}
\label{tab:results_full}
\scriptsize
\setlength{\tabcolsep}{4pt}
\begin{tabular}{llcccccccc}
\toprule
 & & \multicolumn{2}{c}{Storage} & Decode & \multicolumn{2}{c}{Perplexity $\downarrow$} & \multicolumn{3}{c}{Accuracy (\%) $\uparrow$} \\
\cmidrule(lr){3-4}\cmidrule(lr){5-5}\cmidrule(lr){6-7}\cmidrule(lr){8-10}
Model & Configuration & GB & bpw & tok/s & Wiki2 & C4 & Non-reas. & Reas. & of BF16 \\
\midrule
\multirow{9}{*}{\ModelQwenDense} & BF16      & 8.41 & 16.00 & 5.6 & 9.59 & 13.74 & 63.8 & 81.4 & 100 \\
 & Q4\_0     & 2.70 & 5.13 & 14.2 & 9.88 & 14.24 & 62.8 & 76.8 & 95.3 \\
 & Ours      & 2.70 & 5.14 & 13.8 & 9.83 & 14.11 & 63.2 & 81.2 & 99.5 \\
 & Q3\_K\_M  & 2.29 & 4.36 & 9.0 & 9.90 & 14.37 & 62.0 & 77.9 & 96.1 \\
 & Ours      & 2.30 & 4.37 & 15.0 & 10.28 & 14.59 & 63.6 & 77.7 & 96.5 \\
 & Q4\_K\_S  & 2.59 & 4.93 & 9.9 & 9.73 & 13.95 & 63.0 & 80.3 & 98.7 \\
 & Ours      & 2.59 & 4.93 & 14.0 & 9.95 & 14.14 & 63.0 & 80.3 & 98.7 \\
 & Q4\_K\_M  & 2.74 & 5.21 & 9.4 & 9.77 & 13.91 & 63.1 & 79.4 & 97.8 \\
 & Ours      & 2.74 & 5.22 & 13.5 & 9.76 & 13.98 & 63.0 & 81.0 & 99.3 \\
\midrule
\multirow{9}{*}{\ModelLlama} & BF16      & 16.06 & 16.00 & 3.6 & 7.22 & 11.39 & 67.5 & 60.1 & 100 \\
 & Q4\_0     & 5.05 & 5.03 & 11.9 & 7.56 & 12.09 & 67.0 & 58.3 & 97.7 \\
 & Ours      & 5.00 & 4.98 & 10.9 & 7.42 & 11.77 & 66.7 & 59.4 & 98.8 \\
 & Q3\_K\_M  & 4.02 & 4.00 & 6.5 & 7.69 & 12.28 & 66.3 & 56.9 & 95.8 \\
 & Ours      & 4.02 & 4.00 & 11.2 & 8.01 & 12.78 & 65.7 & 55.8 & 94.2 \\
 & Q4\_K\_S  & 4.69 & 4.67 & 8.6 & 7.37 & 11.70 & 67.2 & 59.6 & 99.3 \\
 & Ours      & 4.69 & 4.67 & 10.3 & 7.39 & 11.76 & 67.7 & 58.7 & 98.5 \\
 & Q4\_K\_M  & 4.92 & 4.90 & 8.0 & 7.37 & 11.69 & 66.8 & 59.7 & 99.2 \\
 & Ours      & 4.92 & 4.90 & 9.9 & 7.35 & 11.68 & 67.4 & 59.4 & 99.1 \\
\midrule
\multirow{9}{*}{\ModelQwenMoE} & BF16      & 69.32 & 16.00 &  & 6.59 & 10.68 & 72.4 & 89.5 & 100 \\
 & Q4\_0     & 20.08 & 4.64 & 14.0 & 6.74 & 10.97 & 71.4 & 89.1 & 99.3 \\
 & Ours, re-solved & 20.09 & 4.64 & 13.5 & 6.64 & 10.79 & 71.9 & 88.6 & 99.0 \\
 & Q3\_K\_M  & 16.22 & 3.74 & 9.8 & 6.74 & 10.92 & 71.2 & 89.1 & 99.2 \\
 & Ours      & 16.22 & 3.74 & 13.5 & 6.77 & 11.05 & 71.1 & 88.5 & 98.7 \\
 & Q4\_K\_S  & 20.67 & 4.77 & 11.0 & 6.62 & 10.73 & 72.0 & 89.0 & 99.4 \\
 & Ours      & 20.67 & 4.77 & 11.8 & 6.62 & 10.72 & 72.0 & 89.5 & 99.8 \\
 & Q4\_K\_M  & 22.02 & 5.08 & 10.6 & 6.60 & 10.71 & 71.9 & 89.4 & 99.7 \\
 & Ours      & 22.01 & 5.08 & 11.7 & 6.59 & 10.71 & 72.0 & 90.1 & 100.3 \\
\bottomrule
\end{tabular}
\end{table}

\begin{table}[t]
\centering
\caption{Non-reasoning accuracy (\%), zero-shot, length-normalized. Avg.\ is over ARC-C and HellaSwag; ARC-E is shown but not averaged.}
\label{tab:nonreasoning}
\small
\setlength{\tabcolsep}{5pt}
\begin{tabular}{llcccc}
\toprule
Model & Configuration & ARC-E & ARC-C & HellaSwag & Avg. \\
\midrule
\multirow{9}{*}{\ModelQwenDense}
 & BF16 & 75.5 & 54.6 & 73.1 & 63.8 \\ & Q4\_0 & 75.9 & 53.7 & 71.9 & 62.8 \\
 & Ours & 75.2 & 54.2 & 72.3 & 63.2 \\
 & Q3\_K\_M & 75.3 & 52.7 & 71.2 & 62.0 \\ & Ours & 78.2 & 55.6 & 71.6 & 63.6 \\
 & Q4\_K\_S & 74.8 & 53.5 & 72.4 & 63.0 \\ & Ours & 75.9 & 53.6 & 72.4 & 63.0 \\
 & Q4\_K\_M & 74.1 & 53.3 & 72.8 & 63.1 \\ & Ours & 74.8 & 53.4 & 72.6 & 63.0 \\
\midrule
\multirow{9}{*}{\ModelLlama}
 & BF16 & 79.8 & 55.5 & 79.5 & 67.5 \\ & Q4\_0 & 79.1 & 54.9 & 79.1 & 67.0 \\
 & Ours & 79.1 & 54.4 & 78.9 & 66.7 \\
 & Q3\_K\_M & 77.8 & 54.4 & 78.1 & 66.3 \\ & Ours & 79.7 & 53.6 & 77.8 & 65.7 \\
 & Q4\_K\_S & 79.3 & 55.6 & 78.7 & 67.2 \\ & Ours & 79.4 & 56.5 & 79.0 & 67.7 \\
 & Q4\_K\_M & 79.7 & 54.7 & 78.8 & 66.8 \\ & Ours & 79.6 & 55.6 & 79.2 & 67.4 \\
\midrule
\multirow{9}{*}{\ModelQwenMoE}
 & BF16 & 79.3 & 62.3 & 82.5 & 72.4 \\ & Q4\_0 & 77.9 & 60.8 & 81.9 & 71.4 \\
 & Ours, re-solved & 80.4 & 61.4 & 82.4 & 71.9 \\
 & Q3\_K\_M & 78.2 & 60.7 & 81.7 & 71.2 \\ & Ours & 80.4 & 61.4 & 80.8 & 71.1 \\
 & Q4\_K\_S & 79.6 & 61.8 & 82.3 & 72.0 \\ & Ours & 79.7 & 62.0 & 82.1 & 72.0 \\
 & Q4\_K\_M & 79.4 & 61.4 & 82.3 & 71.9 \\ & Ours & 79.8 & 61.5 & 82.5 & 72.0 \\
\bottomrule
\end{tabular}
\end{table}

\begin{table}[t]
\centering
\caption{Reasoning accuracy (\%), thinking disabled. GSM8K is strict-match / flexible-extract; Avg.\ uses flexible-extract. MBPP+ is pass@1.}
\label{tab:reasoning}
\small
\setlength{\tabcolsep}{4pt}
\resizebox{\linewidth}{!}{\begin{tabular}{llcccccc}
\toprule
Model & Configuration & MMLU-Redux & GSM8K & MATH-500 & GPQA-D & MBPP+ & Avg. \\
\midrule
\multirow{9}{*}{\ModelQwenDense}
 & BF16 & 78.0 & 85.9 / 88.5 & 92.8 & 65.7 & 82.0 & 81.4 \\ & Q4\_0 & 76.5 & 81.0 / 84.5 & 88.4 & 57.1 & 77.5 & 76.8 \\
 & Ours & 77.7 & 83.9 / 87.1 & 91.6 & 69.2 & 80.2 & 81.2 \\
 & Q3\_K\_M & 76.5 & 83.4 / 84.8 & 88.8 & 62.1 & 77.5 & 77.9 \\ & Ours & 76.0 & 82.0 / 85.0 & 90.4 & 58.1 & 79.1 & 77.7 \\
 & Q4\_K\_S & 77.5 & 85.4 / 87.4 & 91.6 & 65.7 & 79.4 & 80.3 \\ & Ours & 77.5 & 82.9 / 86.7 & 93.4 & 64.1 & 79.9 & 80.3 \\
 & Q4\_K\_M & 77.7 & 86.0 / 87.7 & 91.6 & 62.1 & 77.8 & 79.4 \\ & Ours & 78.0 & 85.1 / 87.0 & 92.4 & 67.2 & 80.4 & 81.0 \\
\midrule
\multirow{9}{*}{\ModelLlama}
 & BF16 & 69.6 & 77.8 / 82.1 & 48.8 & 22.2 & 77.8 & 60.1 \\ & Q4\_0 & 68.1 & 77.8 / 80.0 & 47.2 & 21.2 & 75.1 & 58.3 \\
 & Ours & 69.2 & 70.7 / 81.4 & 45.4 & 23.2 & 77.8 & 59.4 \\
 & Q3\_K\_M & 66.4 & 71.8 / 77.8 & 45.6 & 21.2 & 73.5 & 56.9 \\ & Ours & 64.9 & 72.9 / 74.8 & 40.4 & 26.8 & 72.0 & 55.8 \\
 & Q4\_K\_S & 68.7 & 75.6 / 80.8 & 46.0 & 27.3 & 75.1 & 59.6 \\ & Ours & 69.3 & 75.7 / 81.3 & 43.6 & 25.3 & 73.8 & 58.7 \\
 & Q4\_K\_M & 68.3 & 77.0 / 80.9 & 46.0 & 25.3 & 77.8 & 59.7 \\ & Ours & 69.1 & 79.0 / 83.2 & 44.6 & 25.8 & 74.1 & 59.4 \\
\midrule
\multirow{9}{*}{\ModelQwenMoE}
 & BF16 & 87.1 & 95.0 / 95.5 & 95.8 & 78.3 & 91.0 & 89.5 \\ & Q4\_0 & 87.0 & 94.7 / 95.1 & 95.6 & 77.3 & 90.5 & 89.1 \\
 & Ours, re-solved & 87.0 & 95.1 / 95.5 & 95.6 & 73.2 & 91.8 & 88.6 \\
 & Q3\_K\_M & 86.5 & 94.1 / 94.6 & 95.2 & 77.8 & 91.5 & 89.1 \\ & Ours & 86.6 & 93.5 / 94.5 & 95.6 & 74.7 & 91.3 & 88.5 \\
 & Q4\_K\_S & 87.2 & 94.8 / 95.5 & 95.6 & 74.2 & 92.3 & 89.0 \\ & Ours & 87.0 & 95.2 / 95.5 & 95.8 & 76.8 & 92.3 & 89.5 \\
 & Q4\_K\_M & 87.1 & 95.2 / 95.5 & 96.2 & 77.3 & 91.0 & 89.4 \\ & Ours & 87.3 & 94.2 / 95.1 & 96.8 & 79.8 & 91.5 & 90.1 \\
\bottomrule
\end{tabular}}
\end{table}

\end{document}